\pdfoutput=1  

\documentclass{article}
\usepackage{times}
\usepackage[letterpaper,margin=1in]{geometry}
\usepackage[round]{natbib}   
\usepackage{fancyhdr}
\usepackage{amsmath,amssymb,amsthm}
\usepackage{graphicx}
\usepackage{booktabs}
\usepackage{multirow}
\usepackage[table]{xcolor}	
\usepackage{xfp}
\usepackage{xspace}      
\usepackage{url}
\usepackage{comment}
\usepackage{subcaption}

\usepackage[colorlinks,pdfpagemode=UseNone,pdfstartview=FitH]{hyperref}
\usepackage{orcidlink}  
\definecolor{darkred}{rgb}{0.5,0,0}
\definecolor{darkgreen}{rgb}{0,0.4,0}
\definecolor{darkblue}{rgb}{0,0,0.6}
\hypersetup{linkcolor=darkred, urlcolor=darkblue, citecolor=darkgreen}

\definecolor{hmLow}{HTML}{FFA0A0}
\definecolor{hmMid}{HTML}{FFFFFF}
\definecolor{hmHigh}{HTML}{A0FFA0}

\newcommand{\hmRange}[2]{\def\hmLo{#1}\def\hmHi{#2}}
\hmRange{0.5}{1.0}

\makeatletter
\def\hm@split#1,#2,#3\@nil{\fpeval{0.2126*#1+0.7152*#2+0.0722*#3}}
\newcommand{\hm@getlum}[2]{
  \extractcolorspecs{#2}{\hm@model}{\hm@spec}%
  \convertcolorspec{\hm@model}{\hm@spec}{rgb}{\hm@rgb}%
  \edef#1{\expandafter\hm@split\hm@rgb\@nil}%
}
\newcommand{\hmUpdatePalette}{%
  \hm@getlum{\hm@lumA}{hmLow}\hm@getlum{\hm@lumB}{hmMid}\hm@getlum{\hm@lumC}{hmHigh}%
}
\newcommand{\hm}[1]{%
  \edef\hm@t{\fpeval{round(max(0,min(1,(#1-\hmLo)/(\hmHi-\hmLo))),5)}}%
  \ifdim\hm@t pt<0.5pt
    \edef\hm@expr{hmMid!\fpeval{round(200*\hm@t,3)}!hmLow}%
    \edef\hm@lum{\fpeval{round(\hm@lumA+(\hm@lumB-\hm@lumA)*2*\hm@t,5)}}%
  \else
    \edef\hm@expr{hmHigh!\fpeval{round(200*\hm@t-100,3)}!hmMid}%
    \edef\hm@lum{\fpeval{round(\hm@lumB+(\hm@lumC-\hm@lumB)*(2*\hm@t-1),5)}}%
  \fi
  \expandafter\cellcolor\expandafter{\hm@expr}%
  \ifdim\hm@lum pt<0.45pt \textcolor{white}{#1}\else #1\fi
}
\newcommand{\hmpm}[2]{%
  \edef\hm@t{\fpeval{round(max(0,min(1,(#1-\hmLo)/(\hmHi-\hmLo))),5)}}%
  \ifdim\hm@t pt<0.5pt
    \edef\hm@expr{hmMid!\fpeval{round(200*\hm@t,3)}!hmLow}%
    \edef\hm@lum{\fpeval{round(\hm@lumA+(\hm@lumB-\hm@lumA)*2*\hm@t,5)}}%
  \else
    \edef\hm@expr{hmHigh!\fpeval{round(200*\hm@t-100,3)}!hmMid}%
    \edef\hm@lum{\fpeval{round(\hm@lumB+(\hm@lumC-\hm@lumB)*(2*\hm@t-1),5)}}%
  \fi
  \expandafter\cellcolor\expandafter{\hm@expr}%
  \ifdim\hm@lum pt<0.45pt
    \textcolor{white}{#1\,{\scriptsize$\pm$#2}}%
  \else
    #1\,{\scriptsize$\pm$#2}%
  \fi
}
\makeatother
\hmUpdatePalette

\def\orcidID#1{\unskip$^{[#1]}$}
\renewcommand{\orcidID}[1]{\orcidlink{#1}}

\newcommand\abs[1]{\left\lvert#1\right\rvert}
\newcommand\Nset{\mathbb{N}}
\newcommand\WITH{\,:\,}

\begin{document}


\title{Reliable evaluation for \\ small molecule machine learning}

\author{
\bf Leopold Brinkmann$^{1}$ \quad
Rayk Kretzschmar$^{1}$\orcidID{0009-0007-2326-5457} \quad
Jonas A. Emmert$^{1,2}$\orcidID{0009-0008-0632-7211} \quad
Gordan Prastalo$^{3,4}$\orcidID{0009-0004-5505-568X} \\[2pt]
\bf Alberto Dalla Tomba$^{1}$ \quad
Fleming Kretschmer$^{1}$\orcidID{0000-0001-8523-6546} \quad
Sebastian Böcker$^{1}$\orcidID{0000-0002-9304-8091} \\[6pt]
\normalfont
$^{1}$Chair for Bioinformatics, Institute for Computer Science,\\
\phantom{$^{1}$}Friedrich Schiller University Jena, Germany\\[2pt]
$^{2}$International Max Planck Research School “Chemical Communication in Ecological Systems”,\\
\phantom{$^{2}$}Max Planck Institute for Chemical Ecology, Germany\\[2pt]
$^{3}$HIPOLE Jena, Germany\\[2pt]
$^{4}$Helmholtz-Zentrum Berlin für Materialien und Energie GmbH, Germany\\[6pt]
\texttt{sebastian.boecker@uni-jena.de}
}

\maketitle\thispagestyle{fancy}

\begin{abstract}  
Cross-validation (CV) allows us to assess the generalizability of machine
learning models for small molecule property prediction.  Yet, checking
whether evaluation results carry over to the target application domain is
non-trivial.  We introduce a method for comparing any CV split of small
molecules against any chosen domain of application.  We find that existing
splitting methods produce test sets far from the application domain and are prone to
data leakage.  Next, we introduce a new splitting method based on Maximum Common
Edge Subgraph (MCES) distances, and show that resulting CV splits align much
better with the application domain of biomolecules.  We evaluate five baseline
and nine foundation models on different splits, and find that the strongest
baseline consistently outperforms all but four of the foundation models on
commonly used experimental datasets.  All models show a drop of about 0.06
and 0.1
AUROC for MCES splits, indicating that previous splits substantially overstate
real-world performance.  Notably, pretraining data of foundation models
overlaps substantially with downstream evaluation datasets.
In the future, our methods may help to reach reliable evaluations for other
graph-based machine learning tasks.

\end{abstract}


\section{Introduction} \label{sec:intro}

Small molecule machine learning has prospered during the last decade
\citep{gilmer17neural, wu18moleculenet, stokes20deep}.  Previously,
quantitative structure activity relationships (QSAR) models relied on
physicochemical modeling, providing mechanistic insights into the chemical or
biochemical processes.  Machine learning models sacrifice mechanistic insight
for much better performance in practice.  Recent years have seen a growing
number of models trained on large-scale data to learn representations of small
molecules that capture chemical structure and properties, commonly referred
to as \emph{foundation models}.  Here, we concentrate on experimental
datasets measuring molecular properties such as toxicity or solubility, which
usually contain fewer than 10k compounds.

In this small-data regime, models are best evaluated by
\emph{cross-validation} (CV).  Unfortunately, uniform (`random') splits
massively overestimate model performance for experimental datasets:
Compounds in these datasets cluster, as we are mostly restricted to authentic
standards that we can buy, and a molecule that can be synthesized usually
comes with close analogs that differ only by a minor change, such as the
addition or removal of a hydroxy group.  Since structurally similar molecules
tend to show similar properties, sorting such analogs into different folds
results in data leakage \citep{kapoor23leakage}.
To prevent this, we need a notion of distance between molecules that lets us
detect similar ones and keep them within the same fold.

The Maximum Common Edge Subgraph (MCES) distance \citep{bokhari81mapping}
agrees well with the chemical intuition of structural similarity between
small molecules: In particular, the above-mentioned cases where two small
molecules are identical except for a single hydroxy group correspond to the
minimum non-zero distance of one.  (Distance $\frac12$ is chemically impossible
for two molecular graphs.)  Until recently, computing MCES distances was
extremely demanding due to the underlying hardness of the problem; notably,
the problem generalizes \textsc{Clique}.  In 2025,
\citet{kretschmer25coverage} introduced the \emph{myopic MCES distance} where
only small distances are computed exactly, whereas lower bounds are used for
larger distances.  This makes the computation feasible at the scales
considered here.

Here, we propose a method for comparing a cross-validation split against an
explicitly stated application domain: if the distances from test to training
molecules differ from those of the domain, the estimate cannot be assumed to
transfer.  The comparison is agnostic to the distance measure and to the
domain, both of which are stated by the practitioner.  We instantiate it with
the MCES distance, which requires folds that realize a chemically meaningful
threshold; plain MCES clustering does not deliver them, as a single-linkage
cut leaves one cluster far larger than a fold may be, so we additionally
bound cluster size.  Importantly, our take is not that our folds are `harder'
than previous splitting methods, which turns out to be true.  Rather, the gap
between a cross-validation split and the intended domain of application can
be measured, by comparing their distributions of structural distances to the
training data.  Whether the resulting estimates are in fact closer to
measured application performance is a separate question. For this, we provide
a case study on an independent labeled dataset for solubility prediction
(Sec.~\ref{sec:external}).  Unfortunately, for several datasets, it is
impossible to establish how well resulting models will perform in
application, due to massive clustering of compounds.

We evaluate five baseline models and nine foundation models; for the latter,
we keep all weights frozen, to test whether pretrained embeddings actually
learn chemical representations \citep{praski25benchmarking}.  Using the MCES
split, all models show substantially worse performance than for uniform and
scaffold splits (Table~\ref{tab:mean-model-auc}).  Baseline models outperform
the majority of foundation models, while both show a similar performance
drop.  Finally, we test for structural exposure, i.e., an overlap of
molecular structures, during pretraining of foundation models, and observed
substantial overlap between compounds in our evaluation sets and the
foundation model pretraining data.


\section{Related work} \label{sec:related}

\paragraph{Structure-aware splits and benchmarks.}

It was observed that uniform splitting of small molecule datasets results in
overestimation of performance \citep{sheridan13time-split}.  Other methods
for deriving cross-validation folds were suggested over the years: One of the
earlier such methods is based on scaffolds \citep{bemis96properties,
  hu10scaffold, hu11lessons}.  Scaffold splits are used because, in
application, a model has make predictions for molecules unsimilar to those it was
trained on, and the split is an attempt to build that mismatch into the
evaluation \citep{corso24graph}.  Different scaffold definitions exist
\citep{bemis96properties, hu10scaffold}, resulting in slightly different
folds.  As an alternative, \citet{butina99unsupervised} suggested to cluster
small molecules based on fingerprint Tanimoto distances in 1999.  In both
cases, resulting clusters can be distributed into the desired number of folds
by, say, a greedy distribution algorithm.  \citet{guo25umap-based} argued
that scaffold folds are still `too easy', in the sense that evaluation
results are still far better than what is observed in practice.  They
proposed a new method based on Uniform Manifold Approximation and Projection
(UMAP) \citep{mcinnes20umap} to cluster samples.  Recently,
\citet{reimer26chemical} found that for many datasets, scaffold and UMAP
splits are not more challenging than uniform splits. Additionally
\citet{joeres25datasail} introduced a method for two-dimensional splitting.
In contrast, time-based splitting \citep{sheridan13time-split} is usually not
applicable for these datasets, or small molecule machine learning in general.
Previous ad~hoc evaluations using MCES distances were introduced in
\citep{kretschmer24times, bushuiev24massspecgym, gupta26confronting}. In
these works, either very small thresholds for MCES distances were chosen, or
the resulting folds were highly imbalanced.

In 2018, \citet{wu18moleculenet} introduced the MoleculeNet benchmark for
small molecule property prediction, providing uniform and scaffold splits for
ten experimental datasets. At present, this is the most widely used benchmark
for this task. An alternative collection of datasets was later provided by
\citet{huang21therapeutics, huang22artificial}.
Throughout this paper, we concentrate on those datasets where labels were
experimentally determined.  See Appendix~\ref{sec:quantum-chemistry} for a
discussion of quantum chemistry datasets.  Experimental datasets are
restricted in size and distribution by the massive cost and labor of
synthesizing small molecules and determining the experimental values.


\paragraph{Foundation models.}

Numerous so-called small molecule \emph{foundation models} have been
developed during the last decade \citep{rong20self-supervised,
  fabian20molecular, ahmad22chemberta-2, ross22large-scale, wang22molecular,
  edwards22translation, irwin22chemformer, zhou23uni-mol-iclr,
  seidl23enhancing, soares25open-source}.  These models provide a latent
representation of molecular structure.  Foundation models are pretrained on
datasets substantially larger than the downstream tasks considered here;
pretraining datasets often contain millions to billions of molecular
structures.  Given the limitations of experimental small molecule datasets
considered here, foundation models hold the promise of improving the
generalization power and transfer capability for a downstream task.
Throughout, we keep all weights of the foundation model frozen (static
embeddings), to answer the question whether pretrained embeddings actually
learn chemical representations.  While fine-tuning can improve evaluation
statistics, it carries the risk of severe overfitting in the low to medium
data regime considered here \citep{praski25benchmarking}.

Complex foundation models and model architectures do not necessarily result
in better performance.  \citet{sun22does} found that pretraining graph
neural networks often yields no statistically significant gain over training
from scratch.  \citet{deng23systematic} found limited benefits from using
foundation models on small molecule datasets.  \citet{praski25benchmarking}
evaluated $25$ foundation models under scaffold splits; only a single
foundation model performed significantly better than a baseline method.


\section{MCES folds} \label{sec:method}

\begin{figure}[tb]
\centering
\includegraphics[width=\textwidth]{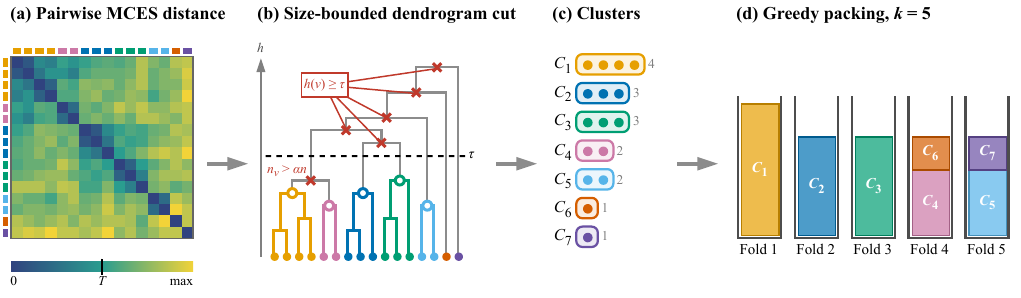}
\caption{\textbf{MCES CV workflow} (a)~Myopic MCES distances are computed
  for all pairs of molecules. (b)~Single-linkage dendrogram.  Clusters are the maximal subtrees
  with height below $\tau$ and at most $\alpha n$ leaves.  (c)~Resulting clusters, sorted by
  size.  (d)~Clusters are greedily assigned, largest first, to the currently
  smallest fold.}
\label{fig:workflow}
\end{figure}

Given two graphs $G$ and $G'$, the \emph{maximum common edge subgraph}
problem is to find a graph $H$ with as many edges as possible which is
isomorphic to both a subgraph of $G$ and a subgraph of~$G'$.  Exact MCES
computation is hard, since the problem is  \textsc{NP-hard}.  Let
$E,E',F$ be the edge sets of $G,G',H$, respectively.  The MCES distance
$d(G,G') = \abs{E} + \abs{E'} - 2 \abs{F}$ equals the minimum number of edge
edit operations transforming $G$ into $G'$  \citep{bokhari81mapping}.  For
molecular structures, we ignore all hydrogen atoms and focus on heavy atoms.
Consequently, two molecular structures differing by a single hydroxy group
(OH) are at distance one.  \citet{kretschmer25coverage} introduced the
\emph{myopic} MCES distance, where exact values are computed only up to a
threshold $T$, whereas a lower bound is returned for values above~$T$.  In
addition, different bond types are considered, so that double bonds can be
transformed into single bonds, potentially resulting in non-integer distances
from $\frac12 \Nset$ due to aromatic bonds.


\subsection{The unbounded algorithm}

In the first step of our algorithm, we cluster
molecules; in the second step, we merge clusters into the desired number of
folds~$k$.  For our initial clustering, we choose a threshold $\tau < T$, which
is the targeted minimum cross-cluster distance.  Whereas $T$ bounds
which individual distances are computed exactly, $\tau$ bounds which
molecules end up in the same cluster.
Let $V$ be the molecules of a dataset and $n := \abs{V}$.  To generate our
folds, we first compute all pairwise myopic MCES distances using a threshold
$T>\tau$ to reduce computational cost; $T := \tau+\frac12$ is sufficient for
clustering, whereas our experiments use a larger value to obtain informative
distribution plots (Sec.~\ref{sec:setup}).  \citet{kretschmer25coverage}
observed an average running time of roughly 100\,ms per instance and core.  At
that rate, a dataset of $1{,}000$ molecules requires about 14 core-hours for all
$\binom{n}{2}$ pairs, with the cost growing quadratically in~$n$; we use
$\tau=10$ and $T\le 30$ throughout.  These computations have to be carried out only once
per experimental dataset, and are very fast in comparison to the time
required to measure the dataset.

We now cluster molecules $V$ based on the MCES distances using hierarchical
clustering; this will later allow us to choose the largest clusters within
our requirements.  We want to maximize the minimum distance between folds,
naturally corresponding to \emph{single linkage} clustering.  In contrast,
UPGMA (unweighted pair group method with arithmetic mean) would not guarantee
that cross-cluster distances are above the threshold.  Single-linkage
clustering results in a rooted tree (\emph{dendrogram}) where nodes are
labeled with the minimum distance of two samples from different subtrees
below this node, the \emph{height} of the node.  We can compute this
agglomerative clustering in time $O(n^2)$ \citep{muellner13fastcluster}; in
any case, this time is negligible in comparison to the computation of MCES
distances, and we may also resort to naive cubic-time algorithms.

Let $G_\tau=(V,E_\tau)$ with $E_\tau := \{uv : d(u,v) < \tau\}$.  Cutting the
single-linkage dendrogram at height $\tau$ yields exactly the connected
components of $G_\tau$.  For components $C_i \ne C_j$ and $u \in C_i, \, v
\in C_j$ this implies $d(u,v) \ge \tau$.  Consequently, $\tau < T$ implies
that all computations relevant for clustering are exact, meaning that the myopic MCES distance
results in the same clustering as the exact MCES distance.  Notably, using
UPGMA instead of single linkage would thwart this argument, as we would
average between exact MCES values up to $T$ and inexact values above~$T$.

Unfortunately, this simple method has a problem: As $\tau$ grows, $G_\tau$
gains edges until it merges into a single component.  Hence, we cannot use
the resulting degenerated clustering to construct $k$ folds.  Yet, problems
start much earlier: Even if we end up with $k$ or more clusters, we observe
that one of the clusters often becomes very large, much larger than the maximum
size of $n/k$ that would result in a balanced split.  Assume we want to
enforce that all clusters have size below or equal to $\alpha n$, for a certain $\alpha
\in (0,1]$.
We want to determine the maximal MCES distance thresholds so that no cluster
violates the condition.  Consider a threshold $\tau \in \frac12 \Nset$.  Let
$s(\tau)$ be the size of the largest cluster for this threshold, that is, the
largest connected component in $G_{\tau}$.  We define
\[
  \tau_*(\alpha) := \max\{\tau \in \tfrac12 \Nset \WITH s(\tau)/n \le
  \alpha\} \;.
\]
This function is monotonically increasing, and takes values in $\frac12
\Nset$ due to $\tau_*(\alpha) \le \max \{ d(u,v)\}$.

Clearly, we can lower the threshold $\tau$ to the point where all cluster
sizes are below the desired size threshold.  In practice, we found that
$\tau_*(\alpha)$ can be very small, even for moderate values of $\alpha$.  In
part, this
is due to a peculiarity of the MCES distance: The distance between `very
small' molecular structures is usually very small, too.  For a molecular
graph with only ten nodes, we do not need many edit operations to transform
it into another molecular graph with ten nodes.  Consequently, one of our
clusters will often contain all `very small' molecules.  Experimental
datasets usually contain a large fraction of such `very small' molecules.  In
addition, we often observe `chaining' of molecules, where even for a moderate
choice of $\tau$ such as $\tau=6$, the vast majority of molecules in the dataset
are connected via chains of pairwise similar molecules and, hence, form a single connected
component (Figs.~\ref{fig:dendrogram-freesolv}
and~\ref{fig:largest-component}).  To ensure that those characteristics do not
result in one fold becoming too large, we would have to substantially lower
$\tau$, which is not appropriate for the remaining molecules.


\subsection{Variable-size splits}

In the following, we assume for simplicity that $k$ divides~$n$.  Let
$(p_1,\dots,p_k)$ be the split distribution, $0 < p_i < 1$ and $\sum_i p_i
=1$, where $p_i n$ is the size of fold~$i$.  A \emph{same-size} split
enforces $p_i=1/k$, and a split is \emph{variable-size} if it is not
same-size.  Variable-size splits come with certain advantages and
disadvantages.  We do CV to estimate the performance of our model, trained on
all the available training data, if we apply it to new, unseen data.  For a
same-size 5-fold CV, we evaluate the performance of a model that has been
trained on 80\,\% of the data, for every sample.  We use the resulting
statistics as a proxy of the performance of a model trained on 100\,\% of the
data.  Variable-size splits introduce additional variability into our evaluation: 
different models are trained on different fractions of the data, and assuming that 
more training data results in better performance, this translates into variability 
of our statistics.  Next, models in a variable-size CV are trained using a smaller 
fraction of the training data on average than for a same-size split, namely, $1-\sum_i p_i^2 \le
1-1/k$.  Consequently, if the size distribution varies substantially from a
same-size split, evaluation statistics may no longer be a good proxy for the
model trained on 100\,\% of the training data.  On the positive side,
variable-size splits allow us to better enforce the requirement that no
sample should be `too similar' to the training data. Additional care has 
to be taken when reporting the between-fold variance of statistics: 
Here, weighted mean and weighted variance must be computed.


\subsection{Bounding the cluster size}

In the following, we want to enforce that no cluster is larger than $\alpha
n$, for a chosen $\alpha \ge 1/k$.  Clearly, this will also force our method
to accept smaller distance thresholds; yet, these smaller distances will only
be accepted locally, that is, for clusters that do exceed the threshold.
Given the dendrogram from above, let $h(v)$ be the height and $n_v$ the
number of leaves below node~$v$.  Clearly, both can be computed via a tree
traversal in linear time.  We call $v$ \emph{valid} if $h(v)<\tau$ and
$n_v\le\alpha n$.  In a second tree traversal, we output each node $v$ that
is valid but has an invalid parent.  The leaves below every such $v$ form one
cluster.  This can be carried out in time linear in the size of the tree and,
hence, total time $O(n)$.
Notably, for a fixed $\tau$, decreasing $\alpha$ starting at $1.0$ has no
effect until $\alpha n$ drops below the size of the largest cluster of the
unconstrained cut; below this point, clusters are divided into subclusters as
$\alpha$ decreases.


\subsection{Merging clusters into folds} \label{sec:packing}

In the end, we distribute resulting clusters into the desired number of folds
using a greedy distribution algorithm: We sort clusters by size, from largest
to smallest; we initialize $k$ empty folds; we iterate over the clusters, and
add the current cluster to the fold with the smallest cardinality.  The
greedy algorithm will try to `even out' all folds, which usually results in
folds of similar size, except for the largest one.  If desired, other optimization
criteria such as stratification or maximum average distance can be taken into
account in this step.

It is possible that merging clusters results in folds that are larger than
the largest cluster and, potentially, also larger than the size threshold
$\alpha n$: As a simple example, consider $k+1$ clusters of equal size.  Each
cluster has size $1/(k+1) < 1/k$; yet, the largest fold must
have size $2/(k+1) \gg 1/k$.  In practice, we did not observe
this behavior: As noted, we usually observe one very large cluster, whereas
the size of subsequent clusters quickly decreases
(Fig.~\ref{fig:dendrogram-freesolv}).


\section{Estimating the evaluation gap}

Models often perform substantially worse in practice than in evaluations, due
to differences in distributions between evaluation data and application
domain.  This is a particularly pressing problem for experimental small
molecule datasets, as these are severely restricted by what can be
synthesized and commercially acquired for a reasonable price.
We use the distance between a query molecular structure and the
training data, measured by the myopic MCES distance, as a proxy for the
`difficulty' of the sample \citep{sheridan04similarity,
  sahigara12comparison}.  The MCES distance is a chemically well-founded
measure of chemical dissimilarity; our experimental results below also
clearly indicate that larger MCES distances indeed result in worse evaluation
statistics, see also \citep{kretschmer24times, bushuiev24massspecgym,
  gupta26confronting}.  Doing so, allows us to investigate and compare the
distributions of MCES distances and `sample difficulties' for
different cross-validation split.

More importantly, this method allows us to estimate `sample difficulty' for
an \emph{arbitrary application domain} of the model.  We assume that any
model is trained with a certain application domain in mind.  Throughout this
paper, we focus on frequently used datasets containing experimental
measurements of chemical properties (say, solubility) and bioactivity (say,
toxicity).  Here, a natural application domain is the entirety of all
\emph{small molecules of biological interest} (metabolites, drugs, and drug
degradation products, synthetic molecules regularly observed in biological
samples).  Another application domain may be all small molecules that were
previously tested for bioactivity, say, in the ChEMBL database
\citep{zdrazil24chembl}.  Our analysis is agnostic to the choice of
application domain; yet, it requires to \emph{explicitly state the desired
application domain}, avoiding implicit and vague assumptions about this
domain.

For any chosen application domain, we can now compute the same distribution
as for a CV split: Solely to speed up computations, we first choose a uniform
subsample of molecules from the application domain set of appropriate size.
Importantly, we do not have to know any labels for these molecular
structures; the structures by themselves are sufficient.  Then, for every
molecule in the set, we compute the minimum MCES distance to any molecule in
the complete training data.  We can then compare this distribution with the
distribution used in the cross-validation evaluation, both visually and by
different statistics such as mean or median.
Large shifts in distribution indicate that the performance of the model in
evaluation is likely different from its performance on application.


\section{Experimental setup} \label{sec:setup}

\paragraph{Datasets.}

We use ten datasets with experimental measurements from the MoleculeNet
benchmark \citep{wu18moleculenet}, both for classification and regression
tasks.  Datasets were downloaded from the repository of the ChemProp
framework \citep{heid24chemprop}, \url{https://github.com/chemprop/chemprop}.
We cleaned datasets, removing invalid molecules and doublets
(Table~\ref{tab:dataset-cleaning} and Appendix~\ref{sec:dataset-cleaning}).  
See Appendix~\ref{sec:dataset-description}
for dataset descriptions and details.

As an exemplary domain of application, we use a set of molecules of
biological interest that were collected from 14 small molecule databases,
then subsampled to the order 20k, see \citep{kretschmer25coverage} for
details.  The PubChem-standardized \citep{kim16pubchem} Simplified Molecular
Input Line Entry System (SMILES) representations of these molecular
structures were obtained from
\url{https://raw.githubusercontent.com/boecker-lab/myopic-mces-data/refs/heads/main/biostructures_20k.csv}.

\paragraph{MCES computations.}

We computed myopic MCES distances between all molecular structures in each
dataset using the Python package \texttt{myopic-mces}
\citep{kretschmer25coverage} version 1.0.0. We chose $T=30$, notably higher
than $\tau=10$, mainly to provide informative distribution plots.  We enabled
the option of choosing MCES bounds dynamically, meaning that a weak lower
bound suffices for instances with a distance above the threshold, resulting
in faster computations. Likewise, we employ a time limit of 5~min for exact
computations; for instances where the computation does not finish within this
time a lower bound is used, even when the distance is below the
threshold. This applies to a very small number of computations: For example,
only 0.022\,\% for all distances between the 20k subsample of biomolecules
from \cite{kretschmer25coverage}. Doing so, $\tau < T$ would no longer guarantee
exact MCES computations.  A timed-out computation returns a lower bound on the 
true distance, so a pair whose lower bound falls below~$\tau$ is placed in the same cluster.  
Timeouts can therefore only make clusters coarser, and never place two molecules at distance below~$\tau$ into different folds.
We encountered timeouts only for the HIV and Lipo datasets, with 66 (0.005\,\%) and 4 (0.01\,\%)
inexact values below $\tau$, respectively.

\paragraph{Splits.} 

Uniform splits were computed using scikit-learn 1.9.0
\citep{pedregosa11scikit-learn}.  Scaffold and Butina splits were computed
using RDKit (version 2026.03.5, \url{https://www.rdkit.org}), greedily
merging clusters using an ECFP4 Tanimoto similarity cutoff
of $0.65$. For scaffold splits we used Bemis-Murcko scaffolds.  For
UMAP splits we followed \citet{guo25umap-based}: we embedded Extended
Connectivity Fingerprints of diameter 4 (ECFP4,
\citet{rogers10extended-connectivity}) with UMAP (\citet{mcinnes20umap},
umap-learn version 0.5.12, 30 neighbors), clustered the embeddings with Ward
agglomerative clustering in scikit-learn, and greedily merged the resulting
clusters into folds.
We compute MCES splits with $\tau=10$, following existing literature
\citep{bushuiev24massspecgym, kretschmer25coverage}, for three different
values of $\alpha$, namely $\alpha \in \{0.3, 0.4, 0.5\}$.  Here,
$\alpha=0.3$ corresponds to an `almost same-size split'; differences of evaluation
statistics to a hypothetical same-size split are presumably negligible.  In
contrast, $\alpha=0.5$ allows one of the folds to contain half of the samples; for
many tasks and training datasets, results should nevertheless be transferable
to a model trained on all of the training data.

\paragraph{Foundation and baseline models.}

We evaluate five baseline and nine foundation models.  We used a unified
pipeline, in which the model is a configurable component, so that every model
is trained and evaluated on exactly the same folds and comparisons remain
fair.  We evaluate on MCES splits as well as uniform and scaffold splits, as
the latter two are most widely used. A detailed description of the foundation 
models can be found in Appendix~\ref{app:model-descriptions}.

As baselines, we use random forests (RF) \citep{breiman01random} and XGBoost
(XGB) \citep{chen16xgboost} on ECFP4 fingerprints
\citep{rogers10extended-connectivity}, a Graph Convolutional Network (GCN)
\citep{kipf17semi-supervised}, a directed message-passing neural network
(D-MPNN) \citep{yang19analyzing, heid24chemprop} and a kNN-nearest neighbor
(kNN) algorithm with $k=5$ \citep{cover67nearest}.  As foundation models we
evaluate Uni-Mol \citep{zhou23uni-mol-iclr}, ChemBERTa-2
\citep{ahmad22chemberta-2}, CLAMP \citep{seidl23enhancing}, MolBERT
\citep{fabian20molecular}, MolCLR \citep{wang22molecular}, MoLFormer
\citep{ross22large-scale}, MolT5 \citep{edwards22translation}, SMI-TED
\citep{soares25open-source}, and GROVER \citep{rong20self-supervised}.  Since
our aim is to compare splitting strategies rather than to maximize absolute
predictive performance, we deliberately \emph{do not} perform hyperparameter
tuning and use no early stopping: any model-specific tuning budget would
confound the comparison we are actually interested in.

For foundation models, we use the pretrained checkpoints released by the
authors to generate embeddings for every molecule in the \emph{downstream
  datasets}, and then train three different heads on top of them. First, a
linear probe (LP) consisting of a single linear layer, which measures the raw
quality of the embedding. Second, a small multilayer perceptron (MLP), to
test whether the embeddings
require additional capacity to be exploited effectively.  Third, an RF
using the embedding as input; since we use the same RF on ECFP4 as a
baseline, this isolates the effect of the representation from that of the
learner.

\paragraph{Metrics and variance.}

For classification datasets, we report the area under the receiver operating
characteristic curve (AUROC), along with its variance across folds. For
multiclass datasets, the AUROC is macro-averaged over all classes. For regression
datasets, we report the root mean squared error (RMSE).  As MCES splits are
not same-size, we compute the \emph{weighted} mean and \emph{weighted}
standard deviation.


\section{Results} \label{sec:results}

We noted above that experimental datasets may contain large clusters of `very
small molecules'.  In fact, even if we allow a cluster/fold to be as large as
half the dataset size, we have to set the MCES distance threshold as low as~3
(FreeSolv dataset), see Table~\ref{tab:dataset-stats} and
Fig.~\ref{fig:dendrogram-freesolv}.  We observe that this value is almost
perfectly correlated with the median number of heavy (non-hydrogen) atoms of
molecules in a dataset.  This is in accordance with our claim that `very
small' molecules result in a large cluster with small MCES distances.

\subsection{Achieved separation under different splits}

\begin{figure}[tb]
\centering
\includegraphics[width=0.95\textwidth]%
{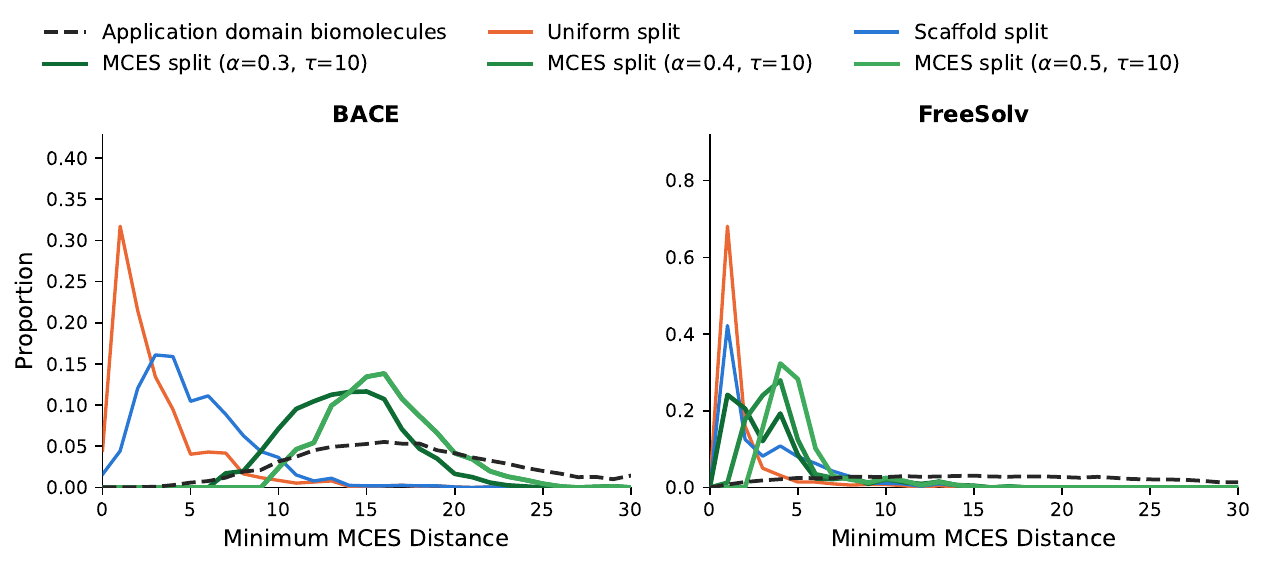}
\caption{\textbf{MCES distance distributions.}  Shown are the minimum MCES
  distances between test and train sets for uniform, scaffold, and MCES
  splits.  In addition, we show minimum MCES distances between dataset and
  biomolecule reference.  Shown are BACE and FreeSolv datasets as two
  illustrative cases, representing high and low achievable separation.  For
  consistency, we show biomolecules as the application domain for BACE, see
  also Fig.~\ref{fig:splits-dists-bace-chembl}.  All distances rounded down;
  note the varying y-axis.  For MCES splits we use $\tau=10$ and $\alpha \in
  \{0.3, 0.4, 0.5\}$.  Notably, some distances (for FreeSolv, \emph{practical
  all distances}) are below the threshold $\tau=10$ even for MCES splits.
  See Fig.~\ref{fig:splits-dists} for all datasets.}
\label{fig:splits-dists-main}
\end{figure}

As our method uses MCES distances to derive the split, it is not surprising
that MCES splits `outperform' uniform and scaffold splits according to the
MCES distance distribution.  Yet, MCES distances are a chemically meaningful
measure of dissimilarity; hence, this analysis is nevertheless informative.
In addition, we will see below that MCES splits indeed result in more
difficult instances.
We show the distributions of MCES distances achieved by different splitting
methods in Fig.~\ref{fig:splits-dists-main}, and we report statistics of the
distributions in Tabs.~\ref{tab:foldstats-classification}
and ~\ref{tab:foldstats-regression}.  See
Appendix~\ref{sec:mces-dist-plots} for details on the distribution plots.
Each split is summarized by the distribution of minimum MCES distances from
every test molecule to its nearest training molecule.  In addition, we
compute the distribution of minimum MCES distances against the application
domain of biomolecules.  See Figs.~\ref{fig:barplots-class}
and~\ref{fig:barplots-reg} for the between-fold balance achieved by MCES splits
for different values of~$\alpha$.

Across all ten datasets, we observe that distance distributions for the
uniform split lie furthest from the application domain, those of the
scaffold split are `intermediate', whereas those of the MCES split are
closest to the distance distribution of the application domain.  This is also
reflected when considering median and mean distances, where again, values for
MCES splits are closest to the application domain of biomolecules.  Butina
splits are comparable to scaffold splits, whereas UMAP splits come closest to
the MCES splits, but still leave test molecules nearer to the training data
for almost all datasets.  In
absolute terms, even distances for the MCES split sometimes differ
substantially from those of the application domain, in particular considering
the long tail of the latter distributions.  Yet, we argue that evaluations
using the MCES split will result in statistics much closer to what we will
observe when applying the model in practice.  This is clearly dependent on
the actual dataset: For SIDER, mean and median distance of the MCES split
basically match those of the application domain; for HIV, mean and median are
substantially smaller even for the MCES split with $\alpha=0.5$.  The
remaining gap may be read as a measure of how far benchmark evaluations are
from deployment conditions.

Finally, we use the visualization of \citet{kretschmer25coverage} to map the
folds of each split directly onto the biomolecule application domain
(Fig.~\ref{fig:umap}).  These plots show not only how well the folds are
separated from one another, but also how well each dataset covers the chosen
application domain overall, see also Figs.~\ref{fig:splits-dists-main}
and~\ref{fig:splits-dists} there.


\subsection{Model performance across splits}
\label{sec:modelperf}

\begin{table}[tb]
\centering
\caption{\textbf{AUROC values averaged over all seven classification datasets for all
  models and all splitting methods}. Using $\tau=10$ and three values of
  $\alpha$ for our MCES split.  The effective distance threshold can be
  smaller, see Table~\ref{tab:dataset-stats}.  Each entry is the mean
  over folds weighted by fold size, averaged over the seven classification
  datasets; $\pm$ is the corresponding weighted standard deviation over
  folds, likewise averaged over datasets.  For foundation models we report
  the best-performing of three heads over the five splits (average).  
  See Table~\ref{tab:mean-model-auc-full} for all foundation model heads.}
\label{tab:mean-model-auc}

\begin{tabular}{l l c c c c c}
\toprule
 & & & & \multicolumn{3}{c}{MCES split} \\
\cmidrule(lr){5-7}
\textbf{Model} & \textbf{Head} & \textbf{Uniform} & \textbf{Scaffold} & $\boldsymbol{\alpha=0.3}$ & $\boldsymbol{\alpha=0.4}$ & $\boldsymbol{\alpha=0.5}$ \\
\midrule
XGB          &      & \hmpm{0.809}{0.019} & \hmpm{0.782}{0.032} & \hmpm{0.724}{0.044} & \hmpm{0.721}{0.038} & \hmpm{0.709}{0.046} \\
RF           &      & \hmpm{0.802}{0.022} & \hmpm{0.776}{0.026} & \hmpm{0.714}{0.051} & \hmpm{0.708}{0.048} & \hmpm{0.698}{0.058} \\
GCN          &      & \hmpm{0.787}{0.026} & \hmpm{0.767}{0.029} & \hmpm{0.706}{0.054} & \hmpm{0.702}{0.047} & \hmpm{0.685}{0.063} \\
D-MPNN       &      & \hmpm{0.758}{0.019} & \hmpm{0.744}{0.031} & \hmpm{0.691}{0.065} & \hmpm{0.691}{0.063} & \hmpm{0.664}{0.079} \\
kNN          &      & \hmpm{0.757}{0.028} & \hmpm{0.730}{0.030} & \hmpm{0.676}{0.053} & \hmpm{0.674}{0.046} & \hmpm{0.664}{0.047} \\
\addlinespace
CLAMP        & MLP  & \hmpm{0.816}{0.019} & \hmpm{0.799}{0.032} & \hmpm{0.750}{0.052} & \hmpm{0.738}{0.055} & \hmpm{0.733}{0.059} \\
MolBERT      & MLP  & \hmpm{0.817}{0.023} & \hmpm{0.792}{0.027} & \hmpm{0.732}{0.048} & \hmpm{0.732}{0.045} & \hmpm{0.724}{0.058} \\
GROVER       & MLP  & \hmpm{0.820}{0.019} & \hmpm{0.799}{0.027} & \hmpm{0.739}{0.053} & \hmpm{0.733}{0.053} & \hmpm{0.721}{0.058} \\
SMI-TED      & RF   & \hmpm{0.814}{0.014} & \hmpm{0.789}{0.031} & \hmpm{0.734}{0.040} & \hmpm{0.716}{0.054} & \hmpm{0.700}{0.069} \\
MolT5        & MLP  & \hmpm{0.780}{0.017} & \hmpm{0.760}{0.039} & \hmpm{0.711}{0.052} & \hmpm{0.700}{0.054} & \hmpm{0.678}{0.068} \\
MoLFormer    & MLP  & \hmpm{0.755}{0.021} & \hmpm{0.728}{0.043} & \hmpm{0.678}{0.052} & \hmpm{0.670}{0.057} & \hmpm{0.655}{0.061} \\
ChemBERTa-2  & MLP  & \hmpm{0.786}{0.022} & \hmpm{0.765}{0.037} & \hmpm{0.698}{0.050} & \hmpm{0.695}{0.047} & \hmpm{0.685}{0.060} \\
Uni-Mol      & MLP  & \hmpm{0.759}{0.024} & \hmpm{0.736}{0.037} & \hmpm{0.673}{0.061} & \hmpm{0.658}{0.066} & \hmpm{0.651}{0.063} \\
MolCLR       & RF   & \hmpm{0.761}{0.016} & \hmpm{0.729}{0.037} & \hmpm{0.668}{0.053} & \hmpm{0.645}{0.058} & \hmpm{0.636}{0.061} \\
\bottomrule
\end{tabular}
\end{table}

We report evaluation statistics for the ten datasets in
Tabs.~\ref{tab:auroc-classification-start}
to~\ref{tab:regression-end}, and condense the statistics for the
seven classification datasets in Table~\ref{tab:mean-model-auc}; additionally,
we evaluated all models on the Butina and the UMAP split, see
Table~\ref{tab:mean-model-auc-butina-umap}.  For each
foundation model, we train three different heads (LP, MLP probing, RF) and
report the one achieving the highest AUROC averaged over all datasets; the
selected head is given in the second column and is used for every dataset and
every split.  We observe that LP heads usually perform worst (MolBERT on BACE
is one exception, see Table~\ref{tab:auroc-bace}), whereas MLP and RF take
turns in achieving the best performance.  Selecting the head on the same
results we report gives foundation models a slight advantage over the
baselines, which have no comparable degree of freedom, although the effect is
limited to a single choice among three options per model. For all models,
both baseline and foundation, we observe a clear drop in performance from
uniform splits to scaffold splits to MCES splits.  Among others, this is
consistent with MCES distance to the training data being a proxy for the
difficulty of a prediction.  The assumption underlying this is that structural
similarity is informative for the properties evaluated here.  MCES measures
structural dissimilarity only when a property is not determined by structure,
no structural distance can recover it.  Reported AUROC for MCES
splits drops as $\alpha$ increases.  This is not necessarily due to higher
MCES values, but potentially also to the larger imbalance of splits.

Across the seven classification datasets, foundation model embeddings do not
perform substantially better than the classical baselines.  Even with the
head selected in their favor, only three of the nine foundation models
(CLAMP, MolBERT and GROVER) beat XGB on all three MCES splits, and only four
outperform RF; the fourth, SMI-TED, exceeds RF by 0.002 at $\alpha=0.5$.  We
observe similar trends for uniform and scaffold splits.  Notably, the drop
from scaffold splits to MCES splits is roughly twice the difference between
foundation and baseline models.  The latent representations of foundation
models thus appear to offer little to no benefit on these downstream tasks.
Next, reported AUROC for MCES splits is smaller than for uniform and scaffold
splits, for more than 99\,\% of (dataset, model) pairs
(Appendix~\ref{sec:mces-is-hardest}).  This is an extremely strong indicator
that larger MCES distances correspond to harder instances.  We observe
similar trends for the regression datasets (Tabs.~\ref{tab:regression-start}
to~\ref{tab:regression-end}).


\subsection{External validation on application proxy}
\label{sec:external}

The analyses above compare splits against one another and against a stated
application domain, but they do not show that the resulting estimates are
closer to the performance observed in an application.  To test this directly,
we train the five baseline models on all of ESOL and evaluate them on
AqSolDB~\citep{sorkun19aqsoldb}, an aggregation of nine aqueous solubility sources of which
ESOL is one; removing every ESOL compound by standardized SMILES leaves
8{,}856 molecules that act as an independent, labeled application domain.
Comparing each cross-validation estimate against the measured external RMSE,
uniform and scaffold splits are too optimistic for all five models.  MCES splits
close this gap as $\alpha$ grows, shown in Table~\ref{tab:external-esol}.

The same experiment also shows that the split used for model selection
governs what hyperparameter tuning achieves.  Tuning D-MPNN under each split
in turn (Appendix~\ref{app:external}) lowers the external RMSE from $2.415$
to $2.147$ when the configuration is selected under an MCES split, whereas
selection under the uniform or scaffold split leaves it where it was
($2.384$ and $2.423$).  An over-optimistic split is thus not merely a
reporting problem but also misdirects the choice of model.


\subsection{Structural exposure vs.\ foundation model performance}
\label{sec:exposure}

Based on our analysis of the achieved separation and the application domain
gap, we expected a gradual drop in performance across splitting
methods. While Table~\ref{tab:mean-model-auc} does show this trend, we also
examined each model's performance per dataset separately. For HIV
(Table~\ref{tab:auroc-hiv}), the performance of CLAMP did not change at all
between the uniform, scaffold, and MCES splits, staying above 0.9
throughout. This raised the question of whether foundation model pretraining
already included the very molecules we were trying to separate from one
another. To answer this, we gathered all available pretraining datasets and
compared InChIKeys (hashed IUPAC International Chemical Identifiers) against
our evaluation datasets, see Table~\ref{tab:pretrain-overlap}.  More details
can be found in Appendix~\ref{app:model-descriptions}.

Every foundation model we evaluated showed structural exposure,  ranging from 7.3\,\% to 90.9\,\% across all
datasets. For CLAMP, we found that 82\,\% of the molecules in HIV were already present
in its pretraining data. In Fig.~\ref{fig:overlapvsauc} we tested whether overlap and
performance are correlated on the seven classification datasets. While this
points to a positive relationship, the evidence 
is not conclusive, with models such as MoLFormer showing  the highest overall overlap, 
but low performance.


\section{Conclusion} \label{sec:conclusion}

We have explored the possibility of performing a reliable evaluation for
small molecule machine learning, in the sense that performance statistics
have validity for real-world applications.  Our approach is empirical, but
may give rise to research that integrates these ideas into a theoretical
framework.  Beyond pure evaluation, our methods allow us to gain practical
insights into whether a training dataset is suitable for an arbitrary, yet
explicitly stated application domain.  In fact, certain experimental datasets
are potentially not suited for evaluating and comparing the performance of
machine learning models.  This is no surprise, as these datasets were
usually not measured with the idea of being used as training and evaluation
data for machine learning.  To measure the dissimilarity of two MCES
distributions, we could use metrics such as the Wasserstein metric.  In
practice, we argue that doing so results in a massive loss of information.

Evaluation results for foundation models are generally underwhelming.  We
observe some correlation between structural exposure and model performance,
underlining that pretraining datasets should be chosen with a certain
application domain in mind, too.  Our evaluation of CLAMP suffers from data
contamination, as we evaluate the model on tasks that were also used during
pretraining \citep{seidl23enhancing}; consequently, our results for CLAMP
should be taken with a grain of salt.  From the foundation models, MolBERT
and GROVER perform consistently better than all baselines, for all splits.
Yet, under realistic splits, a considerable gap to practical applicability
remains.  Instead of scraping more datasets from databases and publication,
we suggest a critical reassessment of existing datasets: Is a particular
dataset suitable to compare the performance of different models?  Notably,
experimental datasets for small molecules will remain in a medium data
regime, and waiting for more data is not an option.  We argue that careful
data curation is required, instead of adding even more datasets `into the
mix' not suited for this type of evaluation and comparison.

\clearpage


\section*{Reproducibility Statement}
To support reproducibility, we release all computed MCES distances, the cleaned
datasets, splits, and the code used to generate them
at \url{https://github.com/Brinkii/mces-split}.
Despite the algorithm for merging clusters into folds being
deterministic, there is the possibility that two clusters have exactly the
same size.  In this case the processing order may depend on low-level
implementation details.  This may result in slightly different folds.
 
\section*{Acknowledgments}

We thank Philipp Seidl, an author of CLAMP, for extensive help in
determining the overlap between their pretraining corpus and our
evaluation molecules, including sharing the lists of compounds excluded
from pretraining.

L.B., R.K., A.D.T., F.K.\ and S.B.\ were supported by the European
Research Council (ERC) under the European Union's Horizon Europe
research and innovation programme (ERC Advanced Grant BindingShadows,
grant agreement No.~101200307). Funded by the European Union.
Views and opinions expressed are however those of the authors only and
do not necessarily reflect those of the European Union or the European
Research Council Executive Agency. Neither the European Union nor the
granting authority can be held responsible for them. G.P.'s work was
supported by the HPC Gateway measure of the Helmholtz Association.
 

\bibliographystyle{plainnat}
\bibliography{bibtex/group-literature}


\clearpage
\appendix

\section*{Appendix}

\section{Quantum chemistry vs.\ experimental datasets}
\label{sec:quantum-chemistry}

Besides datasets where labels were determined experimentally, there exists a
second type of small molecule datasets: Quantum chemistry (QC) datasets may
contain 100k and more small molecules.  Different from experimental datasets,
we can determine the QC objective function for an arbitrary small molecule
structure.  Consequently, we are only limited by the amount of compute power
we are willing to invest when generating the dataset.  More importantly, we
can uniformly sample from the space of small molecules we are interested in,
when constructing the dataset.  Hence, no involved CV is required to ensure
that evaluation results are similar to what is observed in practice.
Unfortunately, the resulting machine learning model is not supposed to
predict any physical or chemical ``truth''; rather, the model simply has to
predict what QC computations would give us, anyways.  Consequently, the job
of the machine learning model is merely to save computation time.

Here, we concentrate on datasets containing experimental data.  Some datasets
provide direct measurements of emergent chemical or physical properties of
the small molecules, such as water solubility or lipophilicity.  Most
experimental datasets provide measurements for complex biological traits such
as ``toxicity'' or ``bioactivity''.  Yet, a compound may be ``not~toxic''
simply because it has low water solubility, or because the biological uptake
of the compound is low.  Consequently, trying to predict any such complex
biological property using a single machine learning model, is a somewhat
ill-defined problem.  On the positive side, predicting experimental
properties is clearly a worthwhile endeavor that goes far beyond saving
computation time: Notably, experimental datasets are often small (usually
below 10k molecules) mainly because measuring the experimental data is very
expensive.  A powerful model allows us to estimate these values ``for~free''.
Even more important, experimental measurements are restricted to those
molecules that synthetic chemistry can (relatively cheaply) generate.
Finally, legal and safety requirements may make it challenging or impossible
to measure experimental data for certain molecules: Say, cocaine, or highly
toxic compounds.  All of these restrictions do not apply when estimating
values via a machine learning model.


\section{MCES distribution plots}
\label{sec:mces-dist-plots}

Myopic MCES distances, as defined by \citet{kretschmer25coverage}, can take
half-integer values such as $7.5$.  For our distribution plots, we
round down non-integer values.  Notably, non-integer values are the
exception, not the rule.

To visualize the similarity between the train and test portions of datasets,
or alternatively compare to the desired domain of application, we show
distributions of minimum MCES distances. We use myopic MCES distances, which
require specifying a threshold $T$ above which lower bounds are used as
approximations of exact MCES distances. Furthermore, to ensure that the
myopic MCES distance is a metric, a constraint is used preventing exact
computations of values greater than the threshold. Both thresholding and the
constraint lead to an overrepresentation of minimum MCES distances at the
threshold, resulting in a very visible `spike'. Notably, a spike is only
clearly visible for \emph{minimum} distances, not for the general
distribution of distances, as shown in Fig.~4 from
\citep{kretschmer25coverage}. The overrepresentation is not confined to $T$
itself, but extends into the bins immediately above it. Consequently, a
correction that treats only $T$ as affected redistributes the excess into
values that are themselves artifacts, which relocates the spike to $T+1$ and
amplifies it rather than removing it. We therefore treat a contaminated band
$[T,\,T+k]$, and use $k=1$ throughout.  

This spike is merely an artifact, and distracts from the distributions
themselves. We therefore chose to artificially smooth out the spike using the
following steps, artificially modifying the proportion values displayed on
the y-axis. The underlying distances are left unchanged, and no reported
quantity is derived from the smoothed curves.

Let $p(x)$ denote the displayed proportion at a minimum distance of $x$.
First, we linearly interpolate the proportion values across the band from the
neighboring values $p(T-1)$ and $p(T+k+1)$, which we assume to be
unaffected, yielding interpolated values $\tilde{p}(x)$ for $x \in [T,\,T+k]$.

We want to distribute the overestimated part of the band, the total
difference $X = \sum_{x=T}^{T+k}\bigl(p(x) - \tilde{p}(x)\bigr)$, across all
values greater than the band. For this, we compute the sum of proportion
values greater than $T+k$, including half of the interpolated band,
$S = \sum_{x > T+k} p(x) + \tfrac{1}{2}\sum_{x=T}^{T+k} \tilde{p}(x)$. We multiply all values
greater than $T+k$ with $c = \frac{S+X}{S}$. Finally, we interpolate the band
again from $p(T-1)$ and the updated $p(T+k+1)$. For $k=0$, this reduces to
redistributing the excess at $T$ alone. Distributions in which the band shows
no excess over the interpolation are left unchanged.


\section{Model descriptions}
\label{app:model-descriptions}

No model was tuned, and no early stopping was used (Sec.~\ref{sec:setup}).
All models handle multi-task datasets by ignoring missing labels.

\subsection{Baseline models.}
\textbf{RF} \citep{breiman01random} is trained on 2048-bit ECFP4
fingerprints \citep{rogers10extended-connectivity} with 300 trees of
unrestricted depth, fitting one forest per task.

\textbf{XGB} \citep{chen16xgboost} is trained on the same fingerprints with
300 boosted trees of maximum depth 6, a learning rate of 0.05 and row and
column subsampling of 0.8, fitting one model per task.

\textbf{kNN} \citep{cover67nearest} predicts from the $k=5$ training
molecules closest in Tanimoto distance on the same fingerprints, averaging
their labels weighted by distance.

\textbf{GCN} \citep{kipf17semi-supervised} learns directly from the
molecular graph, using two graph convolutional layers of size 64 followed by
a dense layer of size 128 and dropout ($p=0.1$).  It is trained for 50 epochs
with a batch size of 256 and a learning rate of $10^{-3}$.

\textbf{D-MPNN} \citep{yang19analyzing} passes messages along directed bonds
of the molecular graph; we use Chemprop 2 \citep{heid24chemprop} with a
depth-3 message-passing network of hidden size 300, normalized aggregation
and a single-layer feed-forward predictor of size 300.  It is trained for 50
epochs with a batch size of 256 and dropout ($p=0.1$) in the message-passing
layers, using a learning rate warmed up over two epochs to $10^{-3}$ and
decayed to $10^{-4}$.

\subsection{Foundation model heads.} The linear probe is a single linear
layer.  The MLP has two hidden layers of 256 and 128 units with ReLU
(rectified linear unit) activations and dropout ($p=0.1$) after each,
followed by a linear output layer.  The RF head uses 300 trees of
unrestricted depth and fits one forest per task.  The linear probe and the
MLP are trained for 50 epochs with a batch size of 256, using Adam with a
learning rate of $10^{-3}$, weight decay of $10^{-4}$ and cosine learning
rate annealing.  We minimize binary cross-entropy for classification and mean
squared error for regression.  Regression targets are standardized using
training-fold statistics only.

\subsection{Foundation models.}

\textbf{ChemBERTa-2} \citep{ahmad22chemberta-2} has multiple checkpoints, of
which we embed ChemBERTa-77M-MTR: it was shown to be the most effective among
the variants pretrained on the 77M PubChem corpus \citep{kim16pubchem}.  This
checkpoint was pretrained using multi-task regression (MTR), a self-supervised
objective where the model predicts molecular properties that can be computed
from the SMILES string.  The 77M corpus itself was not released; we scan a
third-party 78-shard archive of it, whose first ten shards concatenate
byte-for-byte into the officially released $10$M subset, while the remaining
68 shards (87\,\% of the molecules) are unverified.

\textbf{Uni-Mol} \citep{zhou23uni-mol-iclr} was pretrained on approximately 19
million unique molecules (10 three-dimensional conformers plus one
two-dimensional representation each; approximately~209 million 3D conformations) drawn
from 18 commercial vendor catalogs together with molecules collected from
ZINC \citep{irwin12zinc} and ChEMBL \citep{mendez19chembl}.  Objectives use
atom types, coordinates, and pairwise distances.  InChIKey overlap in
Table~\ref{tab:pretrain-overlap} is matched against the official
unique-SMILES dump after subtracting the $100$k validation holdout, leaving
$19.05$M training molecules.

\textbf{MoLFormer} \citep{ross22large-scale} was pretrained by masked
language modeling on more than 1.1 billion canonical SMILES (approximately~111
million PubChem and $>$1 billion ZINC); we embed the MoLFormer-c3-1.1B
checkpoint.  InChIKey overlap against the redistributed 1.1B ZINC$+$PubChem
SMILES file is in Table~\ref{tab:pretrain-overlap}.  Of all corpora we
examine, this one has the largest overlap with our evaluation data: it
contains 90.9\,\% of the evaluation molecules.

\textbf{GROVER} \citep{rong20self-supervised} collected approximately 11
million molecules from ZINC15 \citep{sterling15zinc} and ChEMBL
\citep{mendez19chembl}, held out 10\,\%, and pretrained on
roughly 10 million molecular graphs with contextual atom/bond prediction and
85 functional-group motifs.  The exact 11M ZINC15/ChEMBL list and its random
pretraining split were not released, and the authors report no selection
criterion for either source, so no exact corpus can be reconstructed.  We
therefore scan both source databases: a $10$M ZINC15
sample and that sample united with ChEMBL~26 (March 2020).  Those two scans
are the ends of the GROVER range in
Table~\ref{tab:pretrain-overlap}, 0.3--63.6\,\%, which differ by more than
$200\times$ because the proportion drawn from each source is unreported.  On
our evaluation sets, the ZINC sample contributes almost nothing beyond
ChEMBL: $169$ of its $210$ hits are also ChEMBL hits, so it adds only $41$
molecules.  The range therefore mainly shows how much of ChEMBL is in
GROVER's $11$M.  If it took ChEMBL as a whole, its overlap ranks fifth of the
nine corpora we examine, between Uni-Mol and ChemBERTa-2.

\textbf{CLAMP} \citep{seidl23enhancing} is pretrained on molecule--bioassay
pairs from the PubChem18 dump.  For MoleculeNet linear probing
they drop every pretraining molecule whose InChIKey matches a
downstream \emph{test} molecule.  The exclusion list is not published,
but the authors supplied the underlying compound lists, and we reconstruct and
verify the removal.  The exclusion is defined on test sets only, about a
tenth of each dataset, and the policy does not strip MoleculeNet training or
validation molecules, so the pooled overlap only falls from 80.3\,\% to
70.6\,\% (Table~\ref{tab:pretrain-overlap}).

\textbf{MolBERT} \citep{fabian20molecular} is pretrained using masked 
language modeling
plus prediction of $200$ normalized RDKit descriptors.  Pretraining 
uses the GuacaMol corpus \citep{brown19guacamol},
$1{,}591{,}378$ molecules curated from ChEMBL~24 \citep{gaulton17chembl} by
salt removal, charge neutralization and element and length filters, split
$80/5/15$.  Only the training part is shown to the model, and it is that
published file we scan ($1{,}273{,}104$ SMILES), so MolBERT's column in
Table~\ref{tab:pretrain-overlap} measures optimizer-visible molecules rather
than bounding them from above.  At 49.8\,\% it sits mid-field, although it
is by far the smallest corpus we scan.

\textbf{MolCLR} \citep{wang22molecular} was pretrained contrastively on the
9{,}999{,}918 PubChem molecules at a 95/5 split; the released loader applies
an unseeded shuffle, so which 5\,\% was held out of the released run is not
reconstructable, and we therefore scan the complete file.

\textbf{MolT5} \citep{edwards22translation} continues T5.1.1 pretraining on
an equal mixture of C4 text and 100M ZINC15 SMILES \citep{sterling15zinc}
and fine-tunes on ChEBI-20 molecule--description pairs
\citep{hastings16chebi}.  We use the \texttt{molt5-large-smiles2caption}
checkpoint, which includes this fine-tuning, so we scan both molecule
sources.  The ZINC stream is not assembled by MolT5: it
reuses the corpus of Chemformer \citep{irwin22chemformer}, which drew
approximately~100 million SMILES at random from the approximately~1.5 billion molecules
of ZINC15 under reactivity, purchasability,
molecular weight $\leq500$\,Da and LogP $\leq5$, then split them randomly
$99/0.5/0.5$.  The training data is public; we scan the
$98{,}999{,}985$-molecule train split. Because
Chemformer kept only approximately~7\,\% of the candidate pool, the ZINC
stream alone covers only 2.9\,\% of our evaluation molecules; this reflects
the subsampling rather than any exclusion of our evaluation molecules, as its
filters admit 79.5\,\% of them.  Most of MolT5's overlap instead comes from
the $26{,}407$ molecules of the ChEBI-20 train split, the part used for
fine-tuning: together, the two sources cover 12.6\,\% of our evaluation
molecules.  This share is low only because of HIV (3.0\,\%); for every other
dataset except BACE and Lipo it is between 27\,\% and 38\,\%.

\textbf{SMI-TED} \citep{soares25open-source} was pretrained on 91M curated
PubChem molecules, obtained from 113M PubChem SMILES by deduplication,
RDKit canonicalization, a validity check, and a 202-token length cap.
The authors did not release that 91M list.  We therefore rerun the public
training filter on the dump shipped with MoLFormer, which leaves
$95{,}719{,}882$ unique SMILES.  The authors' $95/5/0$ split leaves $90.9$M 
for encoder training, i.e., the stated $91$M.  We report
InChIKey overlap against the full unique list
(Table~\ref{tab:pretrain-overlap}), which therefore bounds
encoder-training membership from above: 88.0\,\% of our evaluation
molecules, just below MoLFormer's 90.9\,\%.


\section{Dataset description}
\label{sec:dataset-description}

For classification, we consider the following datasets:
\begin{itemize}
\item The \emph{BACE} ($\beta$-site amyloid precursor protein cleaving
  enzyme) dataset comprises 1{,}513 human BACE-1 inhibitors collected from
  scientific literature \citep{subramanian16computational}.  Arguably, ChEMBL
  is a more natural application domain than biomolecules for BACE.  Yet, for
  consistency throughout this paper, we generally show distribution plots for
  biomolecules.

\item The \emph{BBBP} (blood-brain barrier penetration) dataset consists of
  2{,}039 molecules curated from scientific literature discussing
  blood-brain barrier penetration \citep{martins12bayesian}.

\item The \emph{ClinTox} dataset compares
  approved drugs from the SWEETLEAD database \citep{novick13sweetlead} with
  drugs that failed clinical trials for toxicity. ClinTox contains 
  1{,}478 molecular structures with two
  near-complementary labels. One label measures toxicity
  (`clinical trial toxicity') and the other non-toxicity (`FDA approved').

\item The \emph{HIV} (human immunodeficiency virus) dataset contains data
  from the Drug Therapeutics Program AIDS (acquired immunodeficiency
  syndrome) Antiviral Screen, with 41{,}127 molecular
  structures.  We follow
  \citet{wu18moleculenet} and use `confirmed active' and `confirmed
  moderately active' as the positive class, and `confirmed inactive' as the
  negative class.

\item The \emph{SIDER} dataset collects marketed drugs and adverse drug
  reactions from the Side Effect Resource \citep{kuhn16sider}.  It
  contains 1{,}427 molecular structures and side effects grouped in 27 system
  organ classes as labels.

\item \emph{ToxCast} is an extended dataset from the Tox21 program that
  includes toxicology data based on \emph{in~vitro} high-throughput screening
  of 8{,}576 compounds and 617 binary classification 
  endpoints \citep{richard16toxcast}.

\item The \emph{Tox21} dataset consists of samples from 12 toxicological
  experiments of \emph{in~vitro} bioassays and a total of 7{,}831 molecular
  structures \citep{huang16tox21, richard21tox21}.  
\end{itemize}
Notably, ToxCast and Tox21 have a very large overlap in molecular structures:
6{,}362 molecular structures are found in both datasets. 

For regression tasks we consider these datasets:
\begin{itemize}
\item The \emph{ESOL} (estimated aqueous solubility) dataset contains 1{,}128
  compounds with water solubility data \citep{delaney04esol}, and is
  sometimes referred to as `\emph{Delaney}'.

\item The \emph{FreeSolv} dataset contains 
experimental hydration free energies for 642 small, neutral molecules in 
water. It is a single-task regression dataset \citep{mobley14freesolv}.

\item The \emph{Lipophilicity} dataset, \emph{Lipo} for short, provides
  lipophilicity data for 4{,}200 compounds \citep{wenlock15experimental}.
\end{itemize}

As with most evaluations, we leave out datasets PubChem BioAssay (PCBA) and
Maximum Unbiased Validation (MUV).  These are in no way homogeneous datasets,
but were rather scraped from diverse high-throughput screening experiments.
They exhibit a particularly high class imbalance \citep{wu18moleculenet}.  In
principle, these datasets contain 90k and 400k molecular structures; yet, due
the class imbalance, the number of available structures for each label is
substantially smaller.


\section{Dataset cleaning}
\label{sec:dataset-cleaning}

We standardized molecular structures for all datasets using the PubChem
standardization web service \citep{kim16pubchem}. A small number of
structures failed standardization; the corresponding rows in the datasets
were removed (Table~\ref{tab:dataset-cleaning}).  Second, we removed duplicate
rows in the following way: For `true' duplicates with the same compound
structure and same target labels we kept one instance. Rows with different
labels for the same structure were removed completely. We removed 20
(ClinTox), 11 (BBBP), 9 (Lipo), 6 (ESOL), 2 (Tox21), 2 (ToxCast), 0
(FreeSolv, BACE, SIDER) conflicts.  The number in
(Table~\ref{tab:dataset-cleaning}) is a combination of those conflicts and
true duplicates.
Third, 72 entries across the MoleculeNet datasets are single atoms or
collections of atoms without covalent bonds, such as potassium iodide.  These
occur in Tox21 (20), SIDER (31), ToxCast (15), HIV (3) and FreeSolv (3), and
were excluded.  Removed structures account for at most 2.2\,\% of molecules
and 1.5\,\% of positive labels in any affected dataset; no individual dataset
lost more than 5\,\% of its positives.

As \citet{wu18moleculenet} already noted, several datasets within MoleculeNet
are heavily imbalanced, with only SIDER, BACE being roughly balanced
label-wise.  BBBP, in contrast, has over 70\,\% positive labels, while
ToxCast, Tox21, ClinTox and HIV sit at the lower end, ranging from 8.23\,\%
down to 3.47\,\%. In addition, the datasets are small: the majority contain
fewer than 10k molecules, and only HIV exceeds 40k.


\section{Large MCES distances correspond to hard instances}
\label{sec:mces-is-hardest}

Comparing MCES distance distribution between CV splits and some application
domain, is based on the idea that large MCES distances to the training data,
indeed correspond to hard instances.  This trend is rather obvious from
Table~\ref{tab:mean-model-auc}, but we decided to investigate the question in
more detail.

One may want to measure the correlation between MCES distance to the training
data, and the achieved performance on different datasets.  Yet, we argue that
this analysis is somewhat misleading: Each sample in itself holds a certain
`hardness', in the extreme case due to a wrongly labeled sample.  Now,
grouping together different samples solely based on the distance to the
training data, will inevitable result in massive artifacts.

We argue that evaluating on different CV folds is in fact a much better
statistic for this question: In every $k$-fold CV, each sample is considered
exactly once as a query for evaluation, and is present in the training data
for $k-1$ out of $k$ queries.

Beyond Table~\ref{tab:mean-model-auc}, we tested how often any model on any
dataset reaches a higher AUROC for the uniform or scaffold split, than for
any of the three MCES splits (Tabs.~\ref{tab:auroc-classification-start}
to~\ref{tab:auroc-classification-end}).  Clearly, we do not want to consider
cases where a classifier does not perform better than random: For example,
using the MolT5 foundation model with linear probing on the ClinTox dataset
reaches AUROCs between $0.380$ and $0.454$.  There are 208 pairs (dataset,
model) where at least one of the reported AUROCs of the five splits is at
least $0.6$.  Of these, only two (dataset BBBP, model MolCLR-LP; dataset HIV,
model SMI-TED-LP) have uniform or scaffold split AUROCs higher than any of
the MCES split AUROCs.  Notably, both cases are linear probing of a
foundation model.  As noted above, linear separation of a complex biochemical
property is highly unlikely.


\section{External validation on AqSolDB} \label{app:external}

We train on all $1{,}109$ cleaned ESOL molecules and evaluate on the
$8{,}856$ AqSolDB molecules remaining after removing every ESOL compound by
standardized SMILES.  Table~\ref{tab:external-esol} reports, for each model,
the cross-validation estimate minus the measured external RMSE.  To check
that the absence of hyperparameter tuning does not drive this result, we
repeated the experiment for D-MPNN with a hyperparameter search ($125$ trials
per split) and early stopping, selecting hyperparameters separately under
each split and retraining on all of ESOL with the selected configuration,
over five seeds (Table~\ref{tab:external-dmpnn}); since $\alpha=0.3$ and
$\alpha=0.4$ induce identical folds on ESOL, they yield identical results.
Tuning lowers every cross-validation estimate but leaves their order
unchanged, so the comparison between splits does not depend on the untuned
protocol.  The external row shows a second effect: the split used for model
selection governs what tuning achieves.  Selecting hyperparameters under an
MCES split lowers the external RMSE from $2.415$ to $2.147$, whereas
selection under the uniform or scaffold split leaves it where it was
($2.384$ and $2.423$).  The per-seed values do not overlap between the
uniform and the $\alpha\in\{0.3,0.4\}$ setting.


\clearpage

\section*{Supplementary Figures and Tables}

\begin{table}[htb]
\centering
\caption{\textbf{Dataset cleaning}.  Column `standardized' loss (number in
  brackets) is the number of molecules for which PubChem standardization
  failed; `deduplicated' loss is the number of exact duplicate structures
  and doublets; `valid' loss is the number of molecules with no edges,
  e.g., single atoms and inorganic salts.}
\label{tab:dataset-cleaning}

\small
\begin{tabular}{l r r@{\;}l r@{\;}l r@{\;}l}
\toprule
dataset & published & \multicolumn{2}{c}{standardized} &
\multicolumn{2}{c}{deduplicated} & \multicolumn{2}{c}{valid} \\
  
\midrule

  BACE     & 1{,}513 & 1{,}510 & ($-3$)  & 1{,}510 &         & 1{,}510 &          \\
  BBBP     & 2{,}039 & 2{,}037 & ($-2$)  & 1{,}956 & ($-81$) & 1{,}956 &          \\
  ClinTox  & 1{,}478 & 1{,}474 & ($-4$)  & 1{,}434 & ($-40$) & 1{,}434 &          \\
  HIV      & 41{,}127 & 40{,}938 & ($-189$) & 40{,}935 & ($-3$)& 40{,}932 & ($-3$)\\
  SIDER    & 1{,}427 & 1{,}426 & ($-1$)  & 1{,}426 &         & 1{,}395 & ($-31$)  \\
  ToxCast  & 8{,}576 & 8{,}565 & ($-11$) & 8{,}558 & ($-7$)  & 8{,}543 & ($-15$)  \\
  Tox21    & 7{,}831 & 7{,}810 & ($-21$) & 7{,}801 & ($-9$)  & 7{,}781 & ($-20$)  \\
  ESOL     & 1{,}128 & 1{,}126 & ($-2$)  & 1{,}109 & ($-17$) & 1{,}109 &          \\
  FreeSolv &  642 &  640 & ($-2$)  &  640 &         &  637 & ($-3$)   \\
  Lipo     & 4{,}200 & 4{,}194 & ($-6$)  & 4{,}176 & ($-18$) & 4{,}176 &          \\
\bottomrule
\end{tabular}
\end{table}


\begin{table}[htb]
\centering
\caption{\textbf{Dataset statistics.}  Column `heavy' is the median heavy
  atom count, that is, the number of non-hydrogen atoms of a molecule.
  Datasets sorted by heavy atoms.  We
  report the maximum MCES distances so that no cluster of the unbounded
  method is larger than $\alpha n$, for different values of~$\alpha$.  We
  observe that the first four datasets in the table require extremely small
  values for $\tau$ to guarantee even a large $\alpha=0.5$.  Next, $s(10)/n$
  is the relative cluster size of the largest cluster if we enforce
  $\tau=10$.}
\label{tab:dataset-stats}

\small
\begin{tabular}{lrrrrrrr}
\toprule
dataset & $n$ & heavy & $\tau_*(0.2)$ & $\tau_*(0.3)$ & $\tau_*(0.4)$ &
$\tau_*(0.5)$ & $s(10)/n$ \\
\midrule
FreeSolv &  637 &  8 & 1 & 1 &   1 &   3 & 0.962 \\
ESOL     & 1{,}109 & 12 & 2 & 3 &   3 &   4 & 0.877 \\
ToxCast  & 8{,}543 & 16 & 3 & 3 &   3 & 4.5 & 0.814 \\
Tox21    & 7{,}781 & 16 & 3 & 3 & 3.5 & 4.5 & 0.819 \\[2ex]

HIV      & 40{,}932 & 23 & 5 & 6 &   6 &  7 & 0.743 \\
BBBP     &  1{,}956 & 23 & 6 & 6 &   7 &  8 & 0.705 \\
ClinTox  &  1{,}434 & 23 & 6 & 7 &   8 &  9 & 0.520 \\
SIDER    &  1{,}395 & 25 & 7 & 8 & 9.5 & 10 & 0.453 \\
Lipo     &  4{,}176 & 27 & 7 & 8 &   9 & 10 & 0.429 \\
BACE     &  1{,}510 & 33 & 7 & 7 &  11 & 13 & 0.385 \\
\bottomrule
\end{tabular}
\end{table}


\begin{figure}[htb]
\centering
\includegraphics[width=0.98\linewidth]{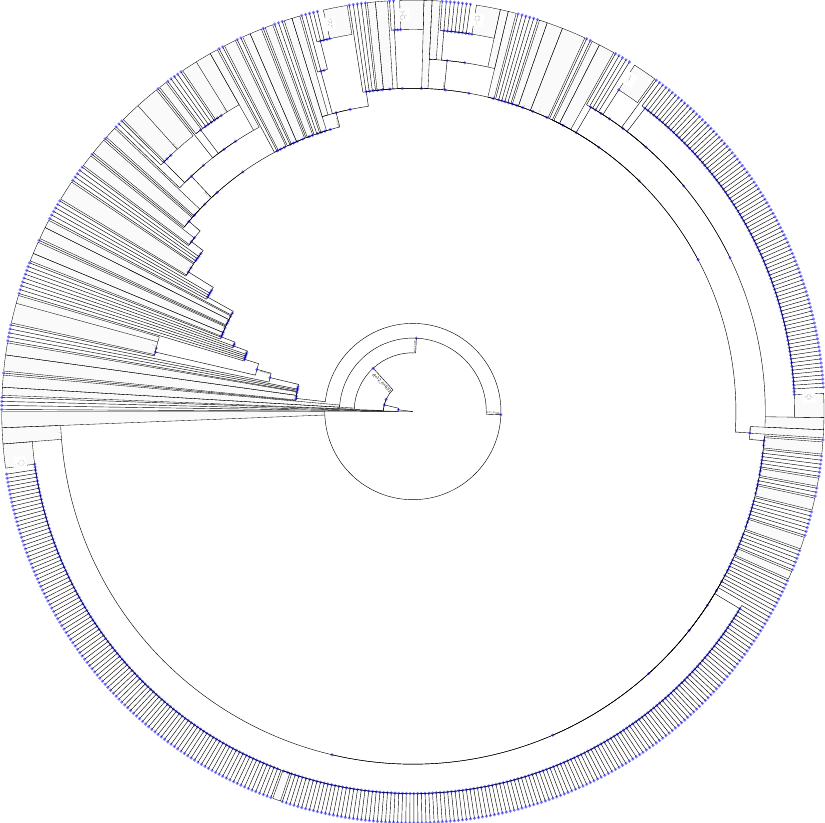}
\caption{\textbf{Dendrogram of the FreeSolv dataset, showing MCES distance
single linkage clusters.}  Notably, the largest cluster consists of a long 
chain of small molecules, a typical chaining effect of single linkage, which 
prevents choosing a suitable cut-off $\tau$.  We use the Environment for
Tree Exploration (ETE) toolkit \citep{huerta-cepas16ete} for visualization.
An interactive version is provided as Jupyter Notebook in the project
repository.}
\label{fig:dendrogram-freesolv}
\end{figure}


\begin{figure}[tb]
\centering
\includegraphics[width=0.95\textwidth]%
                {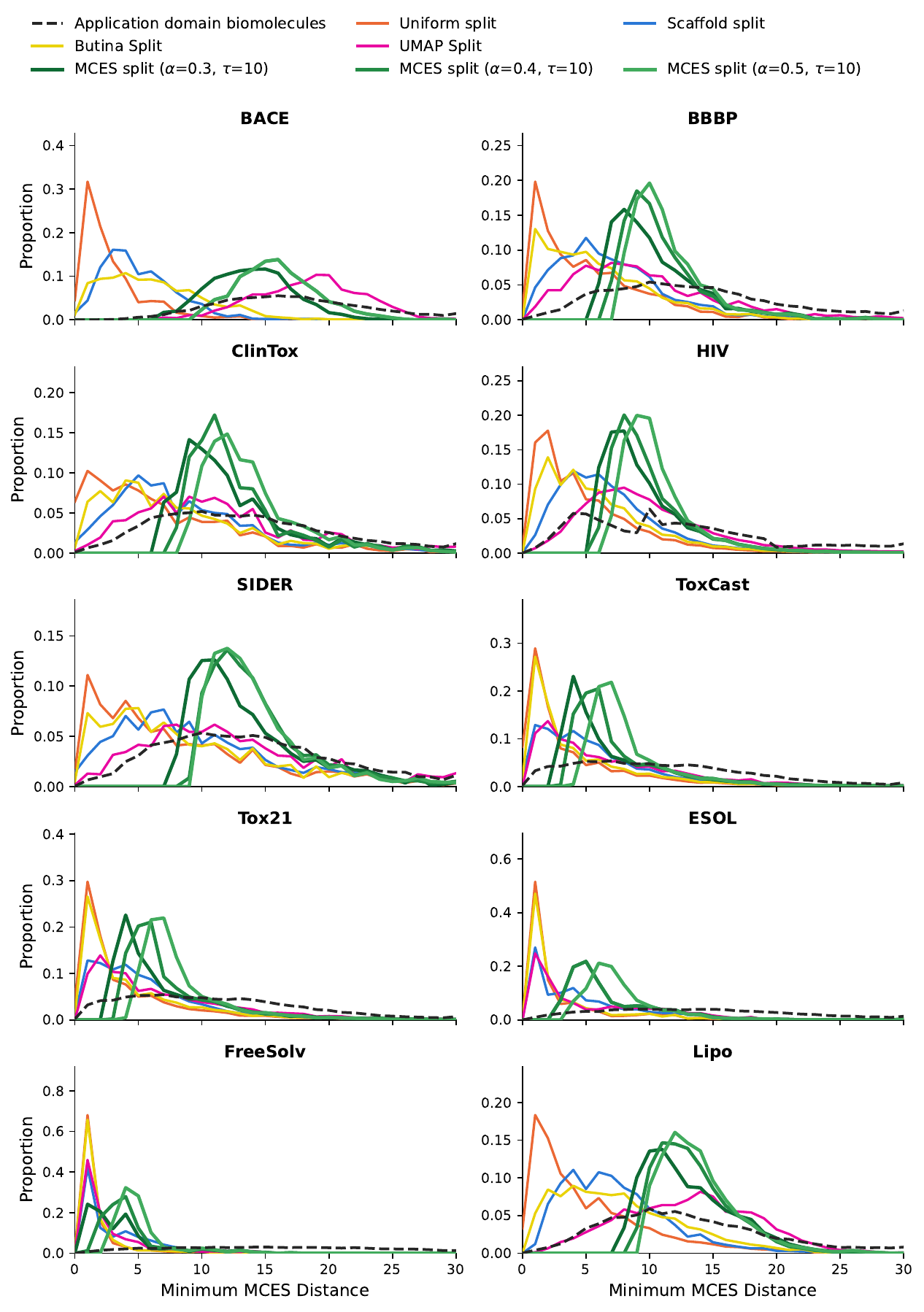}
                
\caption{\textbf{MCES distance distributions.}  Shown are the minimum MCES
  distances between test and train sets for uniform, scaffold, Butina, UMAP
  and MCES splits.  In addition, we show minimum MCES distances between
  dataset and biomolecule reference.  All distances rounded down; note the
  varying y-axis.  For MCES splits, we use $\tau=10$ and $\alpha \in \{0.3,
  0.4, 0.5\}$.  The effective distance threshold can be smaller, see
  Table~\ref{tab:dataset-stats}.  For BACE, $\alpha \in \{0.4, 0.5\}$ results
  in the same distribution; for ESOL this is the case for $\alpha \in \{0.3,
  0.4\}$.  For certain datasets such as FreeSolv, integrating all
  distributions in one plot is hard, see also
  Fig.~\ref{fig:splits-dists-main}.}
\label{fig:splits-dists}
\end{figure}

\begin{figure}[tb]
\centering
\includegraphics[width=0.95\textwidth]%
                {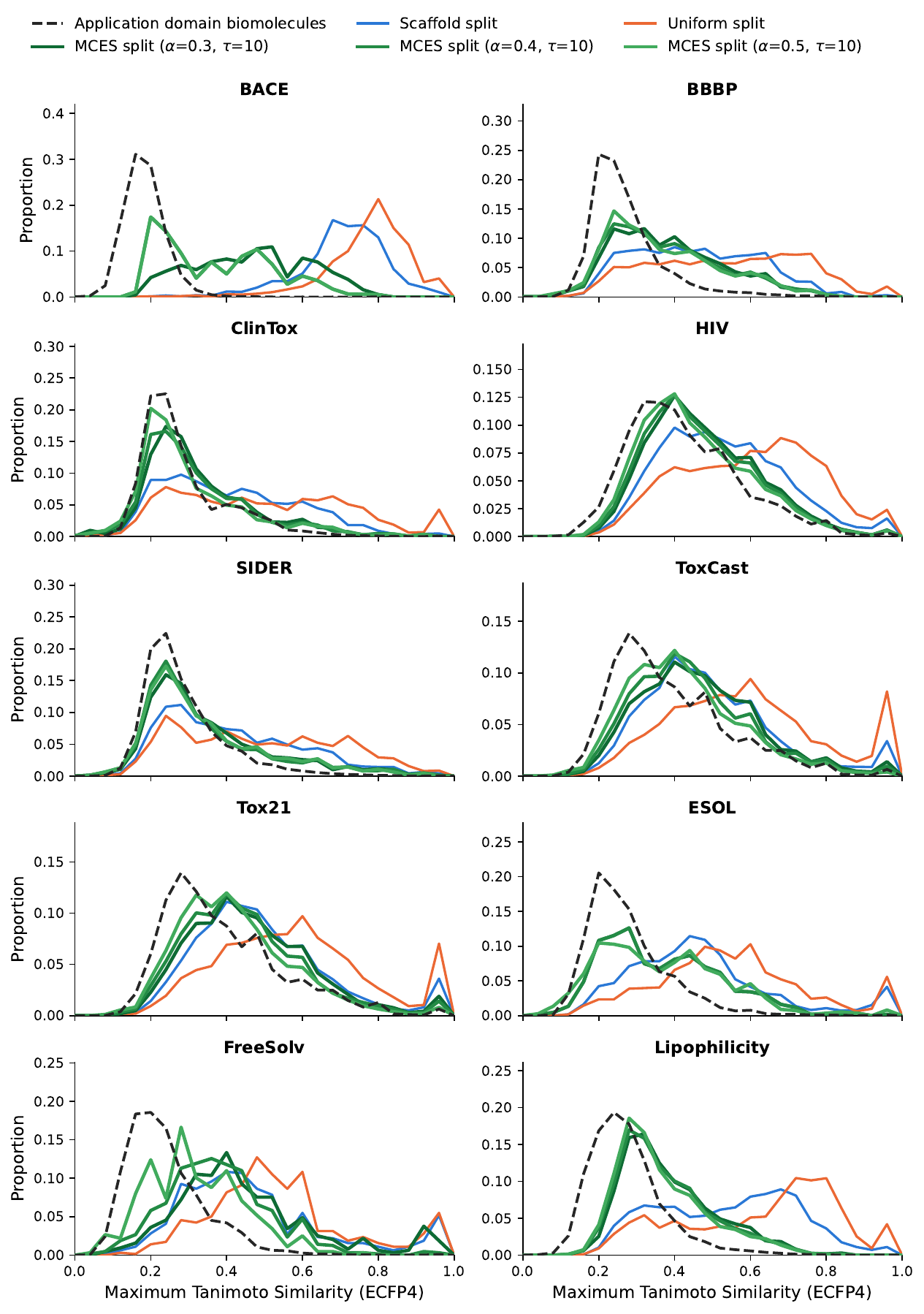}

\caption{\textbf{Tanimoto similarity distributions.}  As
  Fig.~\ref{fig:splits-dists}, but using the maximum ECFP4 Tanimoto
  similarity between each test molecule and the training set in place of the
  minimum MCES distance.  Note that higher similarity corresponds to smaller
  distance, so the axis is reversed with respect to
  Fig.~\ref{fig:splits-dists}.}
\label{fig:splits-dists-tanimoto}
\end{figure}


\begin{table}[tbp]
\centering
\caption{\textbf{MCES distance statistics of different splits for BACE,
    BBBP, ClinTox, HIV, and SIDER.}  For comparison, we also show these
  statistics for the application domain of biomolecules.  Distances are
  the minimum MCES distance from each test molecule to its training set.
  Column `$d=0$' counts molecules with \emph{identical} molecular graph to
  a molecule in the training set; such pairs differ only in
  stereochemistry. Note that the reported mean and median may be lower bounds,
since values above $T = 30$ are also lower bounds.}
\label{tab:foldstats-classification}
\small
\begin{tabular}{lrrrrrr}
\toprule
Distribution & Median dist. & Mean dist. & $d=0$ & $d<3$ & $d<6$ & $d<10$ \\
\midrule
\multicolumn{7}{l}{\textbf{BACE}} \\
Biomolecules      & 18.5 & 20.99 & 0.0\,\% &  0.1\,\% &  1.1\,\% &  7.1\,\% \\
Uniform           &  2.0 &  3.09 & 4.5\,\% & 57.7\,\% & 84.6\,\% & 96.0\,\% \\
Scaffold          &  4.2\makebox[0pt][l]{5} &  5.23 & 1.6\,\% & 18.1\,\% & 60.5\,\% & 91.2\,\% \\
Butina            &  5.0 &  5.41 & 1.2\,\% & 24.7\,\% & 59.7\,\% & 87.0\,\% \\
UMAP              & 12.0 & 11.76 & 0.1\,\% &  2.6\,\% & 10.7\,\% & 36.2\,\% \\
MCES $\alpha=0.3$ & 14.0 & 13.98 & 0.0\,\% &  0.0\,\% &  0.0\,\% &  7.2\,\% \\
MCES $\alpha=0.4$ & 16.0 & 16.28 & 0.0\,\% &  0.0\,\% &  0.0\,\% &  0.0\,\% \\
MCES $\alpha=0.5$ & 16.0 & 16.28 & 0.0\,\% &  0.0\,\% &  0.0\,\% &  0.0\,\% \\
\midrule
\multicolumn{7}{l}{\textbf{BBBP}} \\
Biomolecules      & 14.0 & 16.53 & 0.2\,\% &  1.8\,\% &  9.6\,\% & 27.4\,\% \\
Uniform           &  4.0 &  5.67 & 1.6\,\% & 34.2\,\% & 59.8\,\% & 82.3\,\% \\
Scaffold          &  6.0 &  7.39 & 0.0\,\% & 11.8\,\% & 41.7\,\% & 75.4\,\% \\
Butina            &  5.0 &  6.56 & 0.0\,\% & 23.2\,\% & 52.1\,\% & 78.7\,\% \\
UMAP              &  9.0 & 10.33 & 0.0\,\% &  6.1\,\% & 24.7\,\% & 55.6\,\% \\
MCES $\alpha=0.3$ & 10.0 & 10.82 & 0.0\,\% &  0.0\,\% &  0.0\,\% & 49.4\,\% \\
MCES $\alpha=0.4$ & 10.0 & 11.41 & 0.0\,\% &  0.0\,\% &  0.0\,\% & 38.4\,\% \\
MCES $\alpha=0.5$ & 11.0 & 11.74 & 0.0\,\% &  0.0\,\% &  0.0\,\% & 28.3\,\% \\
\midrule
\multicolumn{7}{l}{\textbf{ClinTox}} \\
Biomolecules      & 14.0 & 16.13 & 0.2\,\% &  1.9\,\% &  9.5\,\% & 28.6\,\% \\
Uniform           &  6.0 &  7.47 & 6.4\,\% & 25.7\,\% & 49.9\,\% & 70.8\,\% \\
Scaffold          &  8.0 &  9.58 & 1.4\,\% &  8.9\,\% & 32.6\,\% & 61.0\,\% \\
Butina            &  7.0 &  9.09 & 1.0\,\% & 15.3\,\% & 40.4\,\% & 64.9\,\% \\
UMAP              & 10.0 & 11.30 & 2.0\,\% &  8.6\,\% & 25.2\,\% & 49.0\,\% \\
MCES $\alpha=0.3$ & 11.0 & 12.75 & 0.0\,\% &  0.0\,\% &  0.0\,\% & 29.1\,\% \\
MCES $\alpha=0.4$ & 12.0 & 13.61 & 0.0\,\% &  0.0\,\% &  0.0\,\% & 15.5\,\% \\
MCES $\alpha=0.5$ & 13.0 & 14.17 & 0.0\,\% &  0.0\,\% &  0.0\,\% &  4.5\,\% \\
  \midrule
  \multicolumn{7}{l}{\textbf{HIV}} \\
Biomolecules      & 17.0 & 17.39 & 0.8\,\% &  3.5\,\% & 18.4\,\% & 32.5\,\% \\
Uniform           &  4.0 &  5.21 & 0.8\,\% & 34.6\,\% & 64.5\,\% & 86.4\,\% \\
Scaffold          &  6.0 &  7.15 & 0.1\,\% &  9.7\,\% & 42.6\,\% & 78.6\,\% \\
Butina            &  5.0 &  6.24 & 0.1\,\% & 23.4\,\% & 54.7\,\% & 81.8\,\% \\
UMAP              &  9.0 & 10.38 & 0.0\,\% &  2.5\,\% & 18.3\,\% & 54.3\,\% \\
MCES $\alpha=0.3$ &  9.0 &  9.88 & 0.0\,\% &  0.0\,\% &  0.0\,\% & 60.6\,\% \\
MCES $\alpha=0.4$ &  9.0 & 10.24 & 0.0\,\% &  0.0\,\% &  0.0\,\% & 56.2\,\% \\
MCES $\alpha=0.5$ & 10.0 & 10.91 & 0.0\,\% &  0.0\,\% &  0.0\,\% & 41.6\,\% \\
\midrule
\multicolumn{7}{l}{\textbf{SIDER}} \\
Biomolecules      & 14.0 & 15.69 & 0.2\,\% &  1.6\,\% &  8.5\,\% & 26.6\,\% \\
Uniform           &  7.0 &  9.38 & 1.4\,\% & 20.7\,\% & 42.9\,\% & 62.4\,\% \\
Scaffold          &  9.0 & 11.29 & 1.4\,\% &  9.0\,\% & 26.7\,\% & 53.5\,\% \\
Butina            &  8.0 & 10.83 & 0.5\,\% & 13.8\,\% & 35.6\,\% & 56.8\,\% \\
UMAP              & 12.0 & 19.04 & 0.1\,\% &  2.7\,\% & 13.4\,\% & 35.1\,\% \\
MCES $\alpha=0.3$ & 13.0 & 14.87 & 0.0\,\% &  0.0\,\% &  0.0\,\% & 13.8\,\% \\
MCES $\alpha=0.4$ & 14.0 & 15.49 & 0.0\,\% &  0.0\,\% &  0.0\,\% &  0.9\,\% \\
MCES $\alpha=0.5$ & 14.0 & 15.53 & 0.0\,\% &  0.0\,\% &  0.0\,\% &  0.0\,\% \\
\bottomrule
\end{tabular}
\end{table}


\begin{table}[tbp]
\centering
\caption{\textbf{MCES distance statistics of different splits for ToxCast,
    Tox21, ESOL, FreeSolv, and Lipo.}  Column descriptions as in
  Table~\ref{tab:foldstats-classification}.
  Note that the reported mean and median may be lower bounds,
since values above $T = 30$ are also lower bounds.}
\label{tab:foldstats-regression}
\small
\begin{tabular}{lrrrrrr}
\toprule
Distribution & Median dist. & Mean dist. & $d=0$ & $d<3$ & $d<6$ & $d<10$ \\
\midrule
\multicolumn{7}{l}{\textbf{ToxCast}} \\
Biomolecules      & 11.0 & 12.93 & 1.0\,\% &  8.4\,\% & 22.7\,\% & 42.7\,\% \\
Uniform           &  2.0 &  4.28 & 8.3\,\% & 54.1\,\% & 73.7\,\% & 87.5\,\% \\
Scaffold          &  5.0 &  6.05 & 2.0\,\% & 26.9\,\% & 58.3\,\% & 82.1\,\% \\
Butina            &  3.0 &  5.04 & 1.4\,\% & 46.9\,\% & 69.1\,\% & 84.9\,\% \\
UMAP              &  5.0 &  7.50 & 0.1\,\% & 25.0\,\% & 50.6\,\% & 71.7\,\% \\
MCES $\alpha=0.3$ &  6.0 &  7.42 & 0.0\,\% &  0.0\,\% & 49.6\,\% & 75.9\,\% \\
MCES $\alpha=0.4$ &  6.0 &  7.95 & 0.0\,\% &  0.0\,\% & 35.3\,\% & 75.8\,\% \\
  MCES $\alpha=0.5$ &  7.0 &  8.77 & 0.0\,\% &  0.0\,\% & 10.7\,\% & 75.1\,\% \\
  \midrule
  \multicolumn{7}{l}{\textbf{Tox21}} \\
Biomolecules      & 11.0 & 12.96 & 1.0\,\% &  8.2\,\% & 22.4\,\% & 42.7\,\% \\
Uniform           &  2.0 &  4.43 & 4.1\,\% & 51.9\,\% & 73.2\,\% & 87.5\,\% \\
Scaffold          &  5.0 &  6.02 & 1.0\,\% & 26.0\,\% & 58.4\,\% & 82.8\,\% \\
Butina            &  3.0 &  4.98 & 1.1\,\% & 45.8\,\% & 68.9\,\% & 85.4\,\% \\
UMAP              &  5.0 &  7.47 & 0.0\,\% & 23.8\,\% & 50.4\,\% & 72.2\,\% \\
MCES $\alpha=0.3$ &  6.0 &  7.37 & 0.0\,\% &  0.0\,\% & 49.4\,\% & 76.5\,\% \\
MCES $\alpha=0.4$ &  6.0 &  7.88 & 0.0\,\% &  0.0\,\% & 34.9\,\% & 76.5\,\% \\
MCES $\alpha=0.5$ &  7.0 &  8.68 & 0.0\,\% &  0.0\,\% & 11.1\,\% & 75.7\,\% \\
\midrule
\multicolumn{7}{l}{\textbf{ESOL}} \\
Biomolecules      & 16.0 & 18.46 & 0.2\,\% &  3.0\,\% & 11.4\,\% & 26.3\,\% \\
Uniform           &  1.0 &  3.13 & 0.4\,\% & 66.9\,\% & 83.6\,\% & 91.5\,\% \\
Scaffold          &  4.0 &  4.93 & 0.0\,\% & 36.4\,\% & 65.7\,\% & 85.6\,\% \\
Butina            &  2.0 &  3.32 & 0.0\,\% & 64.6\,\% & 81.2\,\% & 91.7\,\% \\
UMAP              &  4.0 &  5.66 & 0.0\,\% & 41.0\,\% & 59.4\,\% & 77.3\,\% \\
MCES $\alpha=0.3$ &  6.0 &  7.02 & 0.0\,\% &  0.0\,\% & 48.3\,\% & 78.8\,\% \\
MCES $\alpha=0.4$ &  6.0 &  7.02 & 0.0\,\% &  0.0\,\% & 48.3\,\% & 78.8\,\% \\
MCES $\alpha=0.5$ &  7.0 &  7.90 & 0.0\,\% &  0.0\,\% & 17.5\,\% & 78.9\,\% \\
\midrule
\multicolumn{7}{l}{\textbf{FreeSolv}} \\
Biomolecules      & 20.5 & 26.22 & 0.1\,\% &  2.2\,\% &  8.7\,\% & 19.2\,\% \\
Uniform           &  1.0 &  1.84 & 0.6\,\% & 84.8\,\% & 94.3\,\% & 98.1\,\% \\
Scaffold          &  2.0 &  3.21 & 0.0\,\% & 54.8\,\% & 81.8\,\% & 96.2\,\% \\
Butina            &  1.0 &  1.92 & 0.0\,\% & 82.7\,\% & 93.9\,\% & 98.1\,\% \\
UMAP              &  2.0 &  2.86 & 0.0\,\% & 65.9\,\% & 87.9\,\% & 95.1\,\% \\
MCES $\alpha=0.3$ &  3.0 &  3.71 & 0.0\,\% & 43.8\,\% & 84.6\,\% & 92.5\,\% \\
MCES $\alpha=0.4$ &  4.0 &  4.33 & 0.0\,\% & 19.0\,\% & 84.5\,\% & 93.1\,\% \\
MCES $\alpha=0.5$ &  5.0 &  5.18 & 0.0\,\% &  0.0\,\% & 76.9\,\% & 92.9\,\% \\
\midrule
\multicolumn{7}{l}{\textbf{Lipo}} \\
Biomolecules      & 14.0 & 18.69 & 0.2\,\% &  1.3\,\% &  8.0\,\% & 26.5\,\% \\
Uniform           &  4.0 &  5.36 & 3.3\,\% & 36.9\,\% & 62.1\,\% & 83.4\,\% \\
Scaffold          &  7.0 &  7.52 & 0.0\,\% &  7.8\,\% & 36.6\,\% & 74.2\,\% \\
Butina            &  7.0 &  7.42 & 0.0\,\% & 16.5\,\% & 41.9\,\% & 71.7\,\% \\
UMAP              & 13.0 & 13.33 & 0.0\,\% &  0.8\,\% &  7.0\,\% & 26.2\,\% \\
MCES $\alpha=0.3$ & 12.0 & 13.06 & 0.0\,\% &  0.0\,\% &  0.0\,\% & 13.2\,\% \\
MCES $\alpha=0.4$ & 13.0 & 13.67 & 0.0\,\% &  0.0\,\% &  0.0\,\% &  3.4\,\% \\
MCES $\alpha=0.5$ & 13.5 & 14.01 & 0.0\,\% &  0.0\,\% &  0.0\,\% &  0.0\,\% \\
\bottomrule
\end{tabular}
\end{table}

\begin{figure}[htb]
\centering
\includegraphics[width=0.98\linewidth]{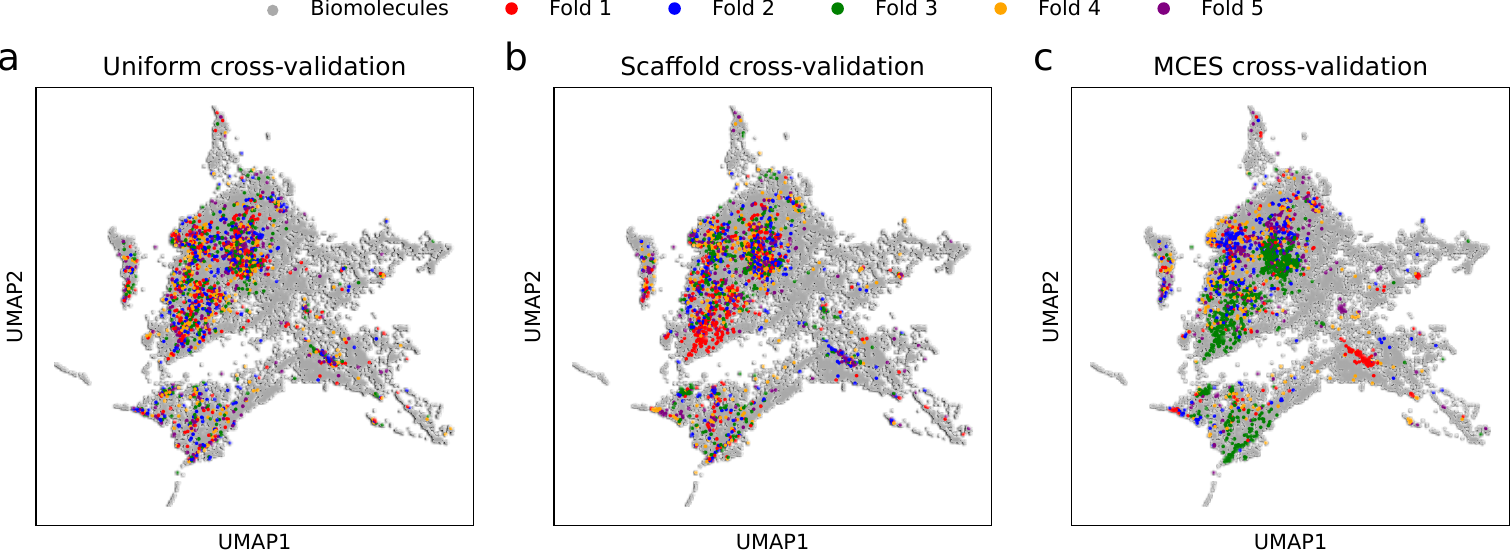}
\caption{\textbf{UMAP plot for BBBP showing three different split methods}.
MCES cross-validation folds increase separation between
  structurally similar molecules, as visualized via Uniform Manifold
  Approximation and Projection (UMAP) \citep{mcinnes20umap}. We use the
  BBBP dataset as example; the subsample of 20k biomolecules is used as
  the background distribution, mirroring the desired application domain, onto
  which UMAP embeddings are projected, as described in
  \cite{kretschmer25coverage}. We show (a)~uniform, (b)~scaffold, and
  (c)~MCES split, with 5-fold cross-validation.}
\label{fig:umap}
\end{figure}


\begin{figure}[htb]
\centering
\includegraphics[width=0.75\linewidth]{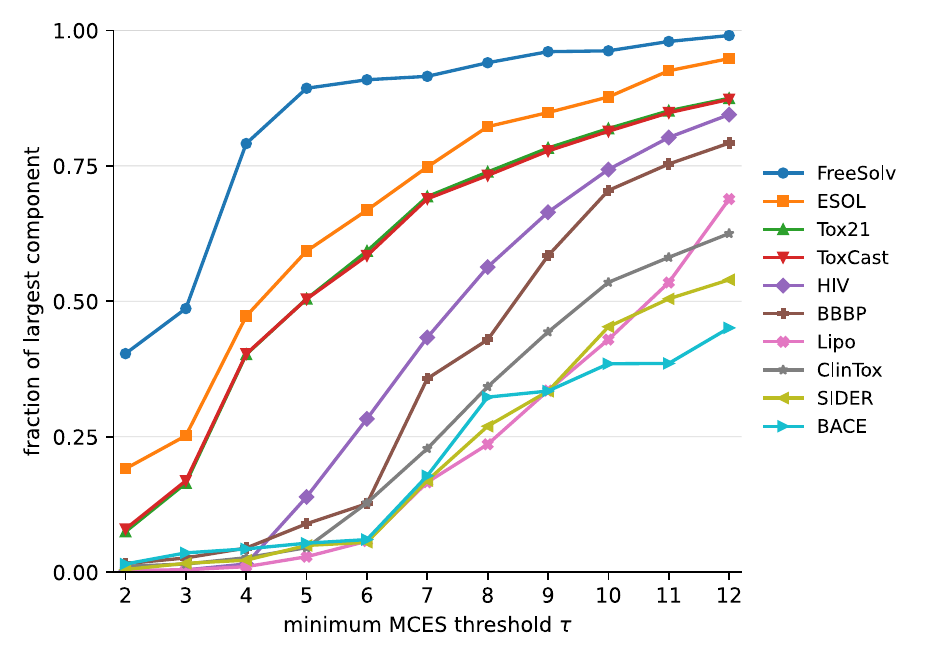}
\caption{\textbf{Size of the largest cluster for different datasets and
    distance thresholds.}  Largest connected component, as a fraction of $n$,
  produced by single-linkage clustering as a function of $\tau$. Two groups
  of datasets emerge: For the first group, this fraction stays small up to
  $\tau \approx 6$ before growing gradually; for the second, the fraction
  grows sharply starting at $\tau=3$.}
\label{fig:largest-component}
\end{figure}


\begin{figure}[tb]
\centering
\includegraphics[width=0.95\textwidth]%
{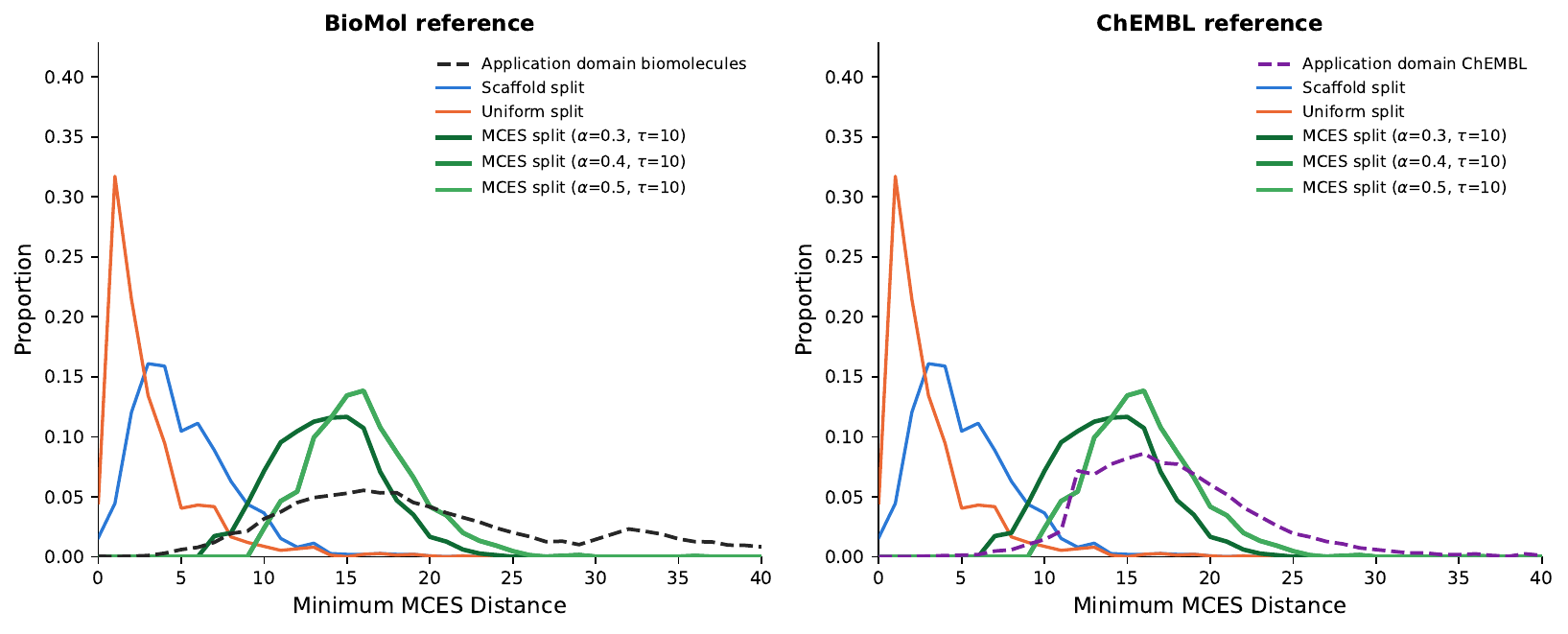}
\caption{\textbf{MCES distance distributions.}  Shown are the minimum MCES
  distances between test and train sets for uniform, scaffold, and MCES
  splits for the BACE dataset. Here, we compare biomolecules as application
  domain to small molecules from the ChEMBL database, as the arguably more
  natural application domain. For ChEMBL, we use the subsample of 20,000
  structures from \cite{kretschmer25coverage}, see Supplementary Fig.~11
  there for details.  All distances rounded down; note the varying y-axis.
  For MCES splits we use $\tau=10$ and $\alpha \in \{0.3, 0.4, 0.5\}$.
  Notably, some distances are below the threshold $\tau=10$ even for MCES
  splits.}
\label{fig:splits-dists-bace-chembl}
\end{figure}


\begin{figure}[htb]
\centering
\includegraphics[width=0.95\linewidth]{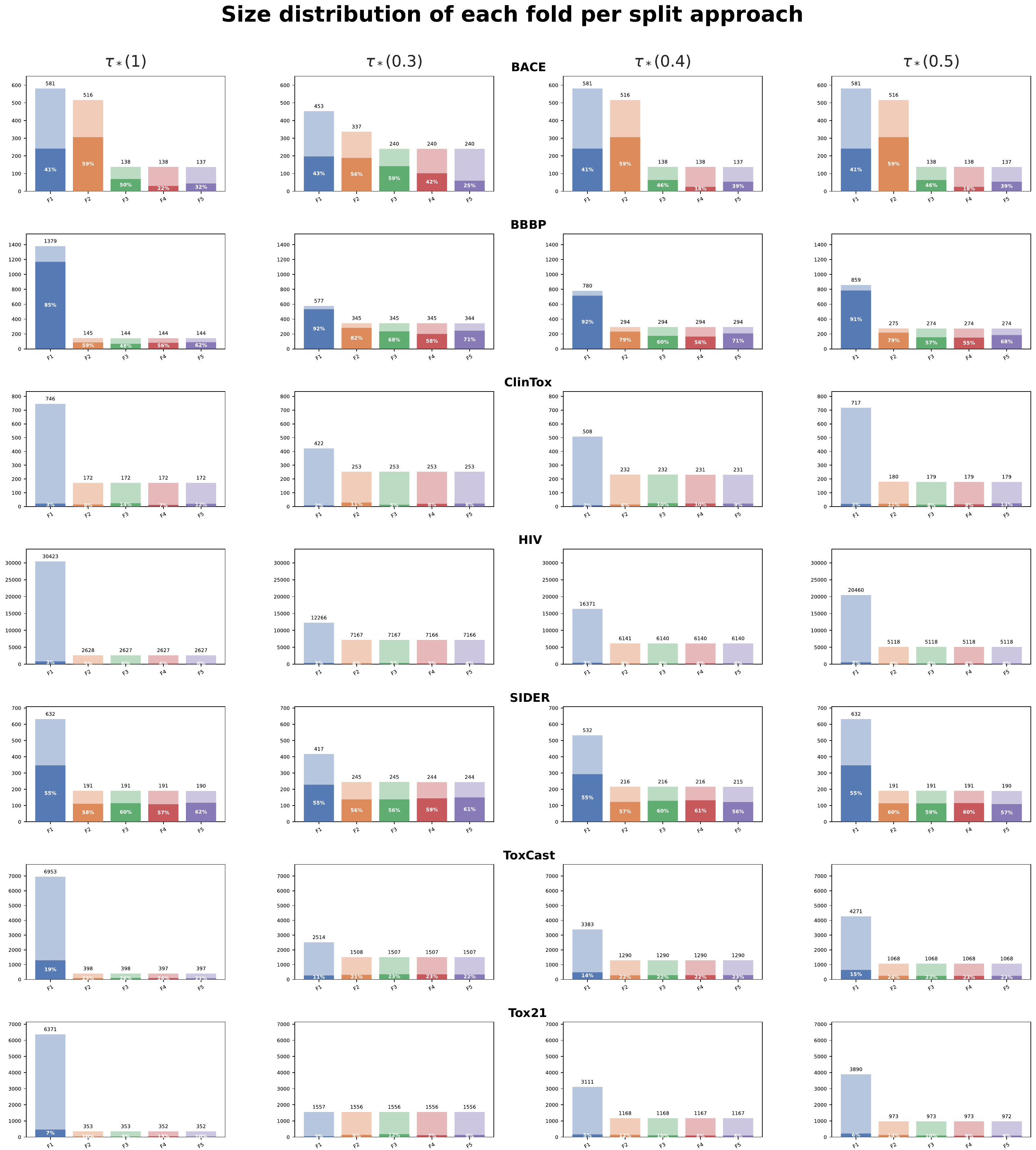}
\caption{\textbf{Comparison of different MCES splits for classification datasets, with respect to how balanced the folds are}.
Each bar shows the size of one fold, with the shaded portion giving the positive-label
fraction. Shown are all classification datasets with $\alpha \in \{0.3, 0.4,
0.5, 1\}$ and $\tau=10$.  The effective distance threshold can be
  smaller, see Table~\ref{tab:dataset-stats}.}
\label{fig:barplots-class}
\end{figure}


\begin{figure}[htb]
\centering
\includegraphics[width=0.95\linewidth]{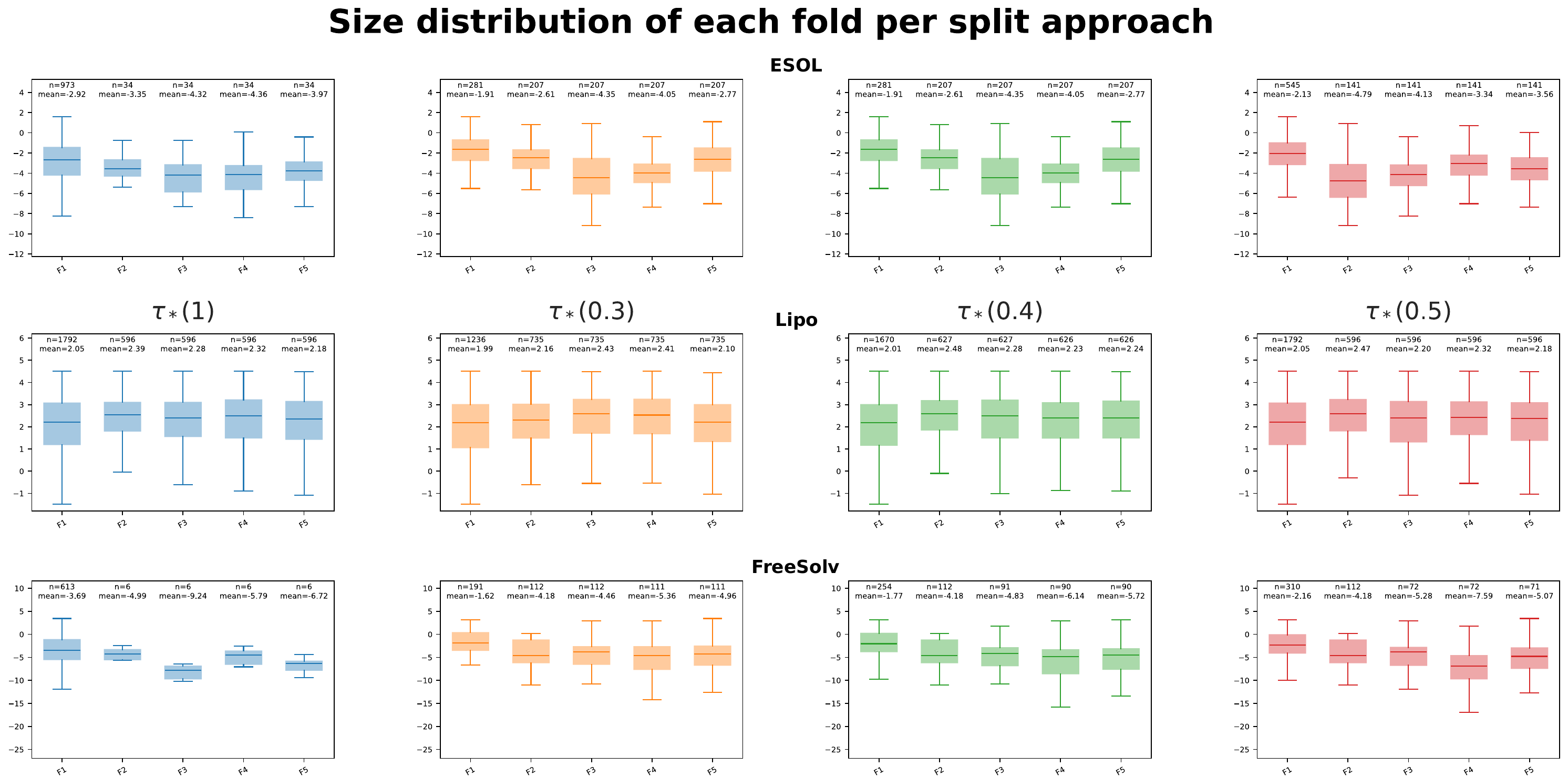}
\caption{\textbf{Comparison of different MCES splits for regression datasets, with respect to how balanced the
  folds are}.  Each box shows the label distribution of one fold, annotated
  with fold size and mean.  Shown are all regression datasets with
  $\alpha \in \{0.3, 0.4, 0.5, 1\}$ and $\tau=10$.  The effective distance threshold
  can be smaller, see Table~\ref{tab:dataset-stats}.}
\label{fig:barplots-reg}
\end{figure}


\begin{table}[htbp]
\centering
\caption{ \textbf{Structural exposure between pretraining and evaluation data}. 
  Column $n$ is the number of unique keys per dataset. GROVER's
  column is a range, not an exact measurement. MolT5's column includes the
  ChEBI-20 train split used for fine-tuning. The last row pools all
  evaluation molecules showing the per-molecule overlap rate.
}
\label{tab:pretrain-overlap}
\scriptsize
\setlength{\tabcolsep}{2.2pt}
\begin{tabular}{l *{10}{r}}
\toprule
              &     $n$ & ChemBERTa-2 & CLAMP &     GROVER & MolBERT & MolCLR & MoLFormer & MolT5 & SMI-TED & Uni-Mol \\
\midrule
BACE          &    1{,}510 &        39.5 &  20.7 &   0.0--29.9 &    25.8 &    5.0 &      34.4 &   0.8 &    34.4 &    29.7 \\
BBBP          &    1{,}956 &        22.8 &  30.8 &   0.5--83.3 &    45.4 &    2.5 &      69.3 &   27.5 &    63.8 &    84.0 \\
ClinTox       &    1{,}434 &        45.0 &  21.0 &   0.6--45.7 &    17.0 &    5.5 &      81.1 &   36.2 &    48.0 &    46.0 \\
HIV           &   40{,}932 &        67.3 &  82.3 &   0.2--48.3 &    49.4 &    8.7 &      97.8 &   3.0 &    97.6 &    55.7 \\
SIDER         &    1{,}395 &        32.8 &  56.6 &   0.4--71.9 &    50.1 &    3.4 &      82.6 &   35.7 &    78.2 &    72.7 \\
ToxCast       &    8{,}543 &        36.7 &  62.8 &   0.4--94.6 &    49.5 &    5.1 &      85.7 &   27.9 &    79.2 &    95.9 \\
Tox21         &    7{,}781 &        42.0 &  59.7 &   0.5--91.6 &    57.2 &    6.1 &      87.0 &   30.5 &    79.0 &    92.5 \\
ESOL          &    1{,}109 &        59.2 &  72.0 &   0.2--77.3 &    62.6 &    9.6 &      98.8 &   37.9 &    98.4 &    89.6 \\
FreeSolv      &     637 &        23.9 &  67.8 &   0.0--77.4 &    53.5 &    3.6 &      96.4 &   37.4 &    90.6 &    95.4 \\
Lipo          &    4{,}176 &        39.2 &  50.3 &   0.3--98.2 &    57.7 &    5.1 &      75.2 &   12.1 &    73.0 &    98.2 \\
\midrule
weighted avg. &   69{,}467 &        55.5 &  70.6 &   0.3--63.6 &    49.8 &    7.3 &      90.9 &   12.6 &    88.0 &    68.6 \\
\bottomrule
\end{tabular}
\end{table}

\begin{figure}[htb]
\centering
\includegraphics[width=0.75\linewidth]{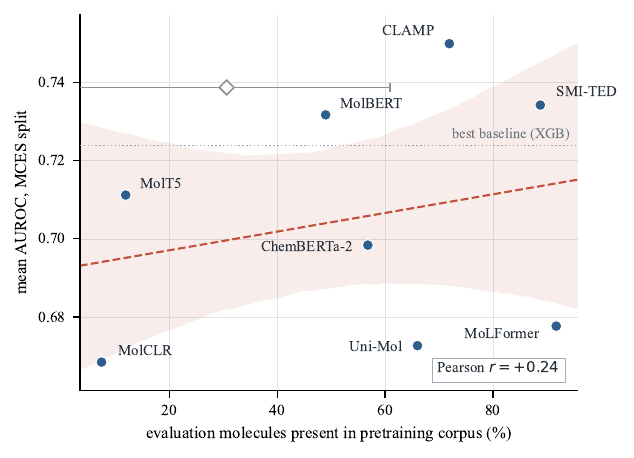}
\caption{\textbf{Structural exposure between pretraining
and evaluation data against model effectiveness}. Both axes use the seven
classification datasets. The horizontal axis is the per-molecule InChIKey
overlap pooled over BACE, BBBP, ClinTox, HIV, SIDER, Tox21 and ToxCast.
The vertical axis is the $\alpha=0.3$ column of Table~\ref{tab:mean-model-auc}:
mean AUROC under the MCES split at $\tau=10$, using the same probe head per
foundation model as that table. Dashed line is an ordinary least squares fit,
shaded band a bootstrap 90\,\% interval. GROVER (open diamond) is a bracket
on this same pool rather than a measured value and is excluded from the fit.}
\label{fig:overlapvsauc}
\end{figure}

\begin{table}[htb]
\centering
\caption{\textbf{Deviation of the cross-validation estimate from the measured
  external RMSE}, for the five baseline models (top) and the nine foundation
  models with frozen weights and the head selected in
  Table~\ref{tab:mean-model-auc} (bottom), trained on ESOL and evaluated
  on non-ESOL molecules of AqSolDB.  Entries are the
  cross-validation RMSE minus the external RMSE, so negative values indicate
  an over-optimistic estimate.  The rows labeled mean $\abs{\cdot}$ give the
  mean absolute deviation within each block.}
\label{tab:external-esol}

\begin{tabular}{l c c c c c}
\toprule
 & & & & \multicolumn{2}{c}{MCES split} \\
\cmidrule(lr){5-6}
\textbf{Model} & \textbf{External RMSE} & \textbf{Uniform} & \textbf{Scaffold} & $\boldsymbol{\alpha=0.3/0.4}$ & $\boldsymbol{\alpha=0.5}$ \\
\midrule
XGB    & $1.848$ & $-0.70$ & $-0.33$ & $-0.06$ & $+0.07$ \\
RF     & $1.934$ & $-0.74$ & $-0.28$ & $-0.00$ & $+0.08$ \\
GCN    & $2.009$ & $-0.56$ & $-0.38$ & $-0.39$ & $+0.06$ \\
kNN    & $2.030$ & $-0.76$ & $-0.25$ & $+0.18$ & $+0.25$ \\
D-MPNN & $2.415$ & $-1.50$ & $-1.43$ & $-1.30$ & $-0.84$ \\
\midrule
mean $\abs{\cdot}$ & & $0.85$ & $0.53$ & $0.39$ & $0.26$ \\
\midrule
MolBERT (MLP)   & $1.502$ & $-0.92$ & $-0.80$ & $-0.75$ & $-0.64$ \\
GROVER (MLP)    & $1.615$ & $-0.94$ & $-0.66$ & $-0.50$ & $-0.26$ \\
CLAMP (MLP)     & $1.633$ & $-0.80$ & $-0.67$ & $-0.65$ & $-0.57$ \\
MolT5 (MLP)     & $1.676$ & $-0.93$ & $-0.84$ & $-0.74$ & $-0.62$ \\
Uni-Mol (MLP)   & $1.681$ & $-0.92$ & $-0.80$ & $-0.72$ & $-0.61$ \\
MoLFormer (MLP) & $1.757$ & $-0.83$ & $-0.70$ & $-0.55$ & $-0.32$ \\
SMI-TED (RF)    & $1.760$ & $-0.93$ & $-0.79$ & $-0.58$ & $-0.51$ \\
ChemBERTa-2 (MLP) & $1.761$ & $-1.09$ & $-1.03$ & $-0.84$ & $-0.73$ \\
MolCLR (RF)     & $2.391$ & $-1.31$ & $-1.09$ & $-0.86$ & $-0.67$ \\
\midrule
mean $\abs{\cdot}$ & & $0.96$ & $0.82$ & $0.69$ & $0.55$ \\
\bottomrule
\end{tabular}
\end{table}

\begin{table}[htb]
\centering
\caption{\textbf{D-MPNN with a hyperparameter search and early stopping},
  tuned separately under each split on ESOL and evaluated on non-ESOL molecules of AqSolDB.
  Cross-validation is the mean over the five
  folds; external values are the mean over five seeds.  For reference, the
  untuned D-MPNN reaches an external RMSE of $2.415$.}
\label{tab:external-dmpnn}

\begin{tabular}{l c c c c}
\toprule
 & & & \multicolumn{2}{c}{MCES split} \\
\cmidrule(lr){4-5}
 & \textbf{Uniform} & \textbf{Scaffold} & $\boldsymbol{\alpha=0.3/0.4}$ & $\boldsymbol{\alpha=0.5}$ \\
\midrule
Cross-validation & \hmpm{0.627}{0.033} & \hmpm{0.709}{0.061} & \hmpm{0.867}{0.072} & \hmpm{1.016}{0.170} \\
External RMSE    & \hmpm{2.384}{0.053} & \hmpm{2.423}{0.087} & \hmpm{2.147}{0.038} & \hmpm{2.200}{0.101} \\
\midrule
Deviation        & $-1.76$ & $-1.71$ & $-1.28$ & $-1.18$ \\
\bottomrule
\end{tabular}
\end{table}

\begin{table}[htb]
\centering
\caption{\textbf{AUROC values for the Butina and UMAP splits}, averaged over
  all seven classification datasets.  Columns complement
  Table~\ref{tab:mean-model-auc}, which reports the uniform, scaffold and
  MCES splits; aggregation, head selection and the meaning of $\pm$ are
  identical to that table.}
\label{tab:mean-model-auc-butina-umap}

\begin{tabular}{l l c c}
\toprule
\textbf{Model} & \textbf{Head} & \textbf{Butina} & \textbf{UMAP} \\
\midrule
XGB          &      & \hmpm{0.793}{0.025} & \hmpm{0.675}{0.057} \\
RF           &      & \hmpm{0.786}{0.026} & \hmpm{0.682}{0.047} \\
GCN          &      & \hmpm{0.776}{0.023} & \hmpm{0.655}{0.048} \\
D-MPNN       &      & \hmpm{0.750}{0.025} & \hmpm{0.649}{0.076} \\
kNN          &      & \hmpm{0.737}{0.024} & \hmpm{0.603}{0.057} \\
\addlinespace
CLAMP        & MLP  & \hmpm{0.808}{0.028} & \hmpm{0.750}{0.036} \\
MolBERT      & MLP  & \hmpm{0.807}{0.018} & \hmpm{0.701}{0.058} \\
GROVER       & MLP  & \hmpm{0.811}{0.023} & \hmpm{0.706}{0.056} \\
SMI-TED      & RF   & \hmpm{0.803}{0.022} & \hmpm{0.721}{0.049} \\
MolT5        & MLP  & \hmpm{0.776}{0.024} & \hmpm{0.702}{0.057} \\
MoLFormer    & MLP  & \hmpm{0.748}{0.022} & \hmpm{0.680}{0.050} \\
ChemBERTa-2  & MLP  & \hmpm{0.778}{0.026} & \hmpm{0.671}{0.051} \\
Uni-Mol      & MLP  & \hmpm{0.756}{0.024} & \hmpm{0.673}{0.053} \\
MolCLR       & RF   & \hmpm{0.742}{0.019} & \hmpm{0.616}{0.064} \\
\bottomrule
\end{tabular}
\end{table}

\clearpage


\begin{table}[htbp]
  \centering
  \footnotesize
  \setlength{\tabcolsep}{3pt}
  \caption{\textbf{AUROC values averaged over all seven classification datasets for
    all models and all splitting methods}. Using $\tau=10$ and three values of
    $\alpha$ for our MCES split. Each entry is the mean over folds weighted by
    fold size, averaged over the seven classification datasets; $\pm$ is the
    corresponding weighted standard deviation over folds, likewise averaged
    over datasets. Foundation models are shown with each of the three heads
    separately.}
  \label{tab:mean-model-auc-full}

  \begin{tabular}{l l c c c c c}
    \toprule
     & & & & \multicolumn{3}{c}{MCES} \\
    \cmidrule(lr){5-7}
    \textbf{Model} & \textbf{Head} & \textbf{Uniform} & \textbf{Scaffold} & $\boldsymbol{\alpha=0.3}$ & $\boldsymbol{\alpha=0.4}$ & $\boldsymbol{\alpha=0.5}$ \\
    \midrule
    XGB                             &       & \hmpm{0.809}{0.019} & \hmpm{0.782}{0.032} & \hmpm{0.724}{0.044} & \hmpm{0.721}{0.038} & \hmpm{0.709}{0.046} \\
    RF                              &       & \hmpm{0.802}{0.022} & \hmpm{0.776}{0.026} & \hmpm{0.714}{0.051} & \hmpm{0.708}{0.048} & \hmpm{0.698}{0.058} \\
    GCN                             &       & \hmpm{0.787}{0.026} & \hmpm{0.767}{0.029} & \hmpm{0.706}{0.054} & \hmpm{0.702}{0.047} & \hmpm{0.685}{0.063} \\
    D-MPNN                          &       & \hmpm{0.758}{0.019} & \hmpm{0.744}{0.031} & \hmpm{0.691}{0.065} & \hmpm{0.691}{0.063} & \hmpm{0.664}{0.079} \\
    kNN                             &       & \hmpm{0.757}{0.028} & \hmpm{0.730}{0.030} & \hmpm{0.676}{0.053} & \hmpm{0.674}{0.046} & \hmpm{0.664}{0.047} \\
    \addlinespace
    \multirow{3}{*}{CLAMP}          & LP    & \hmpm{0.759}{0.018} & \hmpm{0.749}{0.026} & \hmpm{0.701}{0.052} & \hmpm{0.692}{0.049} & \hmpm{0.691}{0.047} \\
                                    & MLP   & \hmpm{0.816}{0.019} & \hmpm{0.799}{0.032} & \hmpm{0.750}{0.052} & \hmpm{0.738}{0.055} & \hmpm{0.733}{0.059} \\
                                    & RF    & \hmpm{0.819}{0.016} & \hmpm{0.797}{0.027} & \hmpm{0.733}{0.057} & \hmpm{0.722}{0.063} & \hmpm{0.717}{0.057} \\
    \addlinespace
    \multirow{3}{*}{MolBERT}        & LP    & \hmpm{0.796}{0.019} & \hmpm{0.780}{0.028} & \hmpm{0.737}{0.039} & \hmpm{0.731}{0.038} & \hmpm{0.721}{0.043} \\
                                    & MLP   & \hmpm{0.817}{0.023} & \hmpm{0.792}{0.027} & \hmpm{0.732}{0.048} & \hmpm{0.732}{0.045} & \hmpm{0.724}{0.058} \\
                                    & RF    & \hmpm{0.814}{0.017} & \hmpm{0.790}{0.025} & \hmpm{0.735}{0.038} & \hmpm{0.724}{0.043} & \hmpm{0.710}{0.053} \\
    \addlinespace
    \multirow{3}{*}{GROVER}         & LP    & \hmpm{0.792}{0.021} & \hmpm{0.771}{0.026} & \hmpm{0.720}{0.059} & \hmpm{0.715}{0.058} & \hmpm{0.707}{0.056} \\
                                    & MLP   & \hmpm{0.820}{0.019} & \hmpm{0.799}{0.027} & \hmpm{0.739}{0.053} & \hmpm{0.733}{0.053} & \hmpm{0.721}{0.058} \\
                                    & RF    & \hmpm{0.788}{0.016} & \hmpm{0.748}{0.033} & \hmpm{0.675}{0.053} & \hmpm{0.669}{0.058} & \hmpm{0.655}{0.067} \\
    \addlinespace
    \multirow{3}{*}{SMI-TED}        & LP    & \hmpm{0.686}{0.026} & \hmpm{0.673}{0.044} & \hmpm{0.645}{0.067} & \hmpm{0.634}{0.065} & \hmpm{0.626}{0.062} \\
                                    & MLP   & \hmpm{0.763}{0.020} & \hmpm{0.750}{0.035} & \hmpm{0.716}{0.053} & \hmpm{0.707}{0.054} & \hmpm{0.693}{0.050} \\
                                    & RF    & \hmpm{0.814}{0.014} & \hmpm{0.789}{0.031} & \hmpm{0.734}{0.040} & \hmpm{0.716}{0.054} & \hmpm{0.700}{0.069} \\
    \addlinespace
    \multirow{3}{*}{MolT5}          & LP    & \hmpm{0.653}{0.029} & \hmpm{0.639}{0.044} & \hmpm{0.614}{0.060} & \hmpm{0.591}{0.083} & \hmpm{0.579}{0.089} \\
                                    & MLP   & \hmpm{0.780}{0.017} & \hmpm{0.760}{0.039} & \hmpm{0.711}{0.052} & \hmpm{0.700}{0.054} & \hmpm{0.678}{0.068} \\
                                    & RF    & \hmpm{0.791}{0.015} & \hmpm{0.761}{0.043} & \hmpm{0.693}{0.051} & \hmpm{0.676}{0.066} & \hmpm{0.659}{0.078} \\
    \addlinespace
    \multirow{3}{*}{MoLFormer}      & LP    & \hmpm{0.613}{0.028} & \hmpm{0.598}{0.041} & \hmpm{0.576}{0.073} & \hmpm{0.565}{0.072} & \hmpm{0.564}{0.077} \\
                                    & MLP   & \hmpm{0.755}{0.021} & \hmpm{0.728}{0.043} & \hmpm{0.678}{0.052} & \hmpm{0.670}{0.057} & \hmpm{0.655}{0.061} \\
                                    & RF    & \hmpm{0.746}{0.021} & \hmpm{0.706}{0.046} & \hmpm{0.640}{0.065} & \hmpm{0.617}{0.077} & \hmpm{0.603}{0.087} \\
    \addlinespace
    \multirow{3}{*}{ChemBERTa-2}      & LP    & \hmpm{0.682}{0.023} & \hmpm{0.669}{0.037} & \hmpm{0.637}{0.065} & \hmpm{0.621}{0.062} & \hmpm{0.617}{0.065} \\
                                    & MLP   & \hmpm{0.786}{0.022} & \hmpm{0.765}{0.037} & \hmpm{0.698}{0.050} & \hmpm{0.695}{0.047} & \hmpm{0.685}{0.060} \\
                                    & RF    & \hmpm{0.777}{0.026} & \hmpm{0.745}{0.039} & \hmpm{0.670}{0.063} & \hmpm{0.655}{0.071} & \hmpm{0.641}{0.078} \\
    \addlinespace
    \multirow{3}{*}{Uni-Mol}        & LP    & \hmpm{0.734}{0.021} & \hmpm{0.716}{0.038} & \hmpm{0.660}{0.056} & \hmpm{0.649}{0.054} & \hmpm{0.641}{0.054} \\
                                    & MLP   & \hmpm{0.759}{0.024} & \hmpm{0.736}{0.037} & \hmpm{0.673}{0.061} & \hmpm{0.658}{0.066} & \hmpm{0.651}{0.063} \\
                                    & RF    & \hmpm{0.735}{0.019} & \hmpm{0.709}{0.032} & \hmpm{0.647}{0.058} & \hmpm{0.638}{0.061} & \hmpm{0.628}{0.062} \\
    \addlinespace
    \multirow{3}{*}{MolCLR}         & LP    & \hmpm{0.659}{0.029} & \hmpm{0.647}{0.051} & \hmpm{0.614}{0.060} & \hmpm{0.607}{0.058} & \hmpm{0.597}{0.059} \\
                                    & MLP   & \hmpm{0.694}{0.028} & \hmpm{0.679}{0.042} & \hmpm{0.643}{0.060} & \hmpm{0.637}{0.057} & \hmpm{0.625}{0.061} \\
                                    & RF    & \hmpm{0.761}{0.016} & \hmpm{0.729}{0.037} & \hmpm{0.668}{0.053} & \hmpm{0.645}{0.058} & \hmpm{0.636}{0.061} \\
    \bottomrule
  \end{tabular}
\end{table}


\begin{table}[htbp]
  \centering
  \footnotesize
  \setlength{\tabcolsep}{3pt}
  \caption{\textbf{AUROC on BACE for the five splitting strategies}. Higher is
    better. Each entry is the weighted mean over folds, $\pm$ the weighted
    standard deviation over folds. Foundation models are shown with each of
    the three heads separately. MCES splits use $\tau=10$.  The effective
    distance threshold can be smaller, see Table~\ref{tab:dataset-stats}.
    Note that the resulting splits of 0.4 and 0.5 are identical and therefore
    also the performance.}
  \label{tab:auroc-bace}
  \label{tab:auroc-classification-start}
  
  \begin{tabular}{l l c c c c c}
    \toprule
     & & & & \multicolumn{3}{c}{MCES} \\
    \cmidrule(lr){5-7}
    \textbf{Model} & \textbf{Head} & \textbf{Uniform} & \textbf{Scaffold} & $\boldsymbol{\alpha=0.3}$ & $\boldsymbol{\alpha=0.4}$ & $\boldsymbol{\alpha=0.5}$ \\
    \midrule
    XGB                             &       & \hmpm{0.899}{0.014} & \hmpm{0.879}{0.018} & \hmpm{0.736}{0.020} & \hmpm{0.727}{0.025} & \hmpm{0.727}{0.025} \\
    RF                              &       & \hmpm{0.894}{0.018} & \hmpm{0.887}{0.017} & \hmpm{0.767}{0.024} & \hmpm{0.756}{0.034} & \hmpm{0.756}{0.034} \\
    GCN                             &       & \hmpm{0.813}{0.031} & \hmpm{0.811}{0.043} & \hmpm{0.629}{0.106} & \hmpm{0.615}{0.098} & \hmpm{0.615}{0.098} \\
    D-MPNN                          &       & \hmpm{0.799}{0.017} & \hmpm{0.781}{0.020} & \hmpm{0.620}{0.147} & \hmpm{0.590}{0.142} & \hmpm{0.590}{0.142} \\
    kNN                             &       & \hmpm{0.872}{0.023} & \hmpm{0.862}{0.025} & \hmpm{0.705}{0.032} & \hmpm{0.708}{0.046} & \hmpm{0.708}{0.046} \\
    \addlinespace
    \multirow{3}{*}{CLAMP}          & LP    & \hmpm{0.763}{0.008} & \hmpm{0.715}{0.053} & \hmpm{0.577}{0.102} & \hmpm{0.552}{0.080} & \hmpm{0.552}{0.080} \\
                                    & MLP   & \hmpm{0.867}{0.014} & \hmpm{0.848}{0.028} & \hmpm{0.664}{0.123} & \hmpm{0.585}{0.129} & \hmpm{0.585}{0.129} \\
                                    & RF    & \hmpm{0.882}{0.015} & \hmpm{0.860}{0.019} & \hmpm{0.642}{0.062} & \hmpm{0.568}{0.118} & \hmpm{0.568}{0.118} \\
    \addlinespace
    \multirow{3}{*}{MolBERT}        & LP    & \hmpm{0.872}{0.013} & \hmpm{0.866}{0.019} & \hmpm{0.791}{0.041} & \hmpm{0.787}{0.034} & \hmpm{0.787}{0.034} \\
                                    & MLP   & \hmpm{0.889}{0.018} & \hmpm{0.874}{0.015} & \hmpm{0.709}{0.084} & \hmpm{0.756}{0.090} & \hmpm{0.756}{0.090} \\
                                    & RF    & \hmpm{0.896}{0.022} & \hmpm{0.885}{0.022} & \hmpm{0.786}{0.031} & \hmpm{0.776}{0.054} & \hmpm{0.776}{0.054} \\
    \addlinespace
    \multirow{3}{*}{GROVER}         & LP    & \hmpm{0.825}{0.016} & \hmpm{0.801}{0.028} & \hmpm{0.637}{0.112} & \hmpm{0.620}{0.117} & \hmpm{0.620}{0.117} \\
                                    & MLP   & \hmpm{0.861}{0.016} & \hmpm{0.841}{0.021} & \hmpm{0.646}{0.100} & \hmpm{0.623}{0.111} & \hmpm{0.623}{0.111} \\
                                    & RF    & \hmpm{0.878}{0.018} & \hmpm{0.862}{0.004} & \hmpm{0.638}{0.085} & \hmpm{0.614}{0.097} & \hmpm{0.614}{0.097} \\
    \addlinespace
    \multirow{3}{*}{SMI-TED}        & LP    & \hmpm{0.732}{0.032} & \hmpm{0.727}{0.071} & \hmpm{0.692}{0.089} & \hmpm{0.683}{0.037} & \hmpm{0.683}{0.037} \\
                                    & MLP   & \hmpm{0.810}{0.023} & \hmpm{0.785}{0.048} & \hmpm{0.702}{0.053} & \hmpm{0.670}{0.053} & \hmpm{0.670}{0.053} \\
                                    & RF    & \hmpm{0.873}{0.004} & \hmpm{0.865}{0.017} & \hmpm{0.761}{0.031} & \hmpm{0.717}{0.061} & \hmpm{0.717}{0.061} \\
    \addlinespace
    \multirow{3}{*}{MolT5}          & LP    & \hmpm{0.712}{0.045} & \hmpm{0.669}{0.085} & \hmpm{0.599}{0.110} & \hmpm{0.531}{0.144} & \hmpm{0.531}{0.144} \\
                                    & MLP   & \hmpm{0.844}{0.005} & \hmpm{0.811}{0.047} & \hmpm{0.686}{0.038} & \hmpm{0.665}{0.064} & \hmpm{0.665}{0.064} \\
                                    & RF    & \hmpm{0.882}{0.012} & \hmpm{0.851}{0.033} & \hmpm{0.694}{0.013} & \hmpm{0.679}{0.062} & \hmpm{0.679}{0.062} \\
    \addlinespace
    \multirow{3}{*}{MoLFormer}      & LP    & \hmpm{0.715}{0.033} & \hmpm{0.689}{0.088} & \hmpm{0.586}{0.123} & \hmpm{0.562}{0.088} & \hmpm{0.562}{0.088} \\
                                    & MLP   & \hmpm{0.818}{0.018} & \hmpm{0.774}{0.049} & \hmpm{0.643}{0.082} & \hmpm{0.612}{0.074} & \hmpm{0.612}{0.074} \\
                                    & RF    & \hmpm{0.836}{0.020} & \hmpm{0.792}{0.047} & \hmpm{0.621}{0.109} & \hmpm{0.545}{0.119} & \hmpm{0.545}{0.119} \\
    \addlinespace
    \multirow{3}{*}{ChemBERTa-2}      & LP    & \hmpm{0.783}{0.027} & \hmpm{0.757}{0.054} & \hmpm{0.683}{0.078} & \hmpm{0.660}{0.095} & \hmpm{0.660}{0.095} \\
                                    & MLP   & \hmpm{0.874}{0.017} & \hmpm{0.848}{0.014} & \hmpm{0.688}{0.063} & \hmpm{0.676}{0.109} & \hmpm{0.676}{0.109} \\
                                    & RF    & \hmpm{0.871}{0.022} & \hmpm{0.852}{0.030} & \hmpm{0.733}{0.021} & \hmpm{0.695}{0.064} & \hmpm{0.695}{0.064} \\
    \addlinespace
    \multirow{3}{*}{Uni-Mol}        & LP    & \hmpm{0.767}{0.035} & \hmpm{0.734}{0.035} & \hmpm{0.635}{0.062} & \hmpm{0.614}{0.057} & \hmpm{0.614}{0.057} \\
                                    & MLP   & \hmpm{0.826}{0.008} & \hmpm{0.791}{0.017} & \hmpm{0.645}{0.082} & \hmpm{0.638}{0.080} & \hmpm{0.638}{0.080} \\
                                    & RF    & \hmpm{0.802}{0.024} & \hmpm{0.775}{0.027} & \hmpm{0.654}{0.056} & \hmpm{0.635}{0.067} & \hmpm{0.635}{0.067} \\
    \addlinespace
    \multirow{3}{*}{MolCLR}         & LP    & \hmpm{0.683}{0.058} & \hmpm{0.661}{0.092} & \hmpm{0.550}{0.150} & \hmpm{0.538}{0.098} & \hmpm{0.538}{0.098} \\
                                    & MLP   & \hmpm{0.709}{0.060} & \hmpm{0.689}{0.101} & \hmpm{0.572}{0.133} & \hmpm{0.540}{0.113} & \hmpm{0.540}{0.113} \\
                                    & RF    & \hmpm{0.858}{0.020} & \hmpm{0.833}{0.022} & \hmpm{0.677}{0.064} & \hmpm{0.529}{0.119} & \hmpm{0.529}{0.119} \\
    \bottomrule
  \end{tabular}
\end{table}

\begin{table}[htbp]
  \centering
  \footnotesize
  \setlength{\tabcolsep}{3pt}
  \caption{\textbf{AUROC on BBBP for the five splitting strategies}. Higher is
    better. Each entry is the weighted mean over folds, $\pm$ the weighted
    standard deviation over folds. Foundation models are shown with each of
    the three heads separately. MCES splits use $\tau=10$.  The effective
    distance threshold can be smaller, see Table~\ref{tab:dataset-stats}.}
  \label{tab:auroc-bbbp}
  \begin{tabular}{l l c c c c c}
    \toprule
     & & & & \multicolumn{3}{c}{MCES} \\
    \cmidrule(lr){5-7}
    \textbf{Model} & \textbf{Head} & \textbf{Uniform} & \textbf{Scaffold} & $\boldsymbol{\alpha=0.3}$ & $\boldsymbol{\alpha=0.4}$ & $\boldsymbol{\alpha=0.5}$ \\
    \midrule
    XGB                             &       & \hmpm{0.922}{0.008} & \hmpm{0.884}{0.030} & \hmpm{0.802}{0.075} & \hmpm{0.810}{0.065} & \hmpm{0.790}{0.068} \\
    RF                              &       & \hmpm{0.924}{0.009} & \hmpm{0.892}{0.031} & \hmpm{0.797}{0.105} & \hmpm{0.795}{0.085} & \hmpm{0.771}{0.104} \\
    GCN                             &       & \hmpm{0.890}{0.026} & \hmpm{0.875}{0.019} & \hmpm{0.790}{0.087} & \hmpm{0.770}{0.079} & \hmpm{0.786}{0.082} \\
    D-MPNN                          &       & \hmpm{0.850}{0.034} & \hmpm{0.827}{0.046} & \hmpm{0.802}{0.062} & \hmpm{0.780}{0.077} & \hmpm{0.775}{0.088} \\
    kNN                             &       & \hmpm{0.904}{0.015} & \hmpm{0.887}{0.029} & \hmpm{0.789}{0.088} & \hmpm{0.809}{0.069} & \hmpm{0.793}{0.074} \\
    \addlinespace
    \multirow{3}{*}{CLAMP}          & LP    & \hmpm{0.849}{0.028} & \hmpm{0.843}{0.048} & \hmpm{0.778}{0.096} & \hmpm{0.757}{0.112} & \hmpm{0.746}{0.118} \\
                                    & MLP   & \hmpm{0.912}{0.019} & \hmpm{0.898}{0.038} & \hmpm{0.843}{0.088} & \hmpm{0.819}{0.092} & \hmpm{0.816}{0.090} \\
                                    & RF    & \hmpm{0.925}{0.018} & \hmpm{0.899}{0.029} & \hmpm{0.848}{0.088} & \hmpm{0.842}{0.063} & \hmpm{0.833}{0.064} \\
    \addlinespace
    \multirow{3}{*}{MolBERT}        & LP    & \hmpm{0.905}{0.016} & \hmpm{0.880}{0.025} & \hmpm{0.816}{0.097} & \hmpm{0.791}{0.092} & \hmpm{0.786}{0.098} \\
                                    & MLP   & \hmpm{0.932}{0.021} & \hmpm{0.901}{0.023} & \hmpm{0.832}{0.064} & \hmpm{0.800}{0.065} & \hmpm{0.801}{0.085} \\
                                    & RF    & \hmpm{0.928}{0.014} & \hmpm{0.911}{0.023} & \hmpm{0.823}{0.096} & \hmpm{0.798}{0.104} & \hmpm{0.802}{0.110} \\
    \addlinespace
    \multirow{3}{*}{GROVER}         & LP    & \hmpm{0.895}{0.015} & \hmpm{0.870}{0.033} & \hmpm{0.832}{0.101} & \hmpm{0.816}{0.072} & \hmpm{0.800}{0.077} \\
                                    & MLP   & \hmpm{0.920}{0.012} & \hmpm{0.900}{0.030} & \hmpm{0.842}{0.061} & \hmpm{0.839}{0.039} & \hmpm{0.826}{0.063} \\
                                    & RF    & \hmpm{0.910}{0.029} & \hmpm{0.873}{0.045} & \hmpm{0.816}{0.069} & \hmpm{0.787}{0.081} & \hmpm{0.783}{0.092} \\
    \addlinespace
    \multirow{3}{*}{SMI-TED}        & LP    & \hmpm{0.813}{0.041} & \hmpm{0.811}{0.058} & \hmpm{0.738}{0.130} & \hmpm{0.715}{0.149} & \hmpm{0.714}{0.141} \\
                                    & MLP   & \hmpm{0.849}{0.021} & \hmpm{0.838}{0.058} & \hmpm{0.793}{0.115} & \hmpm{0.770}{0.121} & \hmpm{0.760}{0.128} \\
                                    & RF    & \hmpm{0.921}{0.019} & \hmpm{0.897}{0.034} & \hmpm{0.818}{0.090} & \hmpm{0.788}{0.107} & \hmpm{0.776}{0.123} \\
    \addlinespace
    \multirow{3}{*}{MolT5}          & LP    & \hmpm{0.810}{0.042} & \hmpm{0.811}{0.051} & \hmpm{0.770}{0.110} & \hmpm{0.745}{0.136} & \hmpm{0.744}{0.121} \\
                                    & MLP   & \hmpm{0.887}{0.007} & \hmpm{0.860}{0.045} & \hmpm{0.795}{0.106} & \hmpm{0.748}{0.140} & \hmpm{0.745}{0.144} \\
                                    & RF    & \hmpm{0.910}{0.017} & \hmpm{0.885}{0.040} & \hmpm{0.802}{0.112} & \hmpm{0.764}{0.136} & \hmpm{0.758}{0.139} \\
    \addlinespace
    \multirow{3}{*}{MoLFormer}      & LP    & \hmpm{0.772}{0.041} & \hmpm{0.769}{0.040} & \hmpm{0.729}{0.110} & \hmpm{0.714}{0.120} & \hmpm{0.714}{0.113} \\
                                    & MLP   & \hmpm{0.884}{0.014} & \hmpm{0.860}{0.041} & \hmpm{0.802}{0.093} & \hmpm{0.774}{0.097} & \hmpm{0.771}{0.108} \\
                                    & RF    & \hmpm{0.878}{0.023} & \hmpm{0.858}{0.037} & \hmpm{0.772}{0.114} & \hmpm{0.755}{0.116} & \hmpm{0.760}{0.109} \\
    \addlinespace
    \multirow{3}{*}{ChemBERTa-2}      & LP    & \hmpm{0.837}{0.033} & \hmpm{0.823}{0.036} & \hmpm{0.794}{0.095} & \hmpm{0.762}{0.095} & \hmpm{0.757}{0.090} \\
                                    & MLP   & \hmpm{0.910}{0.009} & \hmpm{0.884}{0.031} & \hmpm{0.816}{0.060} & \hmpm{0.794}{0.065} & \hmpm{0.788}{0.081} \\
                                    & RF    & \hmpm{0.916}{0.021} & \hmpm{0.881}{0.035} & \hmpm{0.765}{0.118} & \hmpm{0.741}{0.129} & \hmpm{0.736}{0.128} \\
    \addlinespace
    \multirow{3}{*}{Uni-Mol}        & LP    & \hmpm{0.853}{0.023} & \hmpm{0.848}{0.036} & \hmpm{0.789}{0.087} & \hmpm{0.758}{0.099} & \hmpm{0.757}{0.102} \\
                                    & MLP   & \hmpm{0.876}{0.011} & \hmpm{0.862}{0.030} & \hmpm{0.788}{0.072} & \hmpm{0.754}{0.103} & \hmpm{0.732}{0.105} \\
                                    & RF    & \hmpm{0.875}{0.025} & \hmpm{0.856}{0.030} & \hmpm{0.772}{0.091} & \hmpm{0.761}{0.093} & \hmpm{0.754}{0.102} \\
    \addlinespace
    \multirow{3}{*}{MolCLR}         & LP    & \hmpm{0.760}{0.046} & \hmpm{0.757}{0.054} & \hmpm{0.771}{0.108} & \hmpm{0.762}{0.085} & \hmpm{0.757}{0.070} \\
                                    & MLP   & \hmpm{0.792}{0.035} & \hmpm{0.782}{0.044} & \hmpm{0.780}{0.091} & \hmpm{0.775}{0.083} & \hmpm{0.758}{0.093} \\
                                    & RF    & \hmpm{0.893}{0.019} & \hmpm{0.867}{0.028} & \hmpm{0.809}{0.065} & \hmpm{0.790}{0.065} & \hmpm{0.786}{0.073} \\
    \bottomrule
  \end{tabular}
\end{table}

\begin{table}[htbp]
  \centering
  \footnotesize
  \setlength{\tabcolsep}{3pt}
  \caption{\textbf{AUROC on ClinTox for the five splitting strategies}. Higher is
    better. Each entry is the weighted mean over folds, $\pm$ the weighted
    standard deviation over folds. Foundation models are shown with each of
    the three heads separately. MCES splits use $\tau=10$.  The effective
    distance threshold can be smaller, see Table~\ref{tab:dataset-stats}.}
  \label{tab:auroc-clintox}
  \begin{tabular}{l l c c c c c}
    \toprule
     & & & & \multicolumn{3}{c}{MCES} \\
    \cmidrule(lr){5-7}
    \textbf{Model} & \textbf{Head} & \textbf{Uniform} & \textbf{Scaffold} & $\boldsymbol{\alpha=0.3}$ & $\boldsymbol{\alpha=0.4}$ & $\boldsymbol{\alpha=0.5}$ \\
    \midrule
    XGB                             &       & \hmpm{0.855}{0.069} & \hmpm{0.852}{0.057} & \hmpm{0.792}{0.075} & \hmpm{0.808}{0.048} & \hmpm{0.766}{0.078} \\
    RF                              &       & \hmpm{0.794}{0.075} & \hmpm{0.783}{0.043} & \hmpm{0.698}{0.095} & \hmpm{0.708}{0.064} & \hmpm{0.674}{0.115} \\
    GCN                             &       & \hmpm{0.832}{0.085} & \hmpm{0.834}{0.033} & \hmpm{0.782}{0.066} & \hmpm{0.830}{0.041} & \hmpm{0.755}{0.104} \\
    D-MPNN                          &       & \hmpm{0.810}{0.032} & \hmpm{0.806}{0.061} & \hmpm{0.748}{0.097} & \hmpm{0.794}{0.100} & \hmpm{0.715}{0.133} \\
    kNN                             &       & \hmpm{0.707}{0.113} & \hmpm{0.698}{0.056} & \hmpm{0.680}{0.109} & \hmpm{0.667}{0.054} & \hmpm{0.633}{0.051} \\
    \addlinespace
    \multirow{3}{*}{CLAMP}          & LP    & \hmpm{0.653}{0.054} & \hmpm{0.655}{0.032} & \hmpm{0.607}{0.083} & \hmpm{0.589}{0.068} & \hmpm{0.625}{0.034} \\
                                    & MLP   & \hmpm{0.798}{0.074} & \hmpm{0.746}{0.091} & \hmpm{0.734}{0.084} & \hmpm{0.732}{0.088} & \hmpm{0.718}{0.090} \\
                                    & RF    & \hmpm{0.756}{0.060} & \hmpm{0.720}{0.074} & \hmpm{0.636}{0.183} & \hmpm{0.648}{0.165} & \hmpm{0.645}{0.122} \\
    \addlinespace
    \multirow{3}{*}{MolBERT}        & LP    & \hmpm{0.818}{0.054} & \hmpm{0.807}{0.063} & \hmpm{0.782}{0.056} & \hmpm{0.788}{0.024} & \hmpm{0.752}{0.070} \\
                                    & MLP   & \hmpm{0.837}{0.060} & \hmpm{0.826}{0.064} & \hmpm{0.782}{0.078} & \hmpm{0.791}{0.041} & \hmpm{0.758}{0.094} \\
                                    & RF    & \hmpm{0.838}{0.038} & \hmpm{0.815}{0.059} & \hmpm{0.780}{0.044} & \hmpm{0.765}{0.034} & \hmpm{0.720}{0.072} \\
    \addlinespace
    \multirow{3}{*}{GROVER}         & LP    & \hmpm{0.856}{0.079} & \hmpm{0.845}{0.031} & \hmpm{0.821}{0.078} & \hmpm{0.835}{0.082} & \hmpm{0.818}{0.071} \\
                                    & MLP   & \hmpm{0.892}{0.062} & \hmpm{0.888}{0.026} & \hmpm{0.866}{0.062} & \hmpm{0.873}{0.057} & \hmpm{0.837}{0.051} \\
                                    & RF    & \hmpm{0.774}{0.030} & \hmpm{0.729}{0.046} & \hmpm{0.663}{0.068} & \hmpm{0.673}{0.075} & \hmpm{0.621}{0.103} \\
    \addlinespace
    \multirow{3}{*}{SMI-TED}        & LP    & \hmpm{0.647}{0.053} & \hmpm{0.628}{0.044} & \hmpm{0.625}{0.139} & \hmpm{0.614}{0.124} & \hmpm{0.588}{0.089} \\
                                    & MLP   & \hmpm{0.895}{0.051} & \hmpm{0.883}{0.047} & \hmpm{0.875}{0.081} & \hmpm{0.882}{0.063} & \hmpm{0.857}{0.051} \\
                                    & RF    & \hmpm{0.904}{0.039} & \hmpm{0.896}{0.045} & \hmpm{0.857}{0.051} & \hmpm{0.846}{0.049} & \hmpm{0.813}{0.099} \\
    \addlinespace
    \multirow{3}{*}{MolT5}          & LP    & \hmpm{0.485}{0.062} & \hmpm{0.487}{0.060} & \hmpm{0.482}{0.093} & \hmpm{0.488}{0.077} & \hmpm{0.497}{0.080} \\
                                    & MLP   & \hmpm{0.820}{0.061} & \hmpm{0.801}{0.058} & \hmpm{0.761}{0.084} & \hmpm{0.775}{0.048} & \hmpm{0.714}{0.097} \\
                                    & RF    & \hmpm{0.801}{0.047} & \hmpm{0.781}{0.068} & \hmpm{0.721}{0.070} & \hmpm{0.712}{0.066} & \hmpm{0.690}{0.077} \\
    \addlinespace
    \multirow{3}{*}{MoLFormer}      & LP    & \hmpm{0.380}{0.060} & \hmpm{0.380}{0.030} & \hmpm{0.408}{0.147} & \hmpm{0.421}{0.098} & \hmpm{0.454}{0.106} \\
                                    & MLP   & \hmpm{0.740}{0.078} & \hmpm{0.691}{0.073} & \hmpm{0.648}{0.069} & \hmpm{0.659}{0.117} & \hmpm{0.619}{0.095} \\
                                    & RF    & \hmpm{0.678}{0.057} & \hmpm{0.619}{0.066} & \hmpm{0.562}{0.057} & \hmpm{0.531}{0.081} & \hmpm{0.487}{0.119} \\
    \addlinespace
    \multirow{3}{*}{ChemBERTa-2}      & LP    & \hmpm{0.436}{0.050} & \hmpm{0.443}{0.051} & \hmpm{0.441}{0.148} & \hmpm{0.435}{0.114} & \hmpm{0.448}{0.098} \\
                                    & MLP   & \hmpm{0.726}{0.082} & \hmpm{0.734}{0.074} & \hmpm{0.645}{0.065} & \hmpm{0.656}{0.045} & \hmpm{0.630}{0.090} \\
                                    & RF    & \hmpm{0.670}{0.090} & \hmpm{0.647}{0.066} & \hmpm{0.550}{0.179} & \hmpm{0.540}{0.172} & \hmpm{0.475}{0.177} \\
    \addlinespace
    \multirow{3}{*}{Uni-Mol}        & LP    & \hmpm{0.692}{0.042} & \hmpm{0.685}{0.054} & \hmpm{0.593}{0.120} & \hmpm{0.583}{0.094} & \hmpm{0.553}{0.078} \\
                                    & MLP   & \hmpm{0.693}{0.089} & \hmpm{0.681}{0.084} & \hmpm{0.608}{0.150} & \hmpm{0.579}{0.120} & \hmpm{0.551}{0.104} \\
                                    & RF    & \hmpm{0.694}{0.028} & \hmpm{0.648}{0.064} & \hmpm{0.594}{0.120} & \hmpm{0.589}{0.118} & \hmpm{0.578}{0.086} \\
    \addlinespace
    \multirow{3}{*}{MolCLR}         & LP    & \hmpm{0.591}{0.047} & \hmpm{0.593}{0.098} & \hmpm{0.560}{0.035} & \hmpm{0.559}{0.072} & \hmpm{0.543}{0.076} \\
                                    & MLP   & \hmpm{0.699}{0.041} & \hmpm{0.692}{0.042} & \hmpm{0.654}{0.042} & \hmpm{0.663}{0.035} & \hmpm{0.644}{0.060} \\
                                    & RF    & \hmpm{0.716}{0.040} & \hmpm{0.696}{0.059} & \hmpm{0.627}{0.100} & \hmpm{0.645}{0.073} & \hmpm{0.629}{0.070} \\
    \bottomrule
  \end{tabular}
\end{table}

\begin{table}[htbp]
  \centering
  \footnotesize
  \setlength{\tabcolsep}{3pt}
  \caption{\textbf{AUROC on HIV for the five splitting strategies}. Higher is
    better. Each entry is the weighted mean over folds, $\pm$ the weighted
    standard deviation over folds. Foundation models are shown with each of
    the three heads separately. MCES splits use $\tau=10$.  The effective
    distance threshold can be smaller, see Table~\ref{tab:dataset-stats}.}
  \label{tab:auroc-hiv}
  \begin{tabular}{l l c c c c c}
    \toprule
     & & & & \multicolumn{3}{c}{MCES} \\
    \cmidrule(lr){5-7}
    \textbf{Model} & \textbf{Head} & \textbf{Uniform} & \textbf{Scaffold} & $\boldsymbol{\alpha=0.3}$ & $\boldsymbol{\alpha=0.4}$ & $\boldsymbol{\alpha=0.5}$ \\
    \midrule
    XGB                             &       & \hmpm{0.828}{0.016} & \hmpm{0.798}{0.021} & \hmpm{0.770}{0.067} & \hmpm{0.747}{0.071} & \hmpm{0.746}{0.085} \\
    RF                              &       & \hmpm{0.833}{0.023} & \hmpm{0.801}{0.012} & \hmpm{0.772}{0.070} & \hmpm{0.755}{0.076} & \hmpm{0.756}{0.084} \\
    GCN                             &       & \hmpm{0.824}{0.018} & \hmpm{0.786}{0.023} & \hmpm{0.750}{0.060} & \hmpm{0.734}{0.072} & \hmpm{0.712}{0.095} \\
    D-MPNN                          &       & \hmpm{0.808}{0.014} & \hmpm{0.784}{0.031} & \hmpm{0.742}{0.066} & \hmpm{0.736}{0.072} & \hmpm{0.735}{0.069} \\
    kNN                             &       & \hmpm{0.802}{0.014} & \hmpm{0.760}{0.024} & \hmpm{0.735}{0.075} & \hmpm{0.719}{0.076} & \hmpm{0.717}{0.082} \\
    \addlinespace
    \multirow{3}{*}{CLAMP}          & LP    & \hmpm{0.916}{0.007} & \hmpm{0.915}{0.011} & \hmpm{0.915}{0.009} & \hmpm{0.911}{0.017} & \hmpm{0.907}{0.023} \\
                                    & MLP   & \hmpm{0.932}{0.006} & \hmpm{0.932}{0.015} & \hmpm{0.928}{0.010} & \hmpm{0.929}{0.014} & \hmpm{0.926}{0.014} \\
                                    & RF    & \hmpm{0.900}{0.005} & \hmpm{0.890}{0.018} & \hmpm{0.891}{0.010} & \hmpm{0.885}{0.017} & \hmpm{0.881}{0.023} \\
    \addlinespace
    \multirow{3}{*}{MolBERT}        & LP    & \hmpm{0.792}{0.020} & \hmpm{0.775}{0.019} & \hmpm{0.749}{0.043} & \hmpm{0.733}{0.058} & \hmpm{0.731}{0.059} \\
                                    & MLP   & \hmpm{0.814}{0.017} & \hmpm{0.778}{0.024} & \hmpm{0.732}{0.065} & \hmpm{0.714}{0.059} & \hmpm{0.702}{0.076} \\
                                    & RF    & \hmpm{0.815}{0.013} & \hmpm{0.773}{0.013} & \hmpm{0.734}{0.056} & \hmpm{0.712}{0.074} & \hmpm{0.694}{0.094} \\
    \addlinespace
    \multirow{3}{*}{GROVER}         & LP    & \hmpm{0.795}{0.016} & \hmpm{0.774}{0.016} & \hmpm{0.755}{0.051} & \hmpm{0.738}{0.067} & \hmpm{0.733}{0.072} \\
                                    & MLP   & \hmpm{0.810}{0.017} & \hmpm{0.782}{0.034} & \hmpm{0.740}{0.083} & \hmpm{0.713}{0.095} & \hmpm{0.702}{0.108} \\
                                    & RF    & \hmpm{0.804}{0.012} & \hmpm{0.752}{0.016} & \hmpm{0.691}{0.063} & \hmpm{0.678}{0.079} & \hmpm{0.658}{0.093} \\
    \addlinespace
    \multirow{3}{*}{SMI-TED}        & LP    & \hmpm{0.687}{0.030} & \hmpm{0.678}{0.012} & \hmpm{0.682}{0.050} & \hmpm{0.669}{0.081} & \hmpm{0.657}{0.101} \\
                                    & MLP   & \hmpm{0.769}{0.012} & \hmpm{0.752}{0.024} & \hmpm{0.750}{0.042} & \hmpm{0.735}{0.058} & \hmpm{0.730}{0.064} \\
                                    & RF    & \hmpm{0.799}{0.006} & \hmpm{0.754}{0.017} & \hmpm{0.714}{0.053} & \hmpm{0.706}{0.076} & \hmpm{0.685}{0.098} \\
    \addlinespace
    \multirow{3}{*}{MolT5}          & LP    & \hmpm{0.680}{0.025} & \hmpm{0.667}{0.021} & \hmpm{0.667}{0.053} & \hmpm{0.653}{0.079} & \hmpm{0.634}{0.106} \\
                                    & MLP   & \hmpm{0.794}{0.019} & \hmpm{0.768}{0.018} & \hmpm{0.744}{0.071} & \hmpm{0.730}{0.076} & \hmpm{0.708}{0.099} \\
                                    & RF    & \hmpm{0.797}{0.006} & \hmpm{0.751}{0.023} & \hmpm{0.688}{0.079} & \hmpm{0.670}{0.089} & \hmpm{0.638}{0.118} \\
    \addlinespace
    \multirow{3}{*}{MoLFormer}      & LP    & \hmpm{0.676}{0.021} & \hmpm{0.659}{0.039} & \hmpm{0.659}{0.056} & \hmpm{0.642}{0.079} & \hmpm{0.626}{0.102} \\
                                    & MLP   & \hmpm{0.786}{0.016} & \hmpm{0.758}{0.027} & \hmpm{0.732}{0.058} & \hmpm{0.724}{0.060} & \hmpm{0.703}{0.088} \\
                                    & RF    & \hmpm{0.746}{0.015} & \hmpm{0.700}{0.024} & \hmpm{0.656}{0.075} & \hmpm{0.647}{0.082} & \hmpm{0.628}{0.111} \\
    \addlinespace
    \multirow{3}{*}{ChemBERTa-2}      & LP    & \hmpm{0.743}{0.018} & \hmpm{0.727}{0.022} & \hmpm{0.713}{0.068} & \hmpm{0.694}{0.077} & \hmpm{0.687}{0.086} \\
                                    & MLP   & \hmpm{0.795}{0.022} & \hmpm{0.758}{0.021} & \hmpm{0.702}{0.078} & \hmpm{0.707}{0.061} & \hmpm{0.691}{0.068} \\
                                    & RF    & \hmpm{0.799}{0.015} & \hmpm{0.753}{0.015} & \hmpm{0.696}{0.077} & \hmpm{0.678}{0.085} & \hmpm{0.665}{0.119} \\
    \addlinespace
    \multirow{3}{*}{Uni-Mol}        & LP    & \hmpm{0.740}{0.020} & \hmpm{0.715}{0.030} & \hmpm{0.696}{0.068} & \hmpm{0.684}{0.083} & \hmpm{0.676}{0.087} \\
                                    & MLP   & \hmpm{0.764}{0.024} & \hmpm{0.720}{0.030} & \hmpm{0.694}{0.071} & \hmpm{0.663}{0.103} & \hmpm{0.670}{0.093} \\
                                    & RF    & \hmpm{0.705}{0.029} & \hmpm{0.682}{0.005} & \hmpm{0.642}{0.078} & \hmpm{0.631}{0.091} & \hmpm{0.613}{0.111} \\
    \addlinespace
    \multirow{3}{*}{MolCLR}         & LP    & \hmpm{0.646}{0.009} & \hmpm{0.623}{0.022} & \hmpm{0.613}{0.074} & \hmpm{0.599}{0.089} & \hmpm{0.580}{0.109} \\
                                    & MLP   & \hmpm{0.709}{0.016} & \hmpm{0.675}{0.019} & \hmpm{0.661}{0.076} & \hmpm{0.640}{0.084} & \hmpm{0.629}{0.099} \\
                                    & RF    & \hmpm{0.778}{0.012} & \hmpm{0.729}{0.026} & \hmpm{0.686}{0.069} & \hmpm{0.679}{0.073} & \hmpm{0.663}{0.090} \\
    \bottomrule
  \end{tabular}
\end{table}

\begin{table}[htbp]
  \centering
  \footnotesize
  \setlength{\tabcolsep}{3pt}
  \caption{\textbf{AUROC on SIDER for the five splitting strategies}. Higher is
    better. Each entry is the weighted mean over folds, $\pm$ the weighted
    standard deviation over folds. Foundation models are shown with each of
    the three heads separately. MCES splits use $\tau=10$.  The effective
    distance threshold can be smaller, see Table~\ref{tab:dataset-stats}.}
  \label{tab:auroc-sider}
  \begin{tabular}{l l c c c c c}
    \toprule
     & & & & \multicolumn{3}{c}{MCES} \\
    \cmidrule(lr){5-7}
    \textbf{Model} & \textbf{Head} & \textbf{Uniform} & \textbf{Scaffold} & $\boldsymbol{\alpha=0.3}$ & $\boldsymbol{\alpha=0.4}$ & $\boldsymbol{\alpha=0.5}$ \\
    \midrule
    XGB                             &       & \hmpm{0.663}{0.010} & \hmpm{0.633}{0.023} & \hmpm{0.594}{0.028} & \hmpm{0.588}{0.033} & \hmpm{0.590}{0.034} \\
    RF                              &       & \hmpm{0.662}{0.020} & \hmpm{0.634}{0.021} & \hmpm{0.599}{0.026} & \hmpm{0.589}{0.041} & \hmpm{0.595}{0.032} \\
    GCN                             &       & \hmpm{0.603}{0.010} & \hmpm{0.580}{0.025} & \hmpm{0.561}{0.014} & \hmpm{0.548}{0.010} & \hmpm{0.549}{0.007} \\
    D-MPNN                          &       & \hmpm{0.560}{0.017} & \hmpm{0.560}{0.011} & \hmpm{0.551}{0.032} & \hmpm{0.556}{0.016} & \hmpm{0.544}{0.017} \\
    kNN                             &       & \hmpm{0.658}{0.017} & \hmpm{0.629}{0.018} & \hmpm{0.602}{0.031} & \hmpm{0.592}{0.044} & \hmpm{0.591}{0.030} \\
    \addlinespace
    \multirow{3}{*}{CLAMP}          & LP    & \hmpm{0.586}{0.013} & \hmpm{0.581}{0.016} & \hmpm{0.555}{0.034} & \hmpm{0.558}{0.028} & \hmpm{0.557}{0.033} \\
                                    & MLP   & \hmpm{0.606}{0.014} & \hmpm{0.592}{0.017} & \hmpm{0.562}{0.027} & \hmpm{0.570}{0.026} & \hmpm{0.568}{0.034} \\
                                    & RF    & \hmpm{0.664}{0.009} & \hmpm{0.644}{0.018} & \hmpm{0.605}{0.030} & \hmpm{0.602}{0.038} & \hmpm{0.606}{0.032} \\
    \addlinespace
    \multirow{3}{*}{MolBERT}        & LP    & \hmpm{0.631}{0.018} & \hmpm{0.612}{0.026} & \hmpm{0.573}{0.016} & \hmpm{0.572}{0.021} & \hmpm{0.575}{0.008} \\
                                    & MLP   & \hmpm{0.649}{0.030} & \hmpm{0.619}{0.029} & \hmpm{0.576}{0.006} & \hmpm{0.575}{0.013} & \hmpm{0.578}{0.018} \\
                                    & RF    & \hmpm{0.651}{0.018} & \hmpm{0.627}{0.015} & \hmpm{0.582}{0.012} & \hmpm{0.582}{0.010} & \hmpm{0.580}{0.013} \\
    \addlinespace
    \multirow{3}{*}{GROVER}         & LP    & \hmpm{0.631}{0.013} & \hmpm{0.608}{0.022} & \hmpm{0.560}{0.029} & \hmpm{0.568}{0.029} & \hmpm{0.573}{0.022} \\
                                    & MLP   & \hmpm{0.646}{0.014} & \hmpm{0.618}{0.026} & \hmpm{0.578}{0.027} & \hmpm{0.584}{0.037} & \hmpm{0.582}{0.033} \\
                                    & RF    & \hmpm{0.663}{0.010} & \hmpm{0.636}{0.025} & \hmpm{0.594}{0.027} & \hmpm{0.598}{0.026} & \hmpm{0.600}{0.024} \\
    \addlinespace
    \multirow{3}{*}{SMI-TED}        & LP    & \hmpm{0.576}{0.012} & \hmpm{0.562}{0.037} & \hmpm{0.537}{0.018} & \hmpm{0.547}{0.015} & \hmpm{0.551}{0.011} \\
                                    & MLP   & \hmpm{0.575}{0.013} & \hmpm{0.568}{0.023} & \hmpm{0.544}{0.019} & \hmpm{0.551}{0.027} & \hmpm{0.555}{0.010} \\
                                    & RF    & \hmpm{0.654}{0.016} & \hmpm{0.631}{0.023} & \hmpm{0.588}{0.016} & \hmpm{0.589}{0.016} & \hmpm{0.591}{0.015} \\
    \addlinespace
    \multirow{3}{*}{MolT5}          & LP    & \hmpm{0.583}{0.014} & \hmpm{0.575}{0.025} & \hmpm{0.560}{0.008} & \hmpm{0.564}{0.020} & \hmpm{0.556}{0.019} \\
                                    & MLP   & \hmpm{0.600}{0.008} & \hmpm{0.595}{0.035} & \hmpm{0.572}{0.031} & \hmpm{0.569}{0.019} & \hmpm{0.557}{0.023} \\
                                    & RF    & \hmpm{0.644}{0.014} & \hmpm{0.626}{0.029} & \hmpm{0.586}{0.024} & \hmpm{0.584}{0.019} & \hmpm{0.580}{0.027} \\
    \addlinespace
    \multirow{3}{*}{MoLFormer}      & LP    & \hmpm{0.580}{0.016} & \hmpm{0.572}{0.031} & \hmpm{0.558}{0.025} & \hmpm{0.558}{0.021} & \hmpm{0.557}{0.016} \\
                                    & MLP   & \hmpm{0.589}{0.008} & \hmpm{0.584}{0.026} & \hmpm{0.564}{0.025} & \hmpm{0.570}{0.018} & \hmpm{0.558}{0.003} \\
                                    & RF    & \hmpm{0.636}{0.015} & \hmpm{0.615}{0.028} & \hmpm{0.580}{0.019} & \hmpm{0.577}{0.016} & \hmpm{0.578}{0.015} \\
    \addlinespace
    \multirow{3}{*}{ChemBERTa-2}      & LP    & \hmpm{0.599}{0.018} & \hmpm{0.587}{0.022} & \hmpm{0.563}{0.023} & \hmpm{0.564}{0.009} & \hmpm{0.569}{0.019} \\
                                    & MLP   & \hmpm{0.643}{0.008} & \hmpm{0.629}{0.037} & \hmpm{0.593}{0.040} & \hmpm{0.591}{0.020} & \hmpm{0.591}{0.027} \\
                                    & RF    & \hmpm{0.645}{0.016} & \hmpm{0.618}{0.026} & \hmpm{0.573}{0.015} & \hmpm{0.574}{0.004} & \hmpm{0.578}{0.013} \\
    \addlinespace
    \multirow{3}{*}{Uni-Mol}        & LP    & \hmpm{0.606}{0.012} & \hmpm{0.596}{0.019} & \hmpm{0.552}{0.020} & \hmpm{0.555}{0.026} & \hmpm{0.559}{0.016} \\
                                    & MLP   & \hmpm{0.615}{0.017} & \hmpm{0.607}{0.040} & \hmpm{0.552}{0.025} & \hmpm{0.562}{0.027} & \hmpm{0.566}{0.024} \\
                                    & RF    & \hmpm{0.616}{0.013} & \hmpm{0.608}{0.015} & \hmpm{0.560}{0.029} & \hmpm{0.561}{0.033} & \hmpm{0.559}{0.024} \\
    \addlinespace
    \multirow{3}{*}{MolCLR}         & LP    & \hmpm{0.583}{0.019} & \hmpm{0.577}{0.028} & \hmpm{0.554}{0.013} & \hmpm{0.557}{0.024} & \hmpm{0.550}{0.025} \\
                                    & MLP   & \hmpm{0.562}{0.019} & \hmpm{0.563}{0.018} & \hmpm{0.547}{0.026} & \hmpm{0.555}{0.032} & \hmpm{0.544}{0.020} \\
                                    & RF    & \hmpm{0.640}{0.008} & \hmpm{0.617}{0.024} & \hmpm{0.584}{0.024} & \hmpm{0.582}{0.027} & \hmpm{0.580}{0.032} \\
    \bottomrule
  \end{tabular}
\end{table}

\begin{table}[htbp]
  \centering
  \footnotesize
  \setlength{\tabcolsep}{3pt}
  \caption{\textbf{AUROC on Tox21 for the five splitting strategies}. Higher is
    better. Each entry is the weighted mean over folds, $\pm$ the weighted
    standard deviation over folds. Foundation models are shown with each of
    the three heads separately. MCES splits use $\tau=10$.  The effective
    distance threshold can be smaller, see Table~\ref{tab:dataset-stats}.}
  \label{tab:auroc-tox21}
  \begin{tabular}{l l c c c c c}
    \toprule
     & & & & \multicolumn{3}{c}{MCES} \\
    \cmidrule(lr){5-7}
    \textbf{Model} & \textbf{Head} & \textbf{Uniform} & \textbf{Scaffold} & $\boldsymbol{\alpha=0.3}$ & $\boldsymbol{\alpha=0.4}$ & $\boldsymbol{\alpha=0.5}$ \\
    \midrule
    XGB                             &       & \hmpm{0.816}{0.008} & \hmpm{0.779}{0.046} & \hmpm{0.741}{0.033} & \hmpm{0.741}{0.015} & \hmpm{0.725}{0.018} \\
    RF                              &       & \hmpm{0.815}{0.003} & \hmpm{0.777}{0.034} & \hmpm{0.738}{0.027} & \hmpm{0.730}{0.026} & \hmpm{0.714}{0.026} \\
    GCN                             &       & \hmpm{0.828}{0.010} & \hmpm{0.793}{0.038} & \hmpm{0.765}{0.026} & \hmpm{0.754}{0.016} & \hmpm{0.726}{0.031} \\
    D-MPNN                          &       & \hmpm{0.786}{0.007} & \hmpm{0.766}{0.033} & \hmpm{0.720}{0.025} & \hmpm{0.721}{0.018} & \hmpm{0.672}{0.055} \\
    kNN                             &       & \hmpm{0.749}{0.004} & \hmpm{0.693}{0.046} & \hmpm{0.657}{0.033} & \hmpm{0.661}{0.027} & \hmpm{0.644}{0.029} \\
    \addlinespace
    \multirow{3}{*}{CLAMP}          & LP    & \hmpm{0.827}{0.009} & \hmpm{0.815}{0.016} & \hmpm{0.783}{0.024} & \hmpm{0.779}{0.022} & \hmpm{0.768}{0.023} \\
                                    & MLP   & \hmpm{0.861}{0.006} & \hmpm{0.849}{0.022} & \hmpm{0.810}{0.016} & \hmpm{0.813}{0.010} & \hmpm{0.806}{0.014} \\
                                    & RF    & \hmpm{0.861}{0.001} & \hmpm{0.839}{0.028} & \hmpm{0.802}{0.015} & \hmpm{0.803}{0.019} & \hmpm{0.791}{0.018} \\
    \addlinespace
    \multirow{3}{*}{MolBERT}        & LP    & \hmpm{0.832}{0.004} & \hmpm{0.811}{0.033} & \hmpm{0.773}{0.004} & \hmpm{0.770}{0.015} & \hmpm{0.750}{0.011} \\
                                    & MLP   & \hmpm{0.839}{0.010} & \hmpm{0.805}{0.024} & \hmpm{0.777}{0.016} & \hmpm{0.778}{0.016} & \hmpm{0.763}{0.015} \\
                                    & RF    & \hmpm{0.840}{0.003} & \hmpm{0.813}{0.031} & \hmpm{0.764}{0.012} & \hmpm{0.762}{0.008} & \hmpm{0.738}{0.008} \\
    \addlinespace
    \multirow{3}{*}{GROVER}         & LP    & \hmpm{0.829}{0.004} & \hmpm{0.807}{0.031} & \hmpm{0.771}{0.023} & \hmpm{0.768}{0.016} & \hmpm{0.752}{0.015} \\
                                    & MLP   & \hmpm{0.855}{0.007} & \hmpm{0.825}{0.030} & \hmpm{0.798}{0.020} & \hmpm{0.798}{0.009} & \hmpm{0.783}{0.015} \\
                                    & RF    & \hmpm{0.803}{0.009} & \hmpm{0.745}{0.065} & \hmpm{0.701}{0.048} & \hmpm{0.712}{0.027} & \hmpm{0.697}{0.034} \\
    \addlinespace
    \multirow{3}{*}{SMI-TED}        & LP    & \hmpm{0.715}{0.011} & \hmpm{0.689}{0.067} & \hmpm{0.653}{0.017} & \hmpm{0.635}{0.010} & \hmpm{0.622}{0.015} \\
                                    & MLP   & \hmpm{0.765}{0.014} & \hmpm{0.751}{0.037} & \hmpm{0.716}{0.029} & \hmpm{0.707}{0.042} & \hmpm{0.660}{0.016} \\
                                    & RF    & \hmpm{0.822}{0.004} & \hmpm{0.781}{0.056} & \hmpm{0.742}{0.017} & \hmpm{0.717}{0.041} & \hmpm{0.685}{0.052} \\
    \addlinespace
    \multirow{3}{*}{MolT5}          & LP    & \hmpm{0.716}{0.010} & \hmpm{0.693}{0.054} & \hmpm{0.658}{0.024} & \hmpm{0.608}{0.074} & \hmpm{0.563}{0.094} \\
                                    & MLP   & \hmpm{0.815}{0.015} & \hmpm{0.793}{0.044} & \hmpm{0.759}{0.011} & \hmpm{0.753}{0.010} & \hmpm{0.716}{0.022} \\
                                    & RF    & \hmpm{0.805}{0.005} & \hmpm{0.760}{0.077} & \hmpm{0.718}{0.030} & \hmpm{0.694}{0.053} & \hmpm{0.655}{0.074} \\
    \addlinespace
    \multirow{3}{*}{MoLFormer}      & LP    & \hmpm{0.640}{0.017} & \hmpm{0.609}{0.050} & \hmpm{0.569}{0.036} & \hmpm{0.546}{0.064} & \hmpm{0.523}{0.075} \\
                                    & MLP   & \hmpm{0.784}{0.009} & \hmpm{0.762}{0.056} & \hmpm{0.711}{0.008} & \hmpm{0.714}{0.008} & \hmpm{0.694}{0.023} \\
                                    & RF    & \hmpm{0.771}{0.006} & \hmpm{0.720}{0.079} & \hmpm{0.676}{0.050} & \hmpm{0.659}{0.071} & \hmpm{0.627}{0.085} \\
    \addlinespace
    \multirow{3}{*}{ChemBERTa-2}      & LP    & \hmpm{0.752}{0.008} & \hmpm{0.726}{0.059} & \hmpm{0.675}{0.025} & \hmpm{0.654}{0.032} & \hmpm{0.625}{0.049} \\
                                    & MLP   & \hmpm{0.827}{0.011} & \hmpm{0.794}{0.064} & \hmpm{0.762}{0.027} & \hmpm{0.762}{0.010} & \hmpm{0.748}{0.018} \\
                                    & RF    & \hmpm{0.814}{0.009} & \hmpm{0.768}{0.069} & \hmpm{0.727}{0.010} & \hmpm{0.712}{0.022} & \hmpm{0.700}{0.022} \\
    \addlinespace
    \multirow{3}{*}{Uni-Mol}        & LP    & \hmpm{0.782}{0.010} & \hmpm{0.755}{0.062} & \hmpm{0.709}{0.018} & \hmpm{0.705}{0.007} & \hmpm{0.692}{0.016} \\
                                    & MLP   & \hmpm{0.814}{0.011} & \hmpm{0.785}{0.046} & \hmpm{0.747}{0.010} & \hmpm{0.740}{0.009} & \hmpm{0.730}{0.010} \\
                                    & RF    & \hmpm{0.770}{0.008} & \hmpm{0.738}{0.055} & \hmpm{0.680}{0.011} & \hmpm{0.667}{0.014} & \hmpm{0.651}{0.024} \\
    \addlinespace
    \multirow{3}{*}{MolCLR}         & LP    & \hmpm{0.731}{0.016} & \hmpm{0.711}{0.044} & \hmpm{0.669}{0.018} & \hmpm{0.652}{0.018} & \hmpm{0.633}{0.022} \\
                                    & MLP   & \hmpm{0.748}{0.012} & \hmpm{0.725}{0.056} & \hmpm{0.685}{0.022} & \hmpm{0.681}{0.026} & \hmpm{0.676}{0.028} \\
                                    & RF    & \hmpm{0.779}{0.009} & \hmpm{0.732}{0.062} & \hmpm{0.693}{0.032} & \hmpm{0.690}{0.024} & \hmpm{0.676}{0.022} \\
    \bottomrule
  \end{tabular}
\end{table}

\begin{table}[htbp]
  \centering
  \footnotesize
  \setlength{\tabcolsep}{3pt}
  \caption{\textbf{AUROC on ToxCast for the five splitting strategies}. Higher is
    better. Each entry is the weighted mean over folds, $\pm$ the weighted
    standard deviation over folds. Foundation models are shown with each of
    the three heads separately. MCES splits use $\tau=10$.  The effective
    distance threshold can be smaller, see Table~\ref{tab:dataset-stats}.}
  \label{tab:auroc-toxcast}
  \label{tab:auroc-classification-end}
  \begin{tabular}{l l c c c c c}
    \toprule
     & & & & \multicolumn{3}{c}{MCES} \\
    \cmidrule(lr){5-7}
    \textbf{Model} & \textbf{Head} & \textbf{Uniform} & \textbf{Scaffold} & $\boldsymbol{\alpha=0.3}$ & $\boldsymbol{\alpha=0.4}$ & $\boldsymbol{\alpha=0.5}$ \\
    \midrule
    XGB                             &       & \hmpm{0.680}{0.008} & \hmpm{0.652}{0.028} & \hmpm{0.632}{0.008} & \hmpm{0.626}{0.009} & \hmpm{0.621}{0.011} \\
    RF                              &       & \hmpm{0.690}{0.008} & \hmpm{0.658}{0.022} & \hmpm{0.628}{0.011} & \hmpm{0.621}{0.011} & \hmpm{0.621}{0.010} \\
    GCN                             &       & \hmpm{0.718}{0.002} & \hmpm{0.688}{0.022} & \hmpm{0.666}{0.016} & \hmpm{0.660}{0.017} & \hmpm{0.653}{0.021} \\
    D-MPNN                          &       & \hmpm{0.693}{0.011} & \hmpm{0.682}{0.015} & \hmpm{0.656}{0.027} & \hmpm{0.658}{0.017} & \hmpm{0.618}{0.048} \\
    kNN                             &       & \hmpm{0.610}{0.008} & \hmpm{0.581}{0.015} & \hmpm{0.567}{0.005} & \hmpm{0.560}{0.010} & \hmpm{0.562}{0.014} \\
    \addlinespace
    \multirow{3}{*}{CLAMP}          & LP    & \hmpm{0.718}{0.005} & \hmpm{0.714}{0.005} & \hmpm{0.691}{0.017} & \hmpm{0.695}{0.017} & \hmpm{0.684}{0.021} \\
                                    & MLP   & \hmpm{0.732}{0.003} & \hmpm{0.729}{0.011} & \hmpm{0.708}{0.015} & \hmpm{0.716}{0.028} & \hmpm{0.714}{0.037} \\
                                    & RF    & \hmpm{0.744}{0.006} & \hmpm{0.727}{0.004} & \hmpm{0.706}{0.012} & \hmpm{0.706}{0.021} & \hmpm{0.698}{0.023} \\
    \addlinespace
    \multirow{3}{*}{MolBERT}        & LP    & \hmpm{0.722}{0.007} & \hmpm{0.706}{0.013} & \hmpm{0.677}{0.016} & \hmpm{0.674}{0.019} & \hmpm{0.667}{0.021} \\
                                    & MLP   & \hmpm{0.759}{0.006} & \hmpm{0.739}{0.008} & \hmpm{0.713}{0.025} & \hmpm{0.714}{0.030} & \hmpm{0.707}{0.029} \\
                                    & RF    & \hmpm{0.733}{0.007} & \hmpm{0.710}{0.009} & \hmpm{0.678}{0.015} & \hmpm{0.671}{0.014} & \hmpm{0.660}{0.018} \\
    \addlinespace
    \multirow{3}{*}{GROVER}         & LP    & \hmpm{0.713}{0.007} & \hmpm{0.693}{0.024} & \hmpm{0.663}{0.018} & \hmpm{0.659}{0.022} & \hmpm{0.653}{0.017} \\
                                    & MLP   & \hmpm{0.755}{0.009} & \hmpm{0.734}{0.018} & \hmpm{0.703}{0.020} & \hmpm{0.699}{0.024} & \hmpm{0.693}{0.024} \\
                                    & RF    & \hmpm{0.684}{0.006} & \hmpm{0.640}{0.032} & \hmpm{0.624}{0.011} & \hmpm{0.621}{0.024} & \hmpm{0.614}{0.023} \\
    \addlinespace
    \multirow{3}{*}{SMI-TED}        & LP    & \hmpm{0.630}{0.008} & \hmpm{0.617}{0.019} & \hmpm{0.587}{0.029} & \hmpm{0.576}{0.038} & \hmpm{0.565}{0.037} \\
                                    & MLP   & \hmpm{0.676}{0.009} & \hmpm{0.672}{0.006} & \hmpm{0.633}{0.031} & \hmpm{0.636}{0.017} & \hmpm{0.622}{0.028} \\
                                    & RF    & \hmpm{0.723}{0.008} & \hmpm{0.698}{0.027} & \hmpm{0.659}{0.024} & \hmpm{0.652}{0.029} & \hmpm{0.634}{0.035} \\
    \addlinespace
    \multirow{3}{*}{MolT5}          & LP    & \hmpm{0.586}{0.006} & \hmpm{0.571}{0.015} & \hmpm{0.562}{0.026} & \hmpm{0.545}{0.049} & \hmpm{0.529}{0.061} \\
                                    & MLP   & \hmpm{0.702}{0.004} & \hmpm{0.690}{0.024} & \hmpm{0.662}{0.021} & \hmpm{0.657}{0.022} & \hmpm{0.643}{0.030} \\
                                    & RF    & \hmpm{0.702}{0.006} & \hmpm{0.675}{0.034} & \hmpm{0.640}{0.032} & \hmpm{0.629}{0.039} & \hmpm{0.612}{0.051} \\
    \addlinespace
    \multirow{3}{*}{MoLFormer}      & LP    & \hmpm{0.528}{0.008} & \hmpm{0.509}{0.011} & \hmpm{0.525}{0.014} & \hmpm{0.513}{0.037} & \hmpm{0.512}{0.042} \\
                                    & MLP   & \hmpm{0.684}{0.007} & \hmpm{0.669}{0.030} & \hmpm{0.643}{0.026} & \hmpm{0.639}{0.023} & \hmpm{0.626}{0.035} \\
                                    & RF    & \hmpm{0.673}{0.009} & \hmpm{0.637}{0.042} & \hmpm{0.617}{0.034} & \hmpm{0.607}{0.051} & \hmpm{0.598}{0.053} \\
    \addlinespace
    \multirow{3}{*}{ChemBERTa-2}      & LP    & \hmpm{0.625}{0.008} & \hmpm{0.616}{0.016} & \hmpm{0.590}{0.017} & \hmpm{0.579}{0.012} & \hmpm{0.572}{0.017} \\
                                    & MLP   & \hmpm{0.726}{0.006} & \hmpm{0.709}{0.019} & \hmpm{0.684}{0.015} & \hmpm{0.679}{0.022} & \hmpm{0.671}{0.024} \\
                                    & RF    & \hmpm{0.721}{0.010} & \hmpm{0.692}{0.029} & \hmpm{0.648}{0.023} & \hmpm{0.645}{0.024} & \hmpm{0.635}{0.026} \\
    \addlinespace
    \multirow{3}{*}{Uni-Mol}        & LP    & \hmpm{0.699}{0.004} & \hmpm{0.679}{0.028} & \hmpm{0.649}{0.019} & \hmpm{0.644}{0.013} & \hmpm{0.636}{0.018} \\
                                    & MLP   & \hmpm{0.724}{0.006} & \hmpm{0.707}{0.016} & \hmpm{0.675}{0.016} & \hmpm{0.673}{0.020} & \hmpm{0.667}{0.028} \\
                                    & RF    & \hmpm{0.682}{0.005} & \hmpm{0.659}{0.026} & \hmpm{0.628}{0.019} & \hmpm{0.622}{0.012} & \hmpm{0.608}{0.022} \\
    \addlinespace
    \multirow{3}{*}{MolCLR}         & LP    & \hmpm{0.620}{0.008} & \hmpm{0.607}{0.017} & \hmpm{0.579}{0.022} & \hmpm{0.585}{0.018} & \hmpm{0.579}{0.010} \\
                                    & MLP   & \hmpm{0.641}{0.013} & \hmpm{0.626}{0.016} & \hmpm{0.602}{0.030} & \hmpm{0.606}{0.027} & \hmpm{0.587}{0.017} \\
                                    & RF    & \hmpm{0.665}{0.004} & \hmpm{0.626}{0.036} & \hmpm{0.603}{0.016} & \hmpm{0.596}{0.023} & \hmpm{0.590}{0.019} \\
    \bottomrule
  \end{tabular}
\end{table}

\begin{table}[htbp]
  \centering
  \footnotesize
  \setlength{\tabcolsep}{3pt}
  \caption{\textbf{RMSE on ESOL for the five splitting strategies}. Lower is
    better. Each entry is the weighted mean over folds, $\pm$ the weighted
    standard deviation over folds. Foundation models are shown with each of
    the three heads separately. MCES splits use $\tau=10$.  The effective
    distance threshold can be smaller, see Table~\ref{tab:dataset-stats}.
    Note that the resulting splits of 0.3 and 0.4 are identical and therefore
    also the performance.}
  \label{tab:rmse-esol}
  \label{tab:regression-start}
  \begin{tabular}{l l c c c c c}
    \toprule
     & & & & \multicolumn{3}{c}{MCES} \\
    \cmidrule(lr){5-7}
    \textbf{Model} & \textbf{Head} & \textbf{Uniform} & \textbf{Scaffold} & $\boldsymbol{\alpha=0.3}$ & $\boldsymbol{\alpha=0.4}$ & $\boldsymbol{\alpha=0.5}$ \\
    \midrule
    XGB                             &       & 1.147\,{\scriptsize$\pm$0.068} & 1.521\,{\scriptsize$\pm$0.345} & 1.789\,{\scriptsize$\pm$0.330} & 1.789\,{\scriptsize$\pm$0.330} & 1.922\,{\scriptsize$\pm$0.445} \\
    RF                              &       & 1.190\,{\scriptsize$\pm$0.086} & 1.651\,{\scriptsize$\pm$0.424} & 1.930\,{\scriptsize$\pm$0.356} & 1.930\,{\scriptsize$\pm$0.356} & 2.011\,{\scriptsize$\pm$0.376} \\
    GCN                             &       & 1.445\,{\scriptsize$\pm$0.172} & 1.630\,{\scriptsize$\pm$0.293} & 1.617\,{\scriptsize$\pm$0.258} & 1.617\,{\scriptsize$\pm$0.258} & 2.066\,{\scriptsize$\pm$0.169} \\
    D-MPNN                          &       & 0.919\,{\scriptsize$\pm$0.087} & 0.986\,{\scriptsize$\pm$0.115} & 1.117\,{\scriptsize$\pm$0.233} & 1.117\,{\scriptsize$\pm$0.233} & 1.576\,{\scriptsize$\pm$0.596} \\
    kNN                             &       & 1.266\,{\scriptsize$\pm$0.055} & 1.781\,{\scriptsize$\pm$0.476} & 2.213\,{\scriptsize$\pm$0.552} & 2.213\,{\scriptsize$\pm$0.552} & 2.283\,{\scriptsize$\pm$0.615} \\
    \addlinespace
    \multirow{3}{*}{CLAMP}          & LP    & 1.605\,{\scriptsize$\pm$0.037} & 1.631\,{\scriptsize$\pm$0.394} & 1.724\,{\scriptsize$\pm$0.520} & 1.724\,{\scriptsize$\pm$0.520} & 2.043\,{\scriptsize$\pm$0.313} \\
                                    & MLP   & 0.830\,{\scriptsize$\pm$0.075} & 0.961\,{\scriptsize$\pm$0.080} & 0.982\,{\scriptsize$\pm$0.090} & 0.982\,{\scriptsize$\pm$0.090} & 1.060\,{\scriptsize$\pm$0.081} \\
                                    & RF    & 0.903\,{\scriptsize$\pm$0.082} & 1.095\,{\scriptsize$\pm$0.211} & 1.188\,{\scriptsize$\pm$0.236} & 1.188\,{\scriptsize$\pm$0.236} & 1.306\,{\scriptsize$\pm$0.215} \\
    \addlinespace
    \multirow{3}{*}{MolBERT}        & LP    & 0.722\,{\scriptsize$\pm$0.037} & 0.834\,{\scriptsize$\pm$0.101} & 0.939\,{\scriptsize$\pm$0.101} & 0.939\,{\scriptsize$\pm$0.101} & 1.019\,{\scriptsize$\pm$0.100} \\
                                    & MLP   & 0.582\,{\scriptsize$\pm$0.033} & 0.700\,{\scriptsize$\pm$0.098} & 0.749\,{\scriptsize$\pm$0.111} & 0.749\,{\scriptsize$\pm$0.111} & 0.864\,{\scriptsize$\pm$0.028} \\
                                    & RF    & 0.799\,{\scriptsize$\pm$0.075} & 1.003\,{\scriptsize$\pm$0.143} & 1.129\,{\scriptsize$\pm$0.156} & 1.129\,{\scriptsize$\pm$0.156} & 1.139\,{\scriptsize$\pm$0.119} \\
    \addlinespace
    \multirow{3}{*}{GROVER}         & LP    & 0.895\,{\scriptsize$\pm$0.114} & 1.096\,{\scriptsize$\pm$0.207} & 1.430\,{\scriptsize$\pm$0.417} & 1.430\,{\scriptsize$\pm$0.417} & 1.340\,{\scriptsize$\pm$0.242} \\
                                    & MLP   & 0.673\,{\scriptsize$\pm$0.043} & 0.950\,{\scriptsize$\pm$0.257} & 1.118\,{\scriptsize$\pm$0.153} & 1.118\,{\scriptsize$\pm$0.153} & 1.358\,{\scriptsize$\pm$0.439} \\
                                    & RF    & 0.918\,{\scriptsize$\pm$0.060} & 1.369\,{\scriptsize$\pm$0.424} & 1.547\,{\scriptsize$\pm$0.277} & 1.547\,{\scriptsize$\pm$0.277} & 1.934\,{\scriptsize$\pm$0.689} \\
    \addlinespace
    \multirow{3}{*}{SMI-TED}        & LP    & 1.993\,{\scriptsize$\pm$0.031} & 1.975\,{\scriptsize$\pm$0.417} & 2.057\,{\scriptsize$\pm$0.549} & 2.057\,{\scriptsize$\pm$0.549} & 2.308\,{\scriptsize$\pm$0.315} \\
                                    & MLP   & 0.982\,{\scriptsize$\pm$0.067} & 1.023\,{\scriptsize$\pm$0.199} & 1.238\,{\scriptsize$\pm$0.333} & 1.238\,{\scriptsize$\pm$0.333} & 1.199\,{\scriptsize$\pm$0.166} \\
                                    & RF    & 0.830\,{\scriptsize$\pm$0.065} & 0.972\,{\scriptsize$\pm$0.158} & 1.178\,{\scriptsize$\pm$0.229} & 1.178\,{\scriptsize$\pm$0.229} & 1.253\,{\scriptsize$\pm$0.188} \\
    \addlinespace
    \multirow{3}{*}{MolT5}          & LP    & 1.483\,{\scriptsize$\pm$0.058} & 1.498\,{\scriptsize$\pm$0.299} & 1.558\,{\scriptsize$\pm$0.434} & 1.558\,{\scriptsize$\pm$0.434} & 1.836\,{\scriptsize$\pm$0.331} \\
                                    & MLP   & 0.746\,{\scriptsize$\pm$0.051} & 0.832\,{\scriptsize$\pm$0.054} & 0.937\,{\scriptsize$\pm$0.136} & 0.937\,{\scriptsize$\pm$0.136} & 1.060\,{\scriptsize$\pm$0.108} \\
                                    & RF    & 0.873\,{\scriptsize$\pm$0.058} & 1.003\,{\scriptsize$\pm$0.125} & 1.139\,{\scriptsize$\pm$0.220} & 1.139\,{\scriptsize$\pm$0.220} & 1.314\,{\scriptsize$\pm$0.175} \\
    \addlinespace
    \multirow{3}{*}{MoLFormer}      & LP    & 1.773\,{\scriptsize$\pm$0.030} & 1.817\,{\scriptsize$\pm$0.314} & 1.945\,{\scriptsize$\pm$0.451} & 1.945\,{\scriptsize$\pm$0.451} & 2.197\,{\scriptsize$\pm$0.400} \\
                                    & MLP   & 0.927\,{\scriptsize$\pm$0.032} & 1.055\,{\scriptsize$\pm$0.123} & 1.206\,{\scriptsize$\pm$0.247} & 1.206\,{\scriptsize$\pm$0.247} & 1.439\,{\scriptsize$\pm$0.350} \\
                                    & RF    & 1.191\,{\scriptsize$\pm$0.051} & 1.437\,{\scriptsize$\pm$0.250} & 1.587\,{\scriptsize$\pm$0.284} & 1.587\,{\scriptsize$\pm$0.284} & 1.915\,{\scriptsize$\pm$0.574} \\
    \addlinespace
    \multirow{3}{*}{ChemBERTa-2}      & LP    & 1.014\,{\scriptsize$\pm$0.081} & 1.052\,{\scriptsize$\pm$0.126} & 1.105\,{\scriptsize$\pm$0.179} & 1.105\,{\scriptsize$\pm$0.179} & 1.293\,{\scriptsize$\pm$0.227} \\
                                    & MLP   & 0.669\,{\scriptsize$\pm$0.056} & 0.727\,{\scriptsize$\pm$0.051} & 0.919\,{\scriptsize$\pm$0.195} & 0.919\,{\scriptsize$\pm$0.195} & 1.027\,{\scriptsize$\pm$0.144} \\
                                    & RF    & 0.795\,{\scriptsize$\pm$0.070} & 0.925\,{\scriptsize$\pm$0.094} & 1.187\,{\scriptsize$\pm$0.266} & 1.187\,{\scriptsize$\pm$0.266} & 1.164\,{\scriptsize$\pm$0.071} \\
    \addlinespace
    \multirow{3}{*}{Uni-Mol}        & LP    & 1.003\,{\scriptsize$\pm$0.091} & 1.087\,{\scriptsize$\pm$0.072} & 1.153\,{\scriptsize$\pm$0.173} & 1.153\,{\scriptsize$\pm$0.173} & 1.266\,{\scriptsize$\pm$0.140} \\
                                    & MLP   & 0.765\,{\scriptsize$\pm$0.047} & 0.877\,{\scriptsize$\pm$0.039} & 0.956\,{\scriptsize$\pm$0.100} & 0.956\,{\scriptsize$\pm$0.100} & 1.067\,{\scriptsize$\pm$0.070} \\
                                    & RF    & 1.037\,{\scriptsize$\pm$0.069} & 1.153\,{\scriptsize$\pm$0.103} & 1.267\,{\scriptsize$\pm$0.240} & 1.267\,{\scriptsize$\pm$0.240} & 1.473\,{\scriptsize$\pm$0.218} \\
    \addlinespace
    \multirow{3}{*}{MolCLR}         & LP    & 1.804\,{\scriptsize$\pm$0.113} & 1.830\,{\scriptsize$\pm$0.447} & 1.897\,{\scriptsize$\pm$0.486} & 1.897\,{\scriptsize$\pm$0.486} & 2.105\,{\scriptsize$\pm$0.344} \\
                                    & MLP   & 1.377\,{\scriptsize$\pm$0.063} & 1.457\,{\scriptsize$\pm$0.230} & 1.650\,{\scriptsize$\pm$0.292} & 1.650\,{\scriptsize$\pm$0.292} & 1.806\,{\scriptsize$\pm$0.340} \\
                                    & RF    & 1.082\,{\scriptsize$\pm$0.071} & 1.296\,{\scriptsize$\pm$0.173} & 1.527\,{\scriptsize$\pm$0.170} & 1.527\,{\scriptsize$\pm$0.170} & 1.722\,{\scriptsize$\pm$0.376} \\
    \bottomrule
  \end{tabular}
\end{table}

\begin{table}[htbp]
  \centering
  \footnotesize
  \setlength{\tabcolsep}{3pt}
  \caption{\textbf{RMSE on FreeSolv for the five splitting strategies}. Lower is
    better. Each entry is the weighted mean over folds, $\pm$ the weighted
    standard deviation over folds. Foundation models are shown with each of
    the three heads separately. MCES splits use $\tau=10$.  The effective
    distance threshold can be smaller, see Table~\ref{tab:dataset-stats}.}
  \label{tab:rmse-freesolv}
  \begin{tabular}{l l c c c c c}
    \toprule
     & & & & \multicolumn{3}{c}{MCES} \\
    \cmidrule(lr){5-7}
    \textbf{Model} & \textbf{Head} & \textbf{Uniform} & \textbf{Scaffold} & $\boldsymbol{\alpha=0.3}$ & $\boldsymbol{\alpha=0.4}$ & $\boldsymbol{\alpha=0.5}$ \\
    \midrule
    XGB                             &       & 1.663\,{\scriptsize$\pm$0.393} & 2.010\,{\scriptsize$\pm$0.467} & 2.161\,{\scriptsize$\pm$0.608} & 2.408\,{\scriptsize$\pm$0.656} & 2.703\,{\scriptsize$\pm$0.865} \\
    RF                              &       & 2.039\,{\scriptsize$\pm$0.541} & 2.385\,{\scriptsize$\pm$0.543} & 2.608\,{\scriptsize$\pm$0.674} & 2.867\,{\scriptsize$\pm$0.832} & 3.056\,{\scriptsize$\pm$1.030} \\
    GCN                             &       & 2.634\,{\scriptsize$\pm$0.343} & 2.797\,{\scriptsize$\pm$0.346} & 3.060\,{\scriptsize$\pm$1.058} & 3.456\,{\scriptsize$\pm$0.933} & 3.510\,{\scriptsize$\pm$1.139} \\
    D-MPNN                          &       & 2.282\,{\scriptsize$\pm$0.170} & 2.750\,{\scriptsize$\pm$0.577} & 2.709\,{\scriptsize$\pm$0.737} & 2.777\,{\scriptsize$\pm$0.694} & 2.787\,{\scriptsize$\pm$0.663} \\
    kNN                             &       & 2.232\,{\scriptsize$\pm$0.513} & 2.798\,{\scriptsize$\pm$0.379} & 2.880\,{\scriptsize$\pm$0.751} & 3.049\,{\scriptsize$\pm$0.974} & 3.314\,{\scriptsize$\pm$1.184} \\
    \addlinespace
    \multirow{3}{*}{CLAMP}          & LP    & 3.422\,{\scriptsize$\pm$0.609} & 3.508\,{\scriptsize$\pm$0.456} & 3.599\,{\scriptsize$\pm$0.775} & 3.761\,{\scriptsize$\pm$1.178} & 3.906\,{\scriptsize$\pm$1.191} \\
                                    & MLP   & 1.810\,{\scriptsize$\pm$0.443} & 2.386\,{\scriptsize$\pm$0.269} & 2.318\,{\scriptsize$\pm$0.657} & 2.499\,{\scriptsize$\pm$0.669} & 2.900\,{\scriptsize$\pm$0.563} \\
                                    & RF    & 2.207\,{\scriptsize$\pm$0.568} & 2.413\,{\scriptsize$\pm$0.164} & 2.573\,{\scriptsize$\pm$0.734} & 2.852\,{\scriptsize$\pm$0.913} & 3.400\,{\scriptsize$\pm$0.871} \\
    \addlinespace
    \multirow{3}{*}{MolBERT}        & LP    & 1.649\,{\scriptsize$\pm$0.386} & 2.074\,{\scriptsize$\pm$0.421} & 2.063\,{\scriptsize$\pm$0.832} & 2.106\,{\scriptsize$\pm$0.713} & 2.225\,{\scriptsize$\pm$0.863} \\
                                    & MLP   & 1.084\,{\scriptsize$\pm$0.235} & 1.445\,{\scriptsize$\pm$0.205} & 1.645\,{\scriptsize$\pm$0.870} & 1.691\,{\scriptsize$\pm$0.758} & 1.820\,{\scriptsize$\pm$0.903} \\
                                    & RF    & 1.474\,{\scriptsize$\pm$0.583} & 1.719\,{\scriptsize$\pm$0.085} & 1.990\,{\scriptsize$\pm$0.728} & 2.331\,{\scriptsize$\pm$0.918} & 2.565\,{\scriptsize$\pm$0.805} \\
    \addlinespace
    \multirow{3}{*}{GROVER}         & LP    & 1.431\,{\scriptsize$\pm$0.252} & 1.767\,{\scriptsize$\pm$0.141} & 1.832\,{\scriptsize$\pm$0.440} & 1.900\,{\scriptsize$\pm$0.476} & 2.512\,{\scriptsize$\pm$0.776} \\
                                    & MLP   & 1.120\,{\scriptsize$\pm$0.197} & 1.593\,{\scriptsize$\pm$0.146} & 1.700\,{\scriptsize$\pm$0.676} & 1.774\,{\scriptsize$\pm$0.502} & 2.220\,{\scriptsize$\pm$0.569} \\
                                    & RF    & 1.518\,{\scriptsize$\pm$0.290} & 1.834\,{\scriptsize$\pm$0.277} & 2.218\,{\scriptsize$\pm$0.528} & 2.337\,{\scriptsize$\pm$0.720} & 2.767\,{\scriptsize$\pm$0.666} \\
    \addlinespace
    \multirow{3}{*}{SMI-TED}        & LP    & 3.733\,{\scriptsize$\pm$0.605} & 3.789\,{\scriptsize$\pm$0.470} & 3.930\,{\scriptsize$\pm$0.757} & 4.066\,{\scriptsize$\pm$1.191} & 4.161\,{\scriptsize$\pm$1.237} \\
                                    & MLP   & 2.660\,{\scriptsize$\pm$0.465} & 3.309\,{\scriptsize$\pm$0.757} & 2.956\,{\scriptsize$\pm$0.783} & 2.912\,{\scriptsize$\pm$0.850} & 3.116\,{\scriptsize$\pm$0.582} \\
                                    & RF    & 1.743\,{\scriptsize$\pm$0.339} & 2.101\,{\scriptsize$\pm$0.426} & 2.250\,{\scriptsize$\pm$0.464} & 2.657\,{\scriptsize$\pm$0.733} & 2.772\,{\scriptsize$\pm$0.686} \\
    \addlinespace
    \multirow{3}{*}{MolT5}          & LP    & 3.220\,{\scriptsize$\pm$0.579} & 3.291\,{\scriptsize$\pm$0.451} & 3.321\,{\scriptsize$\pm$0.724} & 3.438\,{\scriptsize$\pm$1.080} & 3.575\,{\scriptsize$\pm$1.035} \\
                                    & MLP   & 1.610\,{\scriptsize$\pm$0.321} & 1.983\,{\scriptsize$\pm$0.315} & 1.939\,{\scriptsize$\pm$0.678} & 2.009\,{\scriptsize$\pm$0.747} & 2.015\,{\scriptsize$\pm$0.673} \\
                                    & RF    & 1.892\,{\scriptsize$\pm$0.267} & 2.074\,{\scriptsize$\pm$0.227} & 2.280\,{\scriptsize$\pm$0.768} & 2.465\,{\scriptsize$\pm$0.798} & 2.669\,{\scriptsize$\pm$0.887} \\
    \addlinespace
    \multirow{3}{*}{MoLFormer}      & LP    & 3.384\,{\scriptsize$\pm$0.597} & 3.455\,{\scriptsize$\pm$0.487} & 3.508\,{\scriptsize$\pm$0.726} & 3.637\,{\scriptsize$\pm$1.124} & 3.814\,{\scriptsize$\pm$1.090} \\
                                    & MLP   & 1.904\,{\scriptsize$\pm$0.404} & 2.273\,{\scriptsize$\pm$0.363} & 2.207\,{\scriptsize$\pm$0.728} & 2.279\,{\scriptsize$\pm$0.806} & 2.400\,{\scriptsize$\pm$0.773} \\
                                    & RF    & 2.218\,{\scriptsize$\pm$0.485} & 2.596\,{\scriptsize$\pm$0.434} & 2.641\,{\scriptsize$\pm$0.721} & 2.882\,{\scriptsize$\pm$0.979} & 3.496\,{\scriptsize$\pm$0.911} \\
    \addlinespace
    \multirow{3}{*}{ChemBERTa-2}      & LP    & 2.863\,{\scriptsize$\pm$0.554} & 3.053\,{\scriptsize$\pm$0.464} & 3.007\,{\scriptsize$\pm$0.707} & 3.156\,{\scriptsize$\pm$1.058} & 3.337\,{\scriptsize$\pm$0.918} \\
                                    & MLP   & 1.278\,{\scriptsize$\pm$0.269} & 1.566\,{\scriptsize$\pm$0.289} & 1.659\,{\scriptsize$\pm$0.578} & 1.809\,{\scriptsize$\pm$0.663} & 1.912\,{\scriptsize$\pm$0.832} \\
                                    & RF    & 1.854\,{\scriptsize$\pm$0.403} & 2.290\,{\scriptsize$\pm$0.398} & 2.447\,{\scriptsize$\pm$0.643} & 2.654\,{\scriptsize$\pm$0.844} & 2.997\,{\scriptsize$\pm$0.870} \\
    \addlinespace
    \multirow{3}{*}{Uni-Mol}        & LP    & 2.233\,{\scriptsize$\pm$0.421} & 2.533\,{\scriptsize$\pm$0.318} & 2.415\,{\scriptsize$\pm$0.739} & 2.351\,{\scriptsize$\pm$0.927} & 2.506\,{\scriptsize$\pm$0.897} \\
                                    & MLP   & 1.717\,{\scriptsize$\pm$0.274} & 1.948\,{\scriptsize$\pm$0.333} & 2.132\,{\scriptsize$\pm$0.762} & 2.149\,{\scriptsize$\pm$0.575} & 2.452\,{\scriptsize$\pm$0.757} \\
                                    & RF    & 2.364\,{\scriptsize$\pm$0.492} & 2.414\,{\scriptsize$\pm$0.256} & 2.669\,{\scriptsize$\pm$0.677} & 2.816\,{\scriptsize$\pm$0.943} & 3.006\,{\scriptsize$\pm$0.901} \\
    \addlinespace
    \multirow{3}{*}{MolCLR}         & LP    & 3.676\,{\scriptsize$\pm$0.594} & 3.717\,{\scriptsize$\pm$0.467} & 3.856\,{\scriptsize$\pm$0.761} & 4.013\,{\scriptsize$\pm$1.188} & 4.139\,{\scriptsize$\pm$1.266} \\
                                    & MLP   & 3.063\,{\scriptsize$\pm$0.579} & 3.511\,{\scriptsize$\pm$0.642} & 3.415\,{\scriptsize$\pm$0.786} & 3.600\,{\scriptsize$\pm$1.123} & 3.869\,{\scriptsize$\pm$1.097} \\
                                    & RF    & 2.082\,{\scriptsize$\pm$0.450} & 2.412\,{\scriptsize$\pm$0.357} & 2.928\,{\scriptsize$\pm$0.695} & 3.093\,{\scriptsize$\pm$0.728} & 3.477\,{\scriptsize$\pm$0.801} \\
    \bottomrule
  \end{tabular}
\end{table}

\begin{table}[htbp]
  \centering
  \footnotesize
  \setlength{\tabcolsep}{3pt}
  \caption{\textbf{RMSE on Lipo for the five splitting strategies}. Lower is
    better. Each entry is the weighted mean over folds, $\pm$ the weighted
    standard deviation over folds. Foundation models are shown with each of
    the three heads separately. MCES splits use $\tau=10$.  The effective
    distance threshold can be smaller, see Table~\ref{tab:dataset-stats}.}
  \label{tab:rmse-lipo}
  \label{tab:regression-end}
  \begin{tabular}{l l c c c c c}
    \toprule
     & & & & \multicolumn{3}{c}{MCES} \\
    \cmidrule(lr){5-7}
    \textbf{Model} & \textbf{Head} & \textbf{Uniform} & \textbf{Scaffold} & $\boldsymbol{\alpha=0.3}$ & $\boldsymbol{\alpha=0.4}$ & $\boldsymbol{\alpha=0.5}$ \\
    \midrule
    XGB                             &       & 0.823\,{\scriptsize$\pm$0.017} & 0.886\,{\scriptsize$\pm$0.036} & 1.032\,{\scriptsize$\pm$0.078} & 1.063\,{\scriptsize$\pm$0.091} & 1.082\,{\scriptsize$\pm$0.101} \\
    RF                              &       & 0.823\,{\scriptsize$\pm$0.019} & 0.903\,{\scriptsize$\pm$0.050} & 1.067\,{\scriptsize$\pm$0.089} & 1.097\,{\scriptsize$\pm$0.103} & 1.105\,{\scriptsize$\pm$0.113} \\
    GCN                             &       & 0.760\,{\scriptsize$\pm$0.034} & 0.828\,{\scriptsize$\pm$0.063} & 0.970\,{\scriptsize$\pm$0.063} & 0.974\,{\scriptsize$\pm$0.116} & 1.007\,{\scriptsize$\pm$0.165} \\
    D-MPNN                          &       & 0.750\,{\scriptsize$\pm$0.032} & 0.776\,{\scriptsize$\pm$0.039} & 0.830\,{\scriptsize$\pm$0.045} & 0.904\,{\scriptsize$\pm$0.052} & 0.887\,{\scriptsize$\pm$0.079} \\
    kNN                             &       & 0.910\,{\scriptsize$\pm$0.027} & 0.994\,{\scriptsize$\pm$0.020} & 1.163\,{\scriptsize$\pm$0.106} & 1.179\,{\scriptsize$\pm$0.098} & 1.183\,{\scriptsize$\pm$0.117} \\
    \addlinespace
    \multirow{3}{*}{CLAMP}          & LP    & 0.956\,{\scriptsize$\pm$0.016} & 0.965\,{\scriptsize$\pm$0.056} & 0.992\,{\scriptsize$\pm$0.062} & 1.011\,{\scriptsize$\pm$0.100} & 1.013\,{\scriptsize$\pm$0.101} \\
                                    & MLP   & 0.698\,{\scriptsize$\pm$0.007} & 0.754\,{\scriptsize$\pm$0.022} & 0.869\,{\scriptsize$\pm$0.060} & 0.900\,{\scriptsize$\pm$0.043} & 0.913\,{\scriptsize$\pm$0.069} \\
                                    & RF    & 0.789\,{\scriptsize$\pm$0.012} & 0.857\,{\scriptsize$\pm$0.043} & 0.964\,{\scriptsize$\pm$0.043} & 0.970\,{\scriptsize$\pm$0.075} & 0.982\,{\scriptsize$\pm$0.067} \\
    \addlinespace
    \multirow{3}{*}{MolBERT}        & LP    & 0.724\,{\scriptsize$\pm$0.017} & 0.751\,{\scriptsize$\pm$0.013} & 0.846\,{\scriptsize$\pm$0.054} & 0.877\,{\scriptsize$\pm$0.029} & 0.879\,{\scriptsize$\pm$0.037} \\
                                    & MLP   & 0.605\,{\scriptsize$\pm$0.015} & 0.661\,{\scriptsize$\pm$0.028} & 0.805\,{\scriptsize$\pm$0.084} & 0.820\,{\scriptsize$\pm$0.038} & 0.846\,{\scriptsize$\pm$0.047} \\
                                    & RF    & 0.760\,{\scriptsize$\pm$0.017} & 0.823\,{\scriptsize$\pm$0.023} & 0.936\,{\scriptsize$\pm$0.015} & 0.965\,{\scriptsize$\pm$0.048} & 0.967\,{\scriptsize$\pm$0.081} \\
    \addlinespace
    \multirow{3}{*}{GROVER}         & LP    & 0.793\,{\scriptsize$\pm$0.036} & 0.821\,{\scriptsize$\pm$0.052} & 0.892\,{\scriptsize$\pm$0.022} & 0.935\,{\scriptsize$\pm$0.085} & 0.943\,{\scriptsize$\pm$0.070} \\
                                    & MLP   & 0.672\,{\scriptsize$\pm$0.031} & 0.715\,{\scriptsize$\pm$0.038} & 0.826\,{\scriptsize$\pm$0.051} & 0.870\,{\scriptsize$\pm$0.094} & 0.889\,{\scriptsize$\pm$0.086} \\
                                    & RF    & 0.806\,{\scriptsize$\pm$0.016} & 0.882\,{\scriptsize$\pm$0.043} & 0.995\,{\scriptsize$\pm$0.068} & 1.020\,{\scriptsize$\pm$0.090} & 1.022\,{\scriptsize$\pm$0.111} \\
    \addlinespace
    \multirow{3}{*}{SMI-TED}        & LP    & 1.183\,{\scriptsize$\pm$0.029} & 1.185\,{\scriptsize$\pm$0.080} & 1.186\,{\scriptsize$\pm$0.086} & 1.193\,{\scriptsize$\pm$0.105} & 1.190\,{\scriptsize$\pm$0.109} \\
                                    & MLP   & 0.923\,{\scriptsize$\pm$0.008} & 0.934\,{\scriptsize$\pm$0.045} & 0.980\,{\scriptsize$\pm$0.028} & 1.002\,{\scriptsize$\pm$0.050} & 1.001\,{\scriptsize$\pm$0.075} \\
                                    & RF    & 0.862\,{\scriptsize$\pm$0.022} & 0.925\,{\scriptsize$\pm$0.053} & 1.021\,{\scriptsize$\pm$0.042} & 1.035\,{\scriptsize$\pm$0.062} & 1.036\,{\scriptsize$\pm$0.082} \\
    \addlinespace
    \multirow{3}{*}{MolT5}          & LP    & 1.049\,{\scriptsize$\pm$0.023} & 1.056\,{\scriptsize$\pm$0.063} & 1.074\,{\scriptsize$\pm$0.072} & 1.085\,{\scriptsize$\pm$0.093} & 1.084\,{\scriptsize$\pm$0.112} \\
                                    & MLP   & 0.839\,{\scriptsize$\pm$0.022} & 0.874\,{\scriptsize$\pm$0.035} & 0.996\,{\scriptsize$\pm$0.028} & 1.024\,{\scriptsize$\pm$0.056} & 1.049\,{\scriptsize$\pm$0.125} \\
                                    & RF    & 0.877\,{\scriptsize$\pm$0.014} & 0.937\,{\scriptsize$\pm$0.053} & 1.047\,{\scriptsize$\pm$0.061} & 1.059\,{\scriptsize$\pm$0.079} & 1.064\,{\scriptsize$\pm$0.105} \\
    \addlinespace
    \multirow{3}{*}{MoLFormer}      & LP    & 1.089\,{\scriptsize$\pm$0.021} & 1.097\,{\scriptsize$\pm$0.058} & 1.108\,{\scriptsize$\pm$0.069} & 1.120\,{\scriptsize$\pm$0.094} & 1.117\,{\scriptsize$\pm$0.110} \\
                                    & MLP   & 0.899\,{\scriptsize$\pm$0.008} & 0.942\,{\scriptsize$\pm$0.037} & 1.021\,{\scriptsize$\pm$0.036} & 1.051\,{\scriptsize$\pm$0.072} & 1.061\,{\scriptsize$\pm$0.110} \\
                                    & RF    & 0.977\,{\scriptsize$\pm$0.011} & 1.018\,{\scriptsize$\pm$0.056} & 1.078\,{\scriptsize$\pm$0.044} & 1.085\,{\scriptsize$\pm$0.066} & 1.085\,{\scriptsize$\pm$0.103} \\
    \addlinespace
    \multirow{3}{*}{ChemBERTa-2}      & LP    & 0.929\,{\scriptsize$\pm$0.020} & 0.946\,{\scriptsize$\pm$0.035} & 0.997\,{\scriptsize$\pm$0.046} & 1.030\,{\scriptsize$\pm$0.057} & 1.030\,{\scriptsize$\pm$0.079} \\
                                    & MLP   & 0.710\,{\scriptsize$\pm$0.024} & 0.765\,{\scriptsize$\pm$0.035} & 0.914\,{\scriptsize$\pm$0.040} & 0.936\,{\scriptsize$\pm$0.064} & 0.964\,{\scriptsize$\pm$0.062} \\
                                    & RF    & 0.834\,{\scriptsize$\pm$0.010} & 0.904\,{\scriptsize$\pm$0.041} & 1.006\,{\scriptsize$\pm$0.036} & 1.036\,{\scriptsize$\pm$0.041} & 1.033\,{\scriptsize$\pm$0.093} \\
    \addlinespace
    \multirow{3}{*}{Uni-Mol}        & LP    & 0.982\,{\scriptsize$\pm$0.014} & 1.000\,{\scriptsize$\pm$0.040} & 1.052\,{\scriptsize$\pm$0.064} & 1.057\,{\scriptsize$\pm$0.076} & 1.054\,{\scriptsize$\pm$0.098} \\
                                    & MLP   & 0.889\,{\scriptsize$\pm$0.025} & 0.940\,{\scriptsize$\pm$0.049} & 1.056\,{\scriptsize$\pm$0.061} & 1.091\,{\scriptsize$\pm$0.082} & 1.098\,{\scriptsize$\pm$0.111} \\
                                    & RF    & 1.001\,{\scriptsize$\pm$0.015} & 1.028\,{\scriptsize$\pm$0.052} & 1.087\,{\scriptsize$\pm$0.075} & 1.087\,{\scriptsize$\pm$0.083} & 1.089\,{\scriptsize$\pm$0.095} \\
    \addlinespace
    \multirow{3}{*}{MolCLR}         & LP    & 1.146\,{\scriptsize$\pm$0.025} & 1.151\,{\scriptsize$\pm$0.085} & 1.154\,{\scriptsize$\pm$0.074} & 1.169\,{\scriptsize$\pm$0.095} & 1.167\,{\scriptsize$\pm$0.095} \\
                                    & MLP   & 1.038\,{\scriptsize$\pm$0.020} & 1.048\,{\scriptsize$\pm$0.056} & 1.062\,{\scriptsize$\pm$0.043} & 1.077\,{\scriptsize$\pm$0.066} & 1.081\,{\scriptsize$\pm$0.083} \\
                                    & RF    & 0.875\,{\scriptsize$\pm$0.022} & 0.933\,{\scriptsize$\pm$0.049} & 1.031\,{\scriptsize$\pm$0.028} & 1.051\,{\scriptsize$\pm$0.061} & 1.048\,{\scriptsize$\pm$0.093} \\
    \bottomrule
  \end{tabular}
\end{table}

\end{document}